\pdfoutput=1
\documentclass[10pt,twocolumn,letterpaper]{article}

\usepackage[pagenumbers]{cvpr}   %

\usepackage[T1]{fontenc}
\usepackage{algorithm}
\usepackage{algorithmic}
\usepackage{amsfonts}
\usepackage{multirow}
\usepackage{array}
\usepackage{colortbl}
\usepackage{placeins}
\usepackage{pifont}
\usepackage[nointegrals]{wasysym}
\usepackage[acronym,nomain]{glossaries}

\newcommand{\sysname}{\mbox{Loop2Scenic}\xspace}

\newacronym{ad}{AD}{Autonomous Driving}
\newacronym{ads}{ADS}{Autonomous Driving System}
\newacronym{dsl}{DSL}{Domain Specific Language}
\newacronym{llm}{LLM}{Large Language Model}
\newacronym{vlm}{VLM}{Vision-Language Model}
\newacronym{bev}{BEV}{Bird's-Eye View}
\newacronym{kpi}{KPI}{Key Performance Indicator}
\newacronym{sota}{SOTA}{State-of-the-Art}
\newacronym{vla}{VLA}{Vision-Language-Action}
\newacronym{rl}{RL}{Reinforcement Learning}
\newacronym{e2e}{E2E}{end-to-end}
\newacronym{rag}{RAG}{Retrieval-Augmented Generation}
\newacronym{cp}{CP}{Contextual Prompting}
\newacronym{cot}{CoT}{Chain-of-Thought}
\newacronym{icl}{ICL}{In-Context Learning}
\newacronym{codeicl}{CodeICL}{Code-Retrieval In-Context Learning}
\newacronym{gsr}{GSR}{Generation Success Rate}
\newacronym{csr}{CSR}{Compilation Success Rate}
\newacronym{rt}{RT}{Response Time}
\newacronym{sq}{SQ}{Scenario Quality}
\newacronym{fa}{FA}{Framework Accuracy}
\newacronym{cr}{CR}{Collision Rate}
\newacronym{rr}{RR}{Red-Light-Running}
\newacronym{ss}{SS}{Stop-Sign-Running}
\newacronym{orate}{OR}{Out-of-Road Distance}
\newacronym{rf}{RF}{Route-Following Stability}
\newacronym{comp}{Comp}{Route Completion}
\newacronym{ts}{TS}{Time}
\newacronym{acc}{ACC}{Acceleration}
\newacronym{yv}{YV}{Yaw Velocity}
\newacronym{li}{LI}{Lane Invasion}
\newacronym{os}{OS}{Overall Score}
\newacronym{rrf}{RRF}{Reciprocal Rank Fusion}

\newcommand{\red}[1]{#1}

\newcommand{\cmark}{\textcolor{ForestGreen}{\ding{51}}}
\newcommand{\xmark}{\textcolor{BrickRed}{\ding{55}}}
\usepackage{tikz}
\newcommand{\hb}[1]{\tikz[baseline=-0.62ex]{\draw[line width=0.45pt] (0,0) circle (0.72ex);\ifnum#1>0 \fill (0,0) -- (90:0.72ex) arc (90:90-#1*90:0.72ex) -- cycle;\fi}}

\newcommand{\venue}[2]{\nocite{#1}\hyperlink{cite.#1}{#2}}

\definecolor{cvprblue}{rgb}{0.21,0.49,0.74}
\usepackage[pagebackref,breaklinks,colorlinks,allcolors=cvprblue]{hyperref}

\newcommand{\reviewchange}[1]{{\color{black}#1}}
\newcommand{\supportrevision}[1]{{\color{black}#1}}
\newcommand{\supprevision}[1]{{\color{black}#1}}
\newcommand{\draftcolor}{\color{black}}
\newcommand{\draftrev}[1]{{\draftcolor#1}}
\usepackage{tabularx}
\definecolor{tabhead}{RGB}{216,229,245}
\definecolor{tabgroup}{RGB}{242,243,245}
\definecolor{tabours}{RGB}{226,240,217}
\newcommand{\tabstyle}{\renewcommand{\arraystretch}{1.12}}
\newcommand{\headrow}{}
\newcommand{\grouprow}[2]{\addlinespace[2pt]\multicolumn{#1}{l}{\textbf{#2}}\\}

\def\confName{CVPR}
\def\confYear{2027}

\title{\sysname: A Self-Refining Agentic Framework with Closed-Loop\\
Visual Feedback for Multimodal Safety-Critical Driving Scenario Generation}

\author{Yuan Gao$^{1,*}$\quad Chen Li$^{1,*}$\quad Lim Yung Loon$^{1}$\quad Finn Rasmus Sch\"afer$^{1}$\quad Felix Jahncke$^{1}$\\
Mattia Piccinini$^{1}$\quad Qunying Song$^{2}$\quad Sebastian Schmidt$^{3}$\quad Johannes Betz$^{1}$\\[2pt]
{\small $^{1}$Professorship of Autonomous Vehicle Systems, Technical University of Munich, Munich, Germany}\\
{\small $^{2}$University College London, University of London, United Kingdom}\\
{\small $^{3}$Data Analytics and Machine Learning Group, Technical University of Munich, Munich, Germany}\\[-22pt]}

\hypersetup{
  pdftitle={Loop2Scenic: A Self-Refining Agentic Framework with Closed-Loop Visual Feedback for Multimodal Safety-Critical Driving Scenario Generation},
  pdfauthor={Yuan Gao, Chen Li, Lim Yung Loon, Finn Rasmus Sch\"afer, Felix Jahncke, Mattia Piccinini, Qunying Song, Sebastian Schmidt, Johannes Betz}}

\begin{document}
\maketitle
{\renewcommand{\thefootnote}{\fnsymbol{footnote}}\footnotetext[1]{Equal contribution.}}
\raggedbottom

\begin{abstract}
Scenario-based testing of automated driving systems must cover safety-critical corner cases, which are difficult to collect on real roads and laborious to script in simulation. Existing methods use language models to generate programs in Scenic, a human- and machine-readable domain-specific language (DSL) for representing driving scenarios. However, generating diverse, executable scenarios that faithfully reflect the user's query remains challenging.  We present \textbf{\sysname}, a self-refining agentic framework for multimodal driving scenario generation with closed-loop visual feedback, uniquely combining text, image, and video inputs with retrieval-augmented generation. Given a text, image, or video query, it retrieves a Scenic program as a seed and executes it in CARLA. A vision-language model (VLM) critic evaluates rendered views and actor trajectories against query-derived criteria, guiding program acceptance, targeted repair, or regeneration. Further, we introduce a multimodal benchmark of $250$ queries across five input modalities with human-written criteria for evaluating whether generated scenarios match their queries. On this benchmark, five-round \sysname\ achieves a compilation success rate (CSR) of $100\%$ and framework accuracy (FA) of $80.2\%$, outperforming four state-of-the-art (SOTA) methods using the same underlying model. The strongest baseline achieves $65.2\%$ CSR and $54.5\%$ FA. Mean scenario quality rises from $70.5\%$ at zero rounds to $79.0\%$ at three and $80.2\%$ at five. Further, \sysname\ achieves observed mean SafeBench scores $2.7$--$14.1\%$ lower than the four baselines on matched queries, averaged over three reinforcement learning (RL) policies, indicating more critical scenarios. We further evaluate driving systems on the generated scenarios, extending Scenic-based closed-loop testing from modular systems to vision-language-action (VLA) driving stacks and from non-reactive to reactive traffic.

Project page: \url{https://tum-avs.github.io/Loop2Scenic/}
\end{abstract}
\glsresetall

\begin{figure}[!t]
\centering
\includegraphics[width=\linewidth]{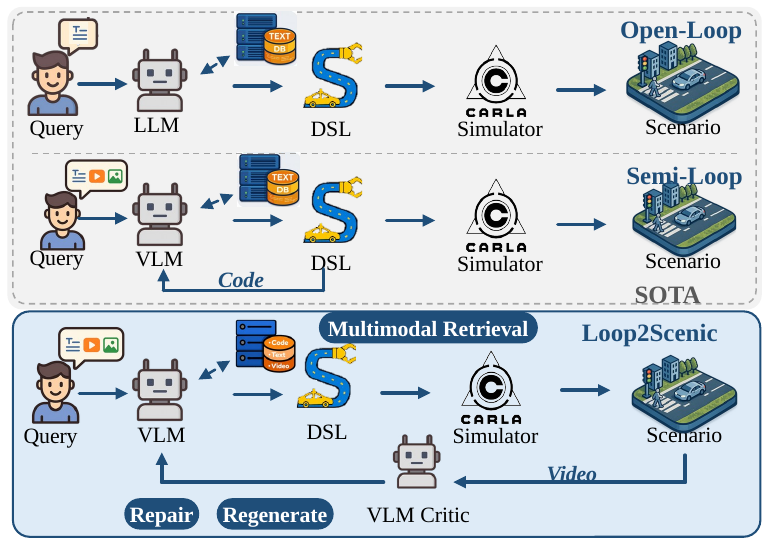}
\caption{Scenic scenario generation with open-loop (top), semi-loop (middle), and \sysname's multimodal retrieval and VLM-based visual feedback for repair and regeneration (bottom).}
\label{fig:teaser}
\end{figure}

\section{Introduction}
Safety-critical scenarios can reveal failures in \glspl{ads} that routine driving may not expose, making them important for evaluating robustness. Collecting these rare events on public roads is costly, while deliberately reproducing them poses unacceptable safety risks. Simulation platforms such as CARLA~\citep{carla} therefore provide a controllable environment for safety-critical testing. Manual scenario creation, for example as ScenarioRunner Python scenarios~\citep{scenariorunner}, is time-consuming, limiting benchmark coverage. CARLA Leaderboard~2.0 includes $39$ predefined scenarios~\citep{carlaleaderboard2,bench2drive}, while Bench2Drive includes $44$~\citep{bench2drive}.

To simplify scenario creation, \glspl{dsl} such as Scenic~\citep{scenic} provide a structured representation of driving scenarios that both humans and language models can read. However, manually creating valid Scenic programs requires knowledge of Scenic syntax and simulator-specific constraints. \Glspl{llm} offer a way to automate Scenic program generation. For example, in ChatScene~\citep{chatscene}, \glspl{llm} interpret natural-language scenario descriptions and guide the retrieval and assembly of validated code snippets into Scenic programs.

However, existing language-model-based frameworks face two recurring limitations in generating executable Scenic programs that match multimodal queries (Fig.~\ref{fig:teaser}).
\textbf{1) Limited query-alignment feedback.} Open-loop methods\red{~\citep{chatscene,chat2scenic}} generate or assemble Scenic programs for execution in CARLA without using rendered scenarios to guide refinement. Code-feedback loops\red{~\citep{scenicnl,arise}} use compiler or runtime errors to improve executability, \emph{but these checks do not establish whether the rendered scenario matches the query}.
\textbf{2) Limited multimodal retrieval.} Methods such as Talk2Traffic~\citep{talk2traffic} use a \gls{vlm} to convert visual inputs into text and retrieve code snippets \emph{indexed by text alone}, which ignores how a stored scenario unfolds in simulation.

To address both, we present \textbf{\sysname}, a \emph{self-refining agentic} framework combining \emph{multimodal retrieval} with \glspl{vlm} serving as Scenic generator and \emph{visual} critic. The framework retrieves a Scenic program as a seed and executes it in CARLA. Unlike compiler or runtime checks, the VLM critic evaluates query alignment using rendered bird's-eye views (BEV)\glsunset{bev} and first-person views (FPV), together with actor trajectories. Its feedback guides iterative refinement loops with three options: use the retrieved program directly, repair specific scenario elements, or regenerate the program. The generated scenarios also support closed-loop testing of \gls{rl} policies and \gls{vla} driving stacks under non-reactive and reactive traffic. Thus, \sysname\ combines closed-loop scenario generation with downstream closed-loop testing, uniquely supporting multimodal input, multimodal retrieval, visual self-refinement, and reactive traffic among the compared methods (\cref{tab:sota}). Our contributions are:
\begin{enumerate}
\item We propose \sysname, a \textbf{self-refining, closed-loop pipeline for safety-critical driving scenario generation}, combining multimodal retrieval and \gls{vlm} feedback to refine Scenic programs.
\item We introduce a \textbf{multimodal benchmark} of $250$ safety-critical queries across five input modalities from simulator-generated and real-world sources, and evaluate \sysname\ and four \gls{sota} methods on the same query set.
\item We evaluate \sysname\ against four \gls{sota} scenario generation methods on executability, query alignment, and scenario criticality, and assess three modular driving systems and three \gls{vla} driving stacks through \textbf{closed-loop testing} on the generated scenarios under both non-reactive and reactive traffic.
\end{enumerate}

\section{Related Work}

\begin{table}[t]
\caption{Comparison of Scenic scenario generation methods. \textbf{\sysname\ is the only compared method combining multimodal input and RAG with iterative generation and reactive traffic.}}
\label{tab:sota}
\vskip -0.25cm
\centering
\footnotesize
\renewcommand{\arraystretch}{0.92}
\setlength{\tabcolsep}{1.6pt}
\resizebox{\columnwidth}{!}{%
\begin{tabular}{@{}llc|ccc|cccc|c|c|c@{}}
\toprule
& \multirow{2}{*}{\textbf{Paper}} & \multirow{2}{*}{\textbf{UI}} &
\multicolumn{3}{c|}{\textbf{Input}} & \multicolumn{4}{c|}{\textbf{\glsentryshort{rag}}} &
\multirow{2}{*}{\textbf{G}} & \multirow{2}{*}{\textbf{Loop}} & \multirow{2}{*}{\textbf{Bench.}} \\
& & & \textbf{T} & \textbf{I} & \textbf{V} & \textbf{T} & \textbf{C} & \textbf{S} & \textbf{V} & & & \\
\midrule
\multirow{3}[2]{*}[0.5pt]{\rotatebox{90}{\scriptsize\textbf{Assemble}}}
& ChatScene~(\venue{chatscene}{CVPR'24}) & \xmark & \cmark & \xmark & \xmark & \xmark & \cmark & \xmark & \xmark & C & \hb{0} & \hb{1} \\[0.35ex]
& Ext-Scenic~(\venue{extscenic}{arXiv'26}) & \xmark & \cmark & \cmark & \xmark & \xmark & \xmark & \xmark & \xmark & C & \hb{0} & \hb{1} \\[0.35ex]
& TrafficAlign~(\venue{trafficalign}{CVPR'26}) & \xmark & \cmark & \xmark & \xmark & \xmark & \xmark & \xmark & \xmark & C & \hb{0} & \hb{1} \\
\midrule
\multirow{10}{*}{\rotatebox{90}{\scriptsize\textbf{Generation}}}
& ScenicNL~(\venue{scenicnl}{COLM'24}) & \xmark & \cmark & \xmark & \xmark & \xmark & \cmark & \xmark & \xmark & F & \hb{1} & \hb{0} \\
& Dashcam2Sim~(\venue{dashcam2sim}{arXiv'24}) & \xmark & \xmark & \xmark & \cmark & \xmark & \xmark & \xmark & \xmark & F & \hb{2} & \hb{0} \\
& Talk2Traffic~(\venue{talk2traffic}{CVPRW'25}) & \cmark & \cmark & \cmark & \xmark & \xmark & \cmark & \xmark & \xmark & C & \hb{1} & \hb{1} \\
& Rubavicius et al.~(\venue{convscenic}{ECAIW'25}) & \cmark & \cmark & \xmark & \xmark & \xmark & \cmark & \xmark & \xmark & F & \hb{1} & \hb{0} \\
& NL2Scenic~(\venue{nl2scenic}{arXiv'25}) & \xmark & \cmark & \xmark & \xmark & \xmark & \cmark & \xmark & \xmark & F & \hb{0} & \hb{0} \\
& ScenGE~(\venue{scenge}{AAAI'26}) & \xmark & \cmark & \xmark & \xmark & \cmark & \xmark & \xmark & \xmark & F & \hb{0} & \hb{2} \\
& ARISE~(\venue{arise}{IV'26}) & \xmark & \cmark & \xmark & \xmark & \xmark & \cmark & \xmark & \xmark & C & \hb{1} & \hb{1} \\
& Chat2Scenic~(\venue{chat2scenic}{IROS'26}) & \cmark & \cmark & \xmark & \xmark & \cmark & \cmark & \xmark & \xmark & I & \hb{1} & \hb{0} \\
& D-V2S~(\venue{dv2s}{arXiv'26}) & \xmark & \xmark & \xmark & \cmark & \xmark & \xmark & \xmark & \xmark & F & \hb{0} & \hb{0} \\
\rowcolor{gray!15}
\cellcolor{white} & \textbf{Ours} & \cmark & \cmark & \cmark & \cmark & \cmark & \cmark & \cmark & \cmark & \textbf{I} & \hb{4} & \hb{4} \\
\bottomrule
\end{tabular}}

\par\vspace{3pt}
{\scriptsize\raggedright
UI: user interaction. Input: T text, I image/sketch, V video.
\gls{rag}: T text, C code examples, S seed program, V video.
G: F full \glsentryshort{dsl}, C separate scenario components, I iterative generation.
Loop: \hb{0}\ open, \hb{1}\ code checks/human, \hb{2}\ indirect visual feedback, \hb{4}\ direct VLM feedback.
Bench.: \hb{0}\ none, \hb{1}\ modular \glsentryshort{ads}, \hb{2}\ plus end-to-end (\glsentryshort{e2e}) models, \mbox{\hb{4}\ plus reactive traffic}.\par}
\vskip -0.25cm
\end{table}

\begin{figure*}[t]
\centering
\includegraphics[width=\textwidth]{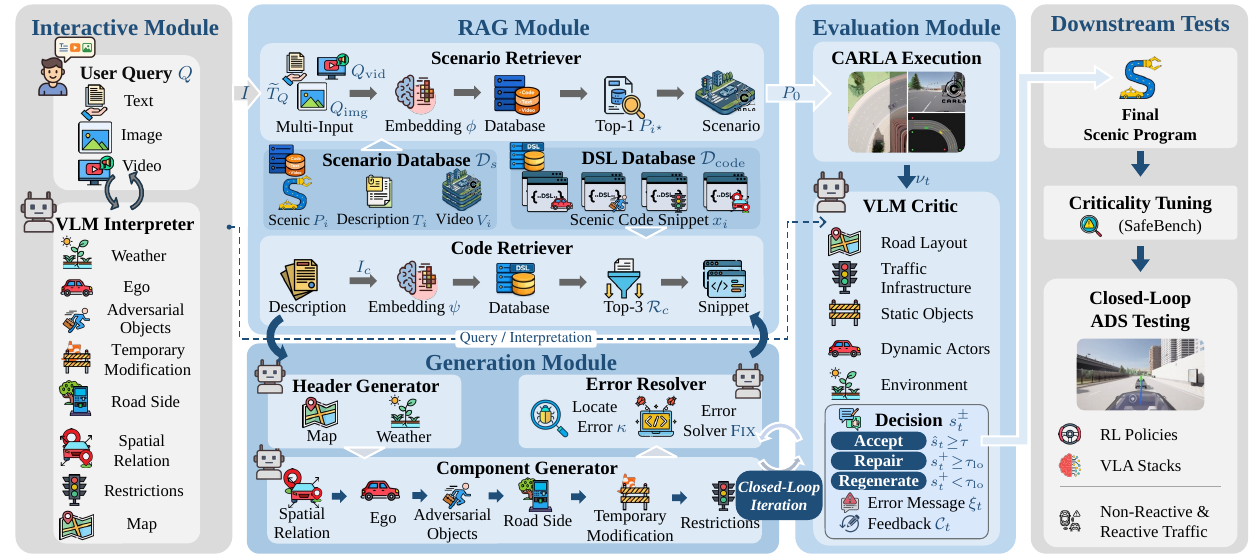}
\caption{\sysname\ overview. The \textbf{Interactive Module} interprets multimodal queries, and \textbf{RAG Module} retrieves seed Scenic programs and code snippets. After CARLA execution, the \textbf{Evaluation module's} \gls{vlm} critic assesses query alignment and either accepts the program or guides the \textbf{Generation Module} to repair its components or regenerate it. Final programs support closed-loop ADS testing.}
\label{fig:arch}
\end{figure*}
\subsection{Language Models for Scenario Generation}
\label{ssec:nearest}
Driving scenarios in CARLA~\citep{carla} can be defined through the Python API~\citep{scenariorunner}, OpenSCENARIO XML~\citep{openscenario}, or Scenic~\citep{scenic}. We focus on Scenic, whose probabilistic DSL explicitly encodes scenario components and constraints, providing a common representation for program generation, targeted refinement, and execution in CARLA. \cref{tab:sota} compares Scenic generation methods by multimodal input and retrieval, program construction, feedback, and ADS evaluation.

\textbf{Program generation.} ChatScene~\citep{chatscene}, Ext-Scenic~\citep{extscenic}, and TrafficAlign~\citep{trafficalign} assemble programs from predefined snippets, templates, or mappings, limiting generation to what these resources support. ScenicNL~\citep{scenicnl}, NL2Scenic~\citep{nl2scenic}, and D-V2S~\citep{dv2s} generate complete programs, requiring correct syntax and consistency across scenario components. Talk2Traffic~\citep{talk2traffic} generates components separately. Chat2Scenic~\citep{chat2scenic} uses \emph{iterative component generation}, conditioning each component on previously generated code to improve compatibility and compilation success. However, generation remains open-loop and text-only. Programs are neither executed nor repaired, so incorrect or misaligned components persist in the output. \sysname\ addresses this through iterative self-refinement.

\textbf{Feedback.} \textit{Code checks:} ScenicNL~\citep{scenicnl} and ARISE~\citep{arise} use compiler or execution errors for correction, addressing executability rather than rendered query alignment. \textit{Human feedback:} Talk2Traffic~\citep{talk2traffic} and conversational Scenic editors~\citep{convscenic} rely on users to inspect simulations and request changes. \textit{Indirect visual feedback:} Dashcam-to-Sim~\citep{dashcam2sim} converts differences between VLM-predicted video features into revision feedback through a rule-based similarity check. However, these feedback mechanisms do not directly evaluate rendered scenarios against query-specific criteria using a VLM. \sysname\ addresses this gap through direct VLM evaluation that identifies query mismatches and guides Scenic program repair.

\textbf{Multimodal input and retrieval.} D-V2S~\citep{dv2s} generates from video descriptions, Ext-Scenic~\citep{extscenic} extracts an intermediate DSL from sketches and narratives, and Dashcam-to-Sim~\citep{dashcam2sim} generates directly from video. Talk2Traffic~\citep{talk2traffic} converts visual inputs into text for snippet retrieval. \sysname\ matches interpreted query text against stored description--video representations linked to Scenic programs. Original query images and videos are embedded together with the interpreted query text for retrieval.

\textbf{Driving evaluation.} \cref{tab:sota} compares how generated scenarios are used to test driving systems. ChatScene~\citep{chatscene}, Talk2Traffic~\citep{talk2traffic}, TrafficAlign~\citep{trafficalign}, and ARISE~\citep{arise} evaluate \gls{rl} policies in SafeBench~\citep{safebench}. Ext-Scenic~\citep{extscenic} tests Autoware~\citep{autoware}, while ScenGE~\citep{scenge} also evaluates the \gls{e2e} LMDrive system~\citep{lmdrive}. However, none of the compared methods reports both VLA evaluation and closed-loop ADS testing under reactive traffic. \sysname\ addresses these gaps by evaluating three modular driving systems and three VLA driving stacks through closed-loop testing under non-reactive and reactive traffic.

\subsection{Self-Refining Agents}
\label{sec:selfimprove}
Self-refining agents use feedback to improve subsequent attempts, through direct output revision in Self-Refine~\citep{selfrefine} or retained reflections in Reflexion~\citep{reflexion}. In autonomous driving, DiLu~\citep{dilu} updates experience memory and Agent-Driver~\citep{agentdriver} revises trajectories after collision checks. EvoDrive~\citep{evodrive} focuses on adversarial scenario generation, evolving generators to expose driving-policy failures while preserving realism, but does not target alignment with a user's multimodal query. \sysname\ addresses this gap by iteratively refining Scenic programs using VLM feedback on rendered views and actor trajectories to align the generated scenarios with the user's multimodal query.

\section{The \sysname\ Framework}
\label{sec:overview}
To address the limited query-alignment feedback and multimodal retrieval, we propose \sysname. Its \textbf{four modules} combine multimodal retrieval with execution and visual feedback to generate Scenic programs that align with the user's query (Fig.~\ref{fig:arch}). The \textbf{Interactive Module} interprets queries containing any combination of text, images, and videos. The \textbf{RAG Module} uses this interpretation for \textbf{multimodal seed-program retrieval}, matching the query against scenario descriptions and rendered videos, and separately retrieves code snippets. After CARLA executes the seed scenic program, the \textbf{Evaluation Module} checks whether the rendered scenario matches the query, using a critic VLM to assess the rendered videos alongside actor trajectories. The framework can return the program directly or ask the \textbf{Generation Module} to repair specific scenario components or regenerate the program, starting a self-refining cycle. Each revision is executed and evaluated again.

\subsection{Query Interpretation}
\label{sec:logical-structure}
Within the \textbf{Interactive Module}, a \textbf{user query} $Q=(Q_{\mathrm{txt}},Q_{\mathrm{img}},Q_{\mathrm{vid}})$ contains text, images, or video in any combination. The \textbf{VLM Interpreter} extracts eight scenario elements following the order and labels in Fig.~\ref{fig:arch}. $W$ specifies \emph{Weather}, $E$ describes the \emph{Ego} vehicle and its maneuver, and $O$ describes \emph{Adversarial} objects and their behaviors. $\mathit{TM}$ represents \emph{Temporary Modification}, such as barriers, while $R$ describes \emph{Road Side} structures, such as buildings. $\mathit{SR}$ captures \emph{Spatial Relation}, including road layout and actor placement. $C$ specifies \emph{Restrictions} on initial conditions and termination, and $M$ selects the CARLA \emph{Map}.

The VLM Interpreter converts the query into a structured interpretation $I$, relating it to scenario elements:
{
\begin{equation}
\label{eq:full}
\begin{aligned}
I &= \textsc{Interpreter}(Q)
= \bigl(\underbrace{I_G}_{\text{header}},
\underbrace{I_L}_{\text{content}},
\underbrace{I_S}_{\text{summary}}\bigr),\\
I_L &= (I_E,I_O,I_{\mathit{TM}},I_R,I_{\mathit{SR}},I_C).
\end{aligned}
\end{equation}
}
Here, the program header specification $I_G$ contains interpreted weather $I_W$, map $I_M$, and simulator-header settings. The scenario content $I_L$ describes the remaining six elements, while $I_S$ summarizes the query. This interpretation guides retrieval and code generation.

\subsection{Retrieval}
\label{sec:rag}
\sysname\ retrieves complete \emph{Scenic programs} as seeds and reusable \emph{code snippets} as generation examples. Each corpus has its own embedding model and Milvus~\citep{milvus} index.

\textbf{Seed program retrieval.} We retrieve a starting program from a corpus of $N_s=200$ entries,
\begin{equation}
\label{eq:corpus-ss}
\mathcal D_s=\{(T_i,V_i,P_i)\}_{i=1}^{N_s}.
\end{equation}
Each entry contains a Scenic program $P_i$, its text description $T_i$, and a \gls{bev} video $V_i$ rendered by executing $P_i$ in CARLA. We use Qwen3-VL-Embedding-2B~\citep{qwen3vl}, denoted $\phi$, to embed each description and video together offline.

For retrieval, we combine the interpreted descriptions $I_S, I_E, I_O, I_{\mathit{SR}}, I_C$ into the query text $\widetilde T_Q$. The encoder embeds this text together with the available original query images $Q_{\mathrm{img}}$ and videos $Q_{\mathrm{vid}}$. Following the retrieval sequence in Fig.~\ref{fig:arch}, we compare this multimodal query embedding with the stored description--video embeddings and select the \textbf{Top-1 Scenic program} by cosine similarity:
{
\begin{equation}
\label{eq:rag}
i^\star=\operatorname*{arg\,max}_{1\le i\le N_s}
\cos\!\left(\phi(\widetilde T_Q,Q_{\mathrm{img}},Q_{\mathrm{vid}}),\phi(T_i,V_i)\right).
\end{equation}
}
We adapt the selected seed $P_{i^\star}$'s header to $I_G$ before execution. Retrieval comparisons are in Appendix~B.

\textbf{Code snippet retrieval.} For component generation and iterative self-refinement, the \textbf{Code Retriever} in Fig.~\ref{fig:arch} supplies few-shot Scenic code examples from the \textbf{DSL Database}. The database contains $922$ typed snippets and records $145$ source IDs,
{
\begin{equation}
\label{eq:corpus-code}
\mathcal D_{\mathrm{code}}=\{(d_i,x_i,\ell_i)\}_{i=1}^{N_{\mathrm{code}}},\quad N_{\mathrm{code}}=922.
\end{equation}
}
Each entry contains a short natural-language description $d_i$, its corresponding Scenic code snippet $x_i$, and a component-type label $\ell_i$. We embed the descriptions offline using the text encoder $\psi$, all-MiniLM-L6-v2~\citep{sbert}, and store the embeddings in a separate Milvus index.

For each scenario component $c\in\{E,O,\mathit{TM},R,\mathit{SR},C\}$, we take its interpreted description $I_c$ from the scenario content $I_L$. The Code Retriever filters candidates by snippet type, where $f(c)$ maps component $c$ to its database type, and selects up to three candidates with the highest cosine similarity between $\psi(I_c)$ and $\psi(d_i)$:
{
\begin{equation}
\label{eq:snip}
(i_1^c,i_2^c,i_3^c)=\operatorname*{top\,3}_{\substack{i\in\{1,\ldots,N_{\mathrm{code}}\}\\\ell_i=f(c)}}
\cos\!\left(\psi(I_c),\psi(d_i)\right).
\end{equation}
}
The retrieved snippet set $\mathcal R_c=\{x_{i_1^c},x_{i_2^c},x_{i_3^c}\}$ guides Scenic code generation and repair in the Generation Module (Sec.~\ref{sec:repair}). For components containing multiple actors or objects, retrieval is performed separately for each item using its interpreted description.

\subsection{Evaluation -- Execution and Visual Criticism}
\label{sec:sim}
\label{sec:evaluator}
\sysname\ refines programs over rounds $t=0,\ldots,t_{\max}$, starting from the retrieved seed $P_0=P_{i^\star}$. Each candidate $P_t$ is checked for executability and, if permitted, executed in CARLA. CARLA records \emph{BEV}, \emph{labeled top-down}, and \emph{FPV} views, together with \emph{actor trajectories}. We denote observations by $\nu_t$ and execution errors by $\xi_t$. If execution fails, $\xi_t$ guides program repair (Sec.~\ref{sec:repair}). Otherwise, the \textbf{VLM critic} evaluates $\nu_t$ against the \textbf{user query} $Q$.
\begin{figure*}[!t]
\centering
\includegraphics[width=\textwidth]{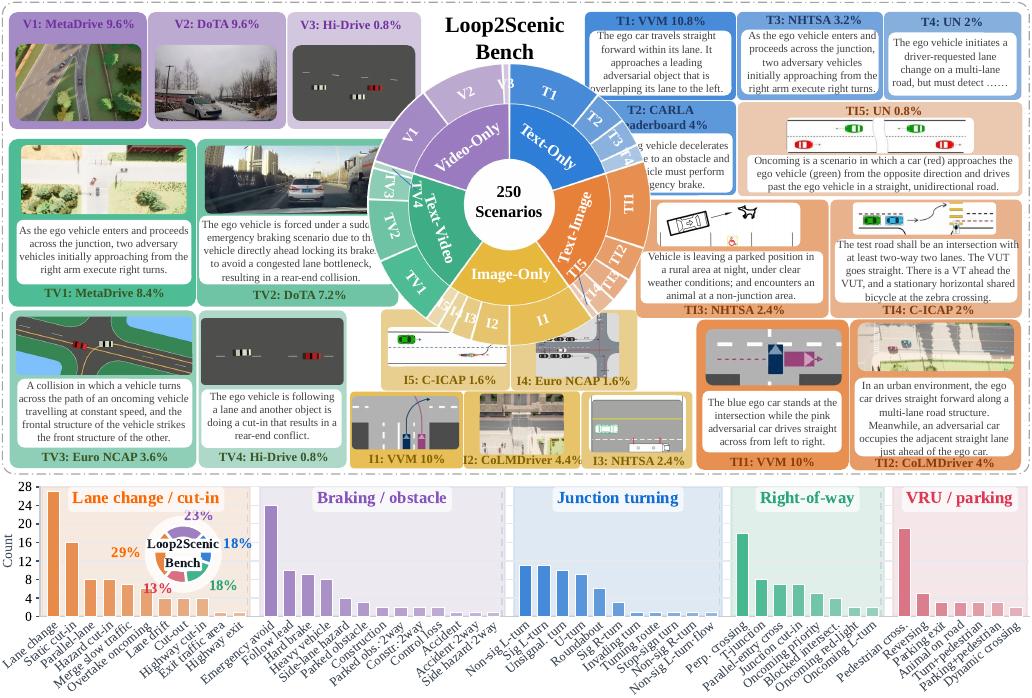}
\caption{The $250$-query \sysname\ benchmark. Inputs and sources (top), coverage (bottom). VRU denotes vulnerable road user.}
\label{fig:sunburst}
\end{figure*}

\textbf{VLM critic assessment.} The VLM critic derives query-specific criteria once and reuses them across refinement rounds. Criteria check properties of scenario elements, such as weather $W$, ego $E$, adversarial objects $O$, and temporary modifications $\mathit{TM}$. Each entity $\eta$ has one or more criteria $j$ describing its required properties. For example, a motorcycle is one entity, with separate criteria for its type, initial position, and motion. For scoring, criteria are grouped into \emph{five evaluation layers}, indexed by $\lambda$ and adapted from the layered scenario model~\citep{scholtes6layer}: \emph{Road Layout}, \emph{Traffic Infrastructure}, \emph{Static Objects}, \emph{Dynamic Actors}, and \emph{Environment} (Fig.~\ref{fig:arch}). Road layout, traffic infrastructure, and environment each form one entity for aggregation. The critic derives criteria from the query text, falling back to the interpreted scenario content $I_L$ and summary $I_S$ when text is absent or yields no criteria.

For candidate $P_t$, the critic assesses the rendered views and actor trajectories $\nu_t$. For each criterion $j$, it assigns lower and upper satisfaction bounds $(v_{t,j}^-,v_{t,j}^+)=(1,1)$ if met, $(0,0)$ if unmet, and $(0,1)$ if unobservable. We average the lower and upper verdict bounds separately across criteria for each entity, across entities within each evaluation layer, and finally across applicable layers,
\begin{equation}
\label{eq:evaluator}
s_t^{\pm}=100\operatorname{mean}_{\lambda}\,\operatorname{mean}_{\eta\in\lambda}\,\operatorname{mean}_{j\in\eta}\,v_{t,j}^{\pm}\in[0,100].
\end{equation}
This yields lower and upper scalar scores $s_t^-,s_t^+\in[0,100]$, with $\pm$ denoting separate aggregation over entities and layers with applicable criteria. Only entities and layers with applicable criteria contribute. Unobservable criteria count as unmet in $s_t^-$ and met in $s_t^+$.

\textbf{Feedback for refinement.} The acceptance threshold is $\tau$. To encourage safety-critical interactions, we prevent acceptance of recordings that are too short or keep actors too far apart. Specifically, we cap the adjusted acceptance score at $\hat s_t=\min(s_t^-,\tau-10)$ if the recording lasts less than $5$\,s or the minimum measured ego-to-actor distance exceeds $40$\,m. Otherwise, $\hat s_t=s_t^-$. Missing measurements do not trigger this check. Unmet criteria are mapped to the scenario components that may require revision, forming the \emph{repair set} $\mathcal C_t$. Simulation duration and actor-distance checks can add components to this set. The critic accepts a candidate when $\hat s_t\ge\tau$, requiring sufficient alignment without credit for unobservable criteria. Acceptance at $t=0$ returns the \textbf{retrieved seed} directly. Otherwise, the upper score $s_t^+$, which counts unobservable criteria as met, determines the next action using a second threshold $\tau_{\mathrm{lo}}<\tau$. The critic selects \textbf{repair} when $s_t^+\ge\tau_{\mathrm{lo}}$ and \textbf{regeneration} when $s_t^+<\tau_{\mathrm{lo}}$. The Generation Module carries out this decision (Sec.~\ref{sec:repair}). More details appear in Appendix~E.

\begin{figure*}[!t]
\centering
    \includegraphics[width=\textwidth]{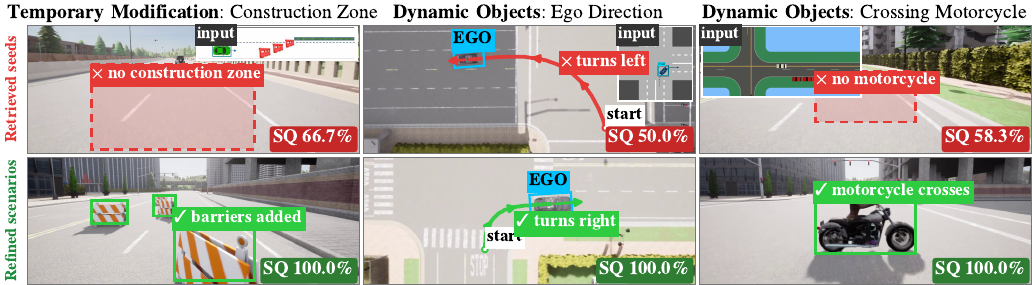}
    \caption{\textbf{Examples of visual refinement.} Retrieved seeds (top) and refined scenarios (bottom). \glsentryshort{sq} denotes Scenario Quality.}
    \label{fig:looplayers}
\end{figure*}

\subsection{Program Generation and Refinement}
\label{sec:paths}
\label{sec:repair}
Following the critic's decision, \textbf{repair} regenerates components listed in both the \emph{input interpretation} and the \emph{repair set} $\mathcal C_t$, while retaining the remaining components. \textbf{Regeneration} generates all components in $I_L$. Both use interpreted descriptions, retrieved code examples, and previously assembled components.

\textbf{Iterative component generation.} The \textbf{Header Generator} uses $I_G$ to construct the program header. The \textbf{Component Generator} then assembles spatial relations $\mathit{SR}$, ego $E$, adversarial objects $O$, roadside structures $R$, temporary modifications $\mathit{TM}$, and restrictions $C$ in the order shown in Fig.~\ref{fig:arch}. Each generation step receives $I_c$, retrieved snippets $\mathcal R_c$, and the Scenic code assembled so far as prompt context. This code, denoted $P_{t+1}^{\prec c}$, contains the header and previously generated or extracted components, allowing later components to reference earlier definitions. For each populated component $c$, the refinement update is
\begin{equation}
\label{eq:repair}
p_{t+1}^{c}=\begin{cases}
\textsc{Ext}(I_c,P_t,P_{t+1}^{\prec c}) & \text{if }s_t^+\!\ge\tau_{\mathrm{lo}},\ c\notin\mathcal C_t,\\[2pt]
\textsc{Gen}(I_c,\mathcal R_c,P_{t+1}^{\prec c}) & \text{otherwise.}
\end{cases}
\end{equation}
Here, $p_{t+1}^{c}$ denotes the Scenic code for component $c$ in the next candidate. $\textsc{Ext}$ and $\textsc{Gen}$ are prompting operations performed by the \textbf{Component Generator's language model}: $\textsc{Ext}$ extracts an existing component from the current program, while $\textsc{Gen}$ generates a component from its interpreted description, retrieved snippets, and previously assembled code. The Code Retriever selects up to three Scenic snippets matched to the component description as few-shot examples for the Component Generator, implementing \glsentrylong{codeicl} (\glsentryshort{codeicl}; Sec.~\ref{sec:rag}).\glsunset{codeicl}

\textbf{Execution-error repair.} After each update, the \textbf{Error Resolver} (Fig.~\ref{fig:arch}) makes up to three additional $\textsc{Fix}$ calls for compilation or sampling failures outside the refinement budget. Persistent failures skip simulation. If execution fails, \textbf{Locate Error} $\kappa$ identifies a component from diagnostics $\xi_t$, and the resolver computes $P_{t+1}=\textsc{Fix}(P_t,\xi_t,\kappa(\xi_t))$, consuming one refinement update.

\textbf{Stopping and output selection.} Revisions passing the checks are executed and, if successful, assessed again. The loop stops when $\hat s_t\ge\tau$ or after $t_{\max}$ updates. Among scored programs without execution errors, it returns the one with the highest $\hat s_t$, preferring the latest revision on ties. If none exists, it returns the latest error-free revision or attempts the original stored seed as a fallback.

\textbf{Prompting techniques.}\label{sec:prompting}\label{sec:rsi}
We focus on an agentic framework that coordinates query interpretation, retrieval, generation, and evaluation through prompting. Earlier-pipeline prompting ablations appear in Appendix~D, critic criteria in Appendix~E, and prompt descriptions in Appendix~F.

\section{\sysname\ Bench}
\label{sec:benchmark}
The compared SOTA methods lack a unified multimodal benchmark for scenario executability and query alignment. For example, Chat2Scenic~\citep{chat2scenic} benchmarks only $123$ text-based queries. We therefore curate \textbf{250 safety-critical driving queries across five input modalities}, with $50$ each for text, image, image--text, video, and video--text (Fig.~\ref{fig:sunburst}, top). The queries draw from \textbf{14 public sources}, including simulator renders~\citep{metadrive,colmdriver,carlaleaderboard,hidrive}, scenario catalogs~\citep{vvm}, regulations and testing protocols~\citep{nhtsaprecrash,euroncap,unece157,cicap}, and real-world crash videos~\citep{dota}. No benchmark input file duplicates one in the audited \textbf{Scenario Database}.

Fig.~\ref{fig:sunburst} (bottom) summarizes $301$ scenario-type tags across the $250$ queries, covering lane changes and cut-ins ($85$ queries), braking and obstacles ($59$), junction turning ($52$), right-of-way interactions ($48$), and vulnerable road users and parking ($37$). Categories overlap, with $30$ queries spanning multiple categories. Using this benchmark, we compare the quality of scenarios generated by \sysname\ and four SOTA methods in Sec.~\ref{sec:exp}. Construction and overlap audit: Appendix~C.

\begin{table*}[!t]
    \centering
    \begin{minipage}{\textwidth}
    \centering
    \caption{Scenic generation comparison and ablations.}
    \label{tab:genquality}
    \footnotesize
    \setlength{\tabcolsep}{1.4pt}
    \renewcommand{\arraystretch}{0.88}   %
    \definecolor{ourshl}{RGB}{198,224,180}
    \begin{tabular}{l cccc cccccc c}
    \toprule
    & & & & & \multicolumn{6}{c}{\textbf{Scenario Alignment (\%)}$\uparrow$} & \\
    \cmidrule(lr){6-11}
    \textbf{Method} & \textbf{\glsentryshort{gsr}(\%)}$\uparrow$ & \colorbox{blue!15}{\textbf{\glsentryshort{csr}(\%)}$\uparrow$} & \textbf{\glsentryshort{rt}(s)}$\downarrow$ & \textbf{Tokens}$\downarrow$ & \textbf{RD}$\uparrow$ & \textbf{TI}$\uparrow$ & \textbf{TM}$\uparrow$ & \textbf{DO}$\uparrow$ & \textbf{EN}$\uparrow$ & \textbf{\glsentryshort{sq}}$\uparrow$ & \colorbox{blue!15}{\textbf{\glsentryshort{fa}(\%)}$\uparrow$} \\
    \midrule
    ChatScene~\citep{chatscene} (retrieval-assemble, components)     & 87.6 & 29.2 & 839 & 24,871 & 90.2 & 75.0 & 87.5 & 58.6 & 86.7 & 76.6 & 22.4 \\
    ScenicNL~\citep{scenicnl} (generation, full DSL)       & 100.0 & 29.6 & 851 & 33,936 & 83.1 & 61.1 & 91.7 & 66.3 & 91.4 & 78.1 & 23.1 \\
    NL2Scenic~\citep{nl2scenic} (generation, full DSL)     & 97.2 & 26.4 & 899 & 30,575 & 96.5 & 75.0 & 83.3 & 83.7 & 93.1 & 90.6 & 23.9 \\
    Chat2Scenic~\citep{chat2scenic} (generation, iterative components) & 100.0 & 65.2 & 1274 & 74,893 & 91.1 & 80.0 & 71.9 & 71.2 & 96.4 & 83.6 & 54.5 \\
    \midrule
    \sysname\ (without retrieval and loop) & 100.0 & 60.8 & 260 & 97,917 & 91.9 & 73.1 & 53.6 & 68.3 & 99.4 & 83.0 & 50.5 \\
    \sysname\ (without loop, 0 rounds) & 100.0 & 100.0 & 533 & 73,119 & 86.0 & 79.1 & 40.0 & 44.7 & 96.3 & 70.5 & 70.5 \\
    \sysname\ (full, 1 round) & 100.0 & 100.0 & 619 & 121,799 & 87.2 & 70.9 & 62.5 & 55.1 & 98.3 & 75.7 & 75.7 \\
    \sysname\ (full, 3 rounds)     & 100.0 & 100.0 & 862 & 204,417 & 88.0 & 73.3 & 65.0 & 62.2 & 98.3 & 79.0 & 79.0 \\
    \rowcolor{ourshl}
    \sysname\ (full, 5 rounds)     & 100.0 & 100.0 & 1085 & 279,516 & 88.8 & 75.6 & 80.0 & 63.6 & 98.8 & 80.2 & \textbf{80.2} \\
    \bottomrule
    \end{tabular}

    \par\smallskip
    {\raggedright\scriptsize
    $250$ queries, Qwen3.8-Max. GSR/CSR: Generation/Compilation Success Rate. FA: Framework Accuracy. RT: Response Time. SQ: Scenario Quality. RD: Road Layout. TI: Traffic Infrastructure. TM: Temporary Modifications. DO: Dynamic Objects. EN: Environment. Rounds: refinement updates (default: five). Costs cover model calls per program.\par}
    \end{minipage}
\end{table*}

\section{Experiments}
\label{sec:exp}
We evaluate generated-scenario quality and safety-criticality, and conduct closed-loop ADS testing with three VLA driving approaches and three RL policies.

\begin{table*}[!t]
    \centering
    \begin{minipage}{\textwidth}
    \centering
    \caption{Safety-criticality evaluation with SafeBench.}
    \label{tab:safety}
    \footnotesize
    \setlength{\tabcolsep}{1.05pt}
    \renewcommand{\arraystretch}{0.92}   %
    \definecolor{ourshl}{RGB}{198,224,180}
    \begin{tabular}{l c cccc ccc ccc c cccc}
    \toprule
    & & \multicolumn{4}{c}{\textbf{Safety}} & \multicolumn{3}{c}{\textbf{Functionality}} & \multicolumn{3}{c}{\textbf{Etiquette}} & & \multicolumn{4}{c}{\textbf{vs.\ \sysname\ (same queries, 5 rounds)$^\ast$}} \\
    \cmidrule(lr){3-6}\cmidrule(lr){7-9}\cmidrule(lr){10-12}\cmidrule(lr){14-17}
    \textbf{Method} & \colorbox{blue!15}{$\mathbf{N}$} & \textbf{\glsentryshort{cr}}$\uparrow$ & \textbf{\glsentryshort{rr}}$\uparrow$ & \textbf{\glsentryshort{ss}}$\uparrow$ & \textbf{\glsentryshort{orate}}$\uparrow$ & \textbf{\glsentryshort{rf}}$\downarrow$ & \textbf{\glsentryshort{comp}}$\downarrow$ & \textbf{\glsentryshort{ts}}$\uparrow$ & \textbf{\glsentryshort{acc}}$\uparrow$ & \textbf{\glsentryshort{yv}}$\uparrow$ & \textbf{\glsentryshort{li}}$\uparrow$ & \colorbox{blue!15}{\textbf{\glsentryshort{os}}$\downarrow$} & \textbf{SAC}$\downarrow$ & \textbf{PPO}$\downarrow$ & \textbf{TD3}$\downarrow$ & \textbf{OS}$\downarrow$ \\
    \midrule
    ChatScene~\citep{chatscene}     & 73 & 0.290 & 0.062 & 0.062 & 0.020 & 0.894 & 0.619 & 0.079 & 0.297 & 0.194 & 0.053 & 0.804 & 0.767/\textbf{0.646} & 0.832/\textbf{0.684} & 0.812/\textbf{0.756} & 0.804/\textbf{0.695} \\
    ScenicNL~\citep{scenicnl}       & 73 & 0.329 & 0.167 & 0.014 & 0.022 & 0.830 & 0.496 & 0.064 & 0.323 & 0.196 & 0.082 & 0.769 & 0.711/\textbf{0.631} & 0.799/\textbf{0.705} & 0.796/\textbf{0.792} & 0.769/\textbf{0.709} \\
    NL2Scenic~\citep{nl2scenic}     & 64 & 0.247 & 0.148 & 0.049 & 0.021 & 0.857 & 0.688 & 0.121 & 0.297 & 0.281 & 0.090 & 0.814 & 0.755/\textbf{0.624} & 0.850/\textbf{0.681} & 0.837/\textbf{0.793} & 0.814/\textbf{0.699} \\
    Chat2Scenic~\citep{chat2scenic} & 162 & 0.325 & 0.299 & 0.069 & 0.012 & 0.819 & 0.559 & 0.087 & 0.307 & 0.220 & 0.080 & 0.754 & 0.710/\textbf{0.681} & 0.769/\textbf{0.739} & 0.784/\textbf{0.782} & 0.754/\textbf{0.734} \\
    \midrule
    \sysname\ (3 rounds) & \textbf{250} & 0.357 & 0.317 & 0.063 & 0.015 & 0.814 & 0.566 & 0.087 & 0.322 & 0.203 & 0.109 & 0.737 & 0.679 & 0.733 & 0.799 & 0.737 \\
    \rowcolor{ourshl}
    \sysname\ (5 rounds) & \textbf{250} & 0.373 & 0.331 & 0.066 & 0.017 & 0.814 & 0.536 & 0.085 & 0.326 & 0.198 & 0.104 & \textbf{0.725} & 0.667 & 0.711 & 0.798 & 0.725 \\
    \bottomrule
    \end{tabular}

    \par\smallskip
    {\raggedright\scriptsize
    $N$: available scenarios. \glsentryshort{cr}: \glsentrylong{cr}. \glsentryshort{rr}: \glsentrylong{rr}. \glsentryshort{ss}: \glsentrylong{ss}. \glsentryshort{orate}: \glsentrylong{orate}. \glsentryshort{rf}: \glsentrylong{rf}. \glsentryshort{comp}: \glsentrylong{comp}. \glsentryshort{ts}: \glsentrylong{ts}. \glsentryshort{acc}: \glsentrylong{acc}. \glsentryshort{yv}: \glsentrylong{yv}. \glsentryshort{li}: \glsentrylong{li}. \glsentryshort{os}: \glsentrylong{os}.
    Mean over SAC, PPO, and TD3 after tuning against SAC. Arrows indicate greater scenario criticality. $^\ast$Baseline rows report baseline/\sysname\ OS on the baseline's $N$ queries. \sysname\ rows report OS on all $250$ queries.\par}
    \end{minipage}
\end{table*}

\subsection{Experimental Setup}
\textbf{Compared methods and settings.} We compare \sysname\ with four SOTA methods with publicly available code: ChatScene, ScenicNL, NL2Scenic, and Chat2Scenic (\cref{tab:sota}). All five methods use Qwen3.8-Max~\citep{qwen38} (thinking). For image-only and video-only queries, a VLM generates textual descriptions for the text-based baselines. \sysname\ uses $t_{\max}=5$, $\tau=90$, and $\tau_{\mathrm{lo}}=60$. See Appendix~A for details.

\textbf{Generation metrics.} \Gls{gsr} and \glsentrylong{csr} (\glsentryshort{csr}) measure the fractions of queries yielding generated and executable Scenic programs, respectively. We assess query alignment for executable programs. To reduce reliance on manual scoring, we use a separate \gls{vlm} judge (Qwen3.8-Max) to evaluate all methods against the same human-written criteria (Appendix~E). The criteria cover five layers: Road Layout (RD), Traffic Infrastructure (TI), Temporary Modifications (TM), Dynamic Objects (DO), and Environment (EN). \Gls{sq} averages applicable layer scores over executed outputs. \Gls{fa} combines query alignment with execution coverage, assigning zero to queries without executable outputs. With percentage-valued scores, $\mathrm{FA}=\mathrm{CSR}\times\mathrm{SQ}/100$. We report \gls{rt} and token usage per query.

\textbf{Driving metrics.} We assess scenario safety-criticality with SafeBench~\citep{safebench}, whose \gls{os} aggregates the tested policy's safety, functionality, and etiquette metrics (lower is more critical), and driving performance with Bench2Drive~\citep{bench2drive}, using driving score (DS) and success rate (SR) (Appendix~G).

\subsection{Scenario Generation}
\label{ssec:genquality}
\emph{Qualitative performance.} Fig.~\ref{fig:looplayers} illustrates how closed-loop visual feedback improves query alignment. Refinement adds missing construction barriers, corrects the ego maneuver, and introduces a missing crossing motorcycle. \emph{Quantitative performance.} \cref{tab:genquality} compares generation success, executability, and query alignment. The baselines generate Scenic programs for $87.6$--$100\%$ of queries, but achieve only $26.4$--$65.2\%$ CSR. \sysname\ achieves both $100\%$ GSR and $100\%$ CSR across all $250$ queries, alongside the highest FA of $80.2\%$, compared with $54.5\%$ for the strongest baseline, Chat2Scenic. Meanwhile, despite multiple refinement rounds and $3.7\times$ higher token usage, \sysname\ has comparable measured response time to Chat2Scenic ($1{,}085$ versus $1{,}274$\,s). The following ablation examines the contributions of retrieval and self-refinement.

\textbf{Ablation study.} \cref{tab:genquality} further examines how retrieval and self-refinement contribute to executability and query alignment. \emph{1) Without retrieval and closed-loop refinement,} direct generation with execution-error repair leaves many queries without executable programs ($60.8\%$ CSR). \emph{2) With retrieval but without refinement,} seed reuse and fallback achieve full executability, but query alignment remains limited ($70.5\%$ FA). \emph{3) With retrieval and closed-loop refinement,} FA increases from $70.5\%$ without refinement to $75.7\%$, $79.0\%$, and $80.2\%$ after one, three, and five rounds, respectively, while CSR remains $100\%$. From three to five rounds, unchanged retrieved seeds decrease from $97$ to $82$, while repaired seeds increase from $88$ to $91$ and programs generated from the query increase from $65$ to $77$. Thus, the larger budget returns fewer unchanged seeds and more revised or regenerated programs. Further analyses appear in Appendix~D.

\textbf{Takeaway.} Multimodal retrieval provides an executable starting point, while closed-loop visual feedback guides component repair and regeneration to improve query alignment. Together, these mechanisms enable \sysname\ to achieve $80.2\%$ FA, compared with $54.5\%$ for the strongest baseline under the evaluated pipeline settings.

\subsection{Safety-Critical Testing}
\label{ssec:safety}
To evaluate scenario safety-criticality, we use SafeBench~\citep{safebench} (Fig.~\ref{fig:arch}, downstream tests), which, following ChatScene~\citep{chatscene}, adapts each Scenic program to a recorded ego route, tunes its adversarial parameters against a pretrained Soft Actor-Critic (SAC) driving policy~\citep{sac}, and evaluates the resulting scenarios using three state-input RL driving policies: SAC, Proximal Policy Optimization (PPO)~\citep{ppo}, and Twin Delayed Deep Deterministic policy gradient (TD3)~\citep{td3}. Across all $250$ generated scenarios, \sysname\ achieves a lower observed mean OS than the baselines on their available scenarios (\cref{tab:safety}, left). Mean OS decreases from $0.737$ at three rounds to $0.725$ at five, indicating more critical scenarios with the larger refinement budget. On matched queries (\cref{tab:safety}, right), five-round \sysname\ achieves lower OS than all four baselines under each RL policy: relative OS reductions across the four baselines range from $4.1$--$17.4\%$ for SAC, $3.9$--$19.9\%$ for PPO, and $0.3$--$6.9\%$ for TD3, with $2.7$--$14.1\%$ lower policy-averaged OS. Detailed results appear in Appendix~G. This trend is consistent with feedback checks that discourage short runs or distant actors (Sec.~\ref{sec:evaluator}).

\textbf{Takeaway.} Closed-loop feedback combines visual assessment with interaction checks to guide self-refinement through targeted repair and regeneration. With five refinement rounds, \sysname\ achieves the lowest observed OS across three RL policies on matched queries, with policy-averaged scores $2.7$--$14.1\%$ lower than the four baselines.

\subsection{Closed-Loop ADS Testing}
\label{ssec:vla}
\begin{figure}[!t]
    \centering
    \includegraphics[width=\linewidth]{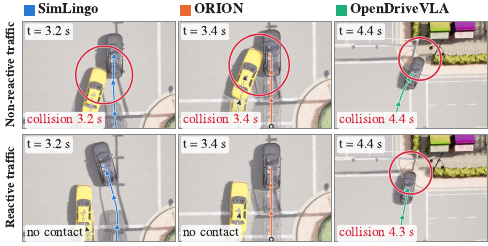}
    \caption{\glsentryshort{vla} evaluation in a scenario generated from an image-only query: non-reactive (top) and reactive traffic (bottom).}
    \label{fig:vla}
\par\smallskip
    \centering
    \captionof{table}{Driving performance at three and five rounds.}
    \label{tab:vla}
    \footnotesize
    \setlength{\tabcolsep}{1pt}
    \renewcommand{\arraystretch}{0.88}   %
    \begin{tabular}{@{}c@{\hspace{2pt}}lcccc@{}}
    \toprule
    & \textbf{Policy} & \colorbox{blue!15}{\textbf{DS}$\uparrow$} & SR (\%)$\uparrow$ & Eff.$\uparrow$ & Comf.$\uparrow$ \\
    \midrule
    \rowcolor{gray!15}
    \multicolumn{6}{l}{\textit{Non-reactive traffic}}\\
    \multirow{3}{*}{\rotatebox{90}{\scriptsize\textbf{VLA}}} & SimLingo~\citep{simlingo} & \textcolor{blue!65!black}{43.6}\,/\,\textcolor{orange!65!black}{39.6} & \textcolor{blue!65!black}{\textbf{26.6}}\,/\,\textcolor{orange!65!black}{\textbf{23.6}} & \textcolor{blue!65!black}{\textbf{236.8}}\,/\,\textcolor{orange!65!black}{\textbf{231.9}} & \textcolor{blue!65!black}{\textbf{37.8}}\,/\,\textcolor{orange!65!black}{\textbf{41.6}} \\
    & ORION~\citep{orion} & \textcolor{blue!65!black}{\textbf{50.1}}\,/\,\textcolor{orange!65!black}{\textbf{48.2}} & \textcolor{blue!65!black}{20.6}\,/\,\textcolor{orange!65!black}{19.6} & \textcolor{blue!65!black}{134.0}\,/\,\textcolor{orange!65!black}{132.2} & \textcolor{blue!65!black}{10.1}\,/\,\textcolor{orange!65!black}{9.9} \\
    & OpenDriveVLA~\citep{opendrivevla} & \textcolor{blue!65!black}{32.0}\,/\,\textcolor{orange!65!black}{28.8} & \textcolor{blue!65!black}{9.4}\,/\,\textcolor{orange!65!black}{7.6} & \textcolor{blue!65!black}{230.1}\,/\,\textcolor{orange!65!black}{227.3} & \textcolor{blue!65!black}{3.9}\,/\,\textcolor{orange!65!black}{4.7} \\
    \midrule
    \multirow{3}{*}{\rotatebox{90}{\scriptsize\textbf{RL}}} & SAC$^\dagger$~\citep{sac} & \textcolor{blue!65!black}{39.3}\,/\,\textcolor{orange!65!black}{37.4} & \textcolor{blue!65!black}{16.8}\,/\,\textcolor{orange!65!black}{14.4} & \textcolor{blue!65!black}{\textbf{236.5}}\,/\,\textcolor{orange!65!black}{\textbf{237.6}} & \textcolor{blue!65!black}{\textbf{41.8}}\,/\,\textcolor{orange!65!black}{\textbf{42.8}} \\
    & PPO$^\dagger$~\citep{ppo} & \textcolor{blue!65!black}{\textbf{52.4}}\,/\,\textcolor{orange!65!black}{\textbf{47.3}} & \textcolor{blue!65!black}{\textbf{23.8}}\,/\,\textcolor{orange!65!black}{\textbf{17.8}} & \textcolor{blue!65!black}{193.1}\,/\,\textcolor{orange!65!black}{193.5} & \textcolor{blue!65!black}{27.4}\,/\,\textcolor{orange!65!black}{27.4} \\
    & TD3$^\dagger$~\citep{td3} & \textcolor{blue!65!black}{46.2}\,/\,\textcolor{orange!65!black}{43.3} & \textcolor{blue!65!black}{15.8}\,/\,\textcolor{orange!65!black}{13.8} & \textcolor{blue!65!black}{163.0}\,/\,\textcolor{orange!65!black}{149.9} & \textcolor{blue!65!black}{38.2}\,/\,\textcolor{orange!65!black}{39.0} \\
    \midrule
    \rowcolor{gray!15}
    \multicolumn{6}{l}{\textit{Reactive traffic}}\\
    \multirow{3}{*}{\rotatebox{90}{\scriptsize\textbf{VLA}}} & SimLingo & \textcolor{blue!65!black}{43.6}\,/\,\textcolor{orange!65!black}{39.9} & \textcolor{blue!65!black}{\textbf{27.8}}\,/\,\textcolor{orange!65!black}{\textbf{24.6}} & \textcolor{blue!65!black}{\textbf{252.7}}\,/\,\textcolor{orange!65!black}{\textbf{250.9}} & \textcolor{blue!65!black}{\textbf{39.2}}\,/\,\textcolor{orange!65!black}{\textbf{42.6}} \\
    & ORION & \textcolor{blue!65!black}{\textbf{51.3}}\,/\,\textcolor{orange!65!black}{\textbf{49.2}} & \textcolor{blue!65!black}{21.0}\,/\,\textcolor{orange!65!black}{20.8} & \textcolor{blue!65!black}{138.9}\,/\,\textcolor{orange!65!black}{138.0} & \textcolor{blue!65!black}{11.1}\,/\,\textcolor{orange!65!black}{10.7} \\
    & OpenDriveVLA & \textcolor{blue!65!black}{30.8}\,/\,\textcolor{orange!65!black}{28.2} & \textcolor{blue!65!black}{9.0}\,/\,\textcolor{orange!65!black}{7.2} & \textcolor{blue!65!black}{241.7}\,/\,\textcolor{orange!65!black}{239.9} & \textcolor{blue!65!black}{4.5}\,/\,\textcolor{orange!65!black}{5.1} \\
    \midrule
    \multirow{3}{*}{\rotatebox{90}{\scriptsize\textbf{RL}}} & SAC$^\dagger$ & \textcolor{blue!65!black}{42.3}\,/\,\textcolor{orange!65!black}{40.4} & \textcolor{blue!65!black}{19.2}\,/\,\textcolor{orange!65!black}{17.0} & \textcolor{blue!65!black}{\textbf{254.9}}\,/\,\textcolor{orange!65!black}{\textbf{253.4}} & \textcolor{blue!65!black}{\textbf{42.0}}\,/\,\textcolor{orange!65!black}{\textbf{42.7}} \\
    & PPO$^\dagger$ & \textcolor{blue!65!black}{\textbf{53.6}}\,/\,\textcolor{orange!65!black}{\textbf{49.1}} & \textcolor{blue!65!black}{\textbf{25.0}}\,/\,\textcolor{orange!65!black}{\textbf{20.0}} & \textcolor{blue!65!black}{205.9}\,/\,\textcolor{orange!65!black}{203.4} & \textcolor{blue!65!black}{27.6}\,/\,\textcolor{orange!65!black}{27.5} \\
    & TD3$^\dagger$ & \textcolor{blue!65!black}{49.3}\,/\,\textcolor{orange!65!black}{45.6} & \textcolor{blue!65!black}{19.6}\,/\,\textcolor{orange!65!black}{16.6} & \textcolor{blue!65!black}{174.8}\,/\,\textcolor{orange!65!black}{161.3} & \textcolor{blue!65!black}{36.9}\,/\,\textcolor{orange!65!black}{37.0} \\
    \bottomrule
    \end{tabular}

    \par\smallskip
    \parbox{\linewidth}{\scriptsize
    \textcolor{blue!65!black}{3 rounds} / \textcolor{orange!65!black}{5 rounds}. DS: Driving Score. SR: Success Rate. Eff.: Efficiency. Comf.: Comfort. Higher is better for the policy. $^\dagger$State-input RL policies.}
\end{figure}

After SafeBench adversarial tuning, we use the resulting $250$ scenarios for closed-loop ADS testing, extending \emph{non-reactive traffic} to \emph{reactive traffic}. We retain scripted vehicles' Scenic behaviors and constrain their longitudinal control with an \emph{Intelligent Driver Model (IDM)} term~\citep{idm}, allowing them to brake for actors in their path. Fig.~\ref{fig:vla} compares the behavior of three VLA driving stacks, SimLingo~\citep{simlingo}, ORION~\citep{orion}, and OpenDriveVLA~\citep{opendrivevla}, in a generated intersection scenario. Under \emph{non-reactive traffic}, another vehicle drives into SimLingo and ORION, while under \emph{reactive traffic}, braking avoids these contacts.
\cref{tab:vla} reports quantitative closed-loop testing results for VLA driving stacks and state-input RL policies. Increasing refinement from three to five rounds lowers DS by $1.9$--$5.1$ points and SR by $0.2$--$6.0$ percentage points across all driving stacks under both traffic modes. For the five-round scenarios, \emph{reactive traffic} generally reduces driving difficulty compared with \emph{non-reactive traffic} by allowing surrounding vehicles to brake for actors in their path: DS increases by $0.3$--$3.0$ points and SR by $1.0$--$2.8$ percentage points for five systems. OpenDriveVLA is the exception and has substantially lower SR than the other driving stacks. Detailed protocols appear in Appendix~G.

\textbf{Takeaway.} Scenic-based scenarios can be used for closed-loop testing of both VLA driving stacks and state-input RL policies. The lower DS and SR on five-round scenarios show that the generated safety-critical scenarios provide stronger stress tests for these driving systems.

\section{Conclusion}
We presented \sysname, a self-refining agentic framework combining multimodal retrieval with closed-loop visual feedback for safety-critical scenario generation, alongside a $250$-query benchmark spanning five modalities. \sysname\ achieves $100\%$ GSR and CSR and the highest FA ($80.2\%$ versus $54.5\%$ for the strongest baseline). For matched queries, its SafeBench OS, averaged over three RL policies, is $2.7$--$14.1\%$ lower than the four baselines. Generated scenarios enable closed-loop testing of VLA driving stacks and RL motion policies under non-reactive and reactive traffic, with further refinement producing stronger stress tests. Future work will add repair memory.

{
    \small
    \bibliographystyle{ieeenat_fullname}
    \bibliography{main}
}

\twocolumn[{%
\renewcommand\twocolumn[1][]{#1}%
\begin{center}{\Large\bf Supplementary Material}\end{center}\vspace{6pt}
{\centering
\small
\setlength{\tabcolsep}{3pt}
\renewcommand{\arraystretch}{1.0}
\newcommand{\ovsec}[3]{\hyperref[#1]{\textbf{\ref*{#1}}\enspace\textbf{#2}} & \textcolor{black}{#3} & \textbf{\pageref*{#1}} \\}
\newcommand{\ovsub}[3]{\hyperref[#1]{\hspace{1.1em}\ref*{#1}\enspace #2} & \textcolor{black}{#3} & \pageref*{#1} \\}
\begin{tabular}{@{}>{\raggedright\arraybackslash}p{0.38\textwidth}>{\raggedright\arraybackslash}p{0.54\textwidth}r@{}}
\multicolumn{3}{@{}l}{\large\textbf{Overview}}\\[2pt]
\toprule
\textbf{Section} & \textbf{Question it answers} & \textbf{Page} \\
\midrule
\hyperref[sup:positioning]{\textbf{Positioning}} & \textcolor{black}{How does \sysname\ differ from prior methods?} & \textbf{\pageref*{sup:positioning}} \\
\ovsec{sup:setup}{Implementation and Setup}{How is \sysname\ configured?}
\ovsub{sup:runtime}{Runtime and Model Configuration}{Which hardware, models, and baselines are used?}
\ovsub{sup:interpreter}{Interpreter Evaluation}{How accurately are query facts and actors extracted?}
\ovsec{sup:rag}{Retrieval Augmented Generation Ablations}{Which retrieval strategy and embedder should be used?}
\ovsub{sup:queries}{Setup}{Which retrieval settings are compared?}
\ovsub{sup:ret-results}{Results}{How do retrieval choices affect seed accuracy?}
\ovsec{sup:benchmark}{\sysname\ Benchmark Details}{What does the benchmark cover?}
\ovsub{sup:composition}{Composition and Annotation}{Which sources, modalities, and attributes are included?}
\ovsub{sup:provenance}{Corpus Provenance and Overlap}{Does the retrieval corpus overlap with the benchmark?}
\ovsec{sup:gen}{Scenario Generation}{Which prompting techniques improve generation?}
\ovsec{sup:eval}{Visual Critic and Alignment Evaluation}{How reliable are the critic and judge?}
\ovsub{sup:critic-ablation}{Visual Critic Evaluation}{Which critic design best matches human scores?}
\ovsub{sup:vlm-judge}{VLM Judge Design and Validation}{How is the judge designed and validated?}
\ovsec{sup:framework-eval}{\sysname\ Evaluation}{How does the full pipeline perform?}
\ovsub{sup:backbones}{Model Backbones}{Can other model backbones run the pipeline?}
\ovsub{sup:refinement-analysis}{Refinement Analysis}{How do rounds, critic feedback, and seed retrieval contribute?}
\ovsub{sup:alignment-analysis}{Alignment Analysis}{Does higher \emph{FA} reflect coverage or alignment?}
\ovsub{sup:failure-analysis}{Failure Analysis}{What limits executability and alignment?}
\ovsub{sup:prompts}{Prompt Templates}{Which prompts implement each module?}
\ovsec{sup:vla-case}{Driving Evaluation}{How challenging are the generated scenarios?}
\ovsub{sup:safebench}{SafeBench Protocol}{Do scenarios stress RL policies more than baselines?}
\ovsub{sup:driving-baselines}{Closed-Loop Driving Tests}{How do policies perform across traffic modes?}
\bottomrule
\end{tabular}\par\medskip}
}]
\glsresetall
\setcounter{secnumdepth}{3}
\renewcommand{\xmark}{\textcolor{black}{\ding{55}}}
\renewcommand{\arraystretch}{0.92}
\setcounter{section}{0}
\renewcommand{\thesection}{\Alph{section}}
\setcounter{table}{0}
\renewcommand{\thetable}{A\arabic{table}}
\setcounter{figure}{0}
\renewcommand{\thefigure}{A\arabic{figure}}
\setcounter{algorithm}{0}
\renewcommand{\thealgorithm}{A\arabic{algorithm}}
\section*{Positioning}
\phantomsection\label{sup:positioning}

\textcolor{black}{\textbf{Contribution.} \sysname\ is a self-refining agentic framework that generates safety-critical driving scenarios from text, image, and video queries. It retrieves a seed program written in Scenic, a domain-specific language for describing scenarios, and executes it in the CARLA simulator. A vision-language model critic compares rendered views and actor trajectories with query-derived criteria. Its feedback guides program acceptance, component-level repair, or regeneration, with each revision executed and evaluated again. We introduce a $250$-query benchmark across five input modalities and compare executability, query alignment, and criticality with four generation baselines. Closed-loop tests assess \textcolor{black}{state-input reinforcement learning (RL) policies} and vision-language-action driving stacks on these scenarios under non-reactive and reactive traffic.}

\textcolor{black}{\textbf{Relation to prior work.} Visual code revision has been studied in graphics and CAD~\citep{scenecraft,blenderalchemy,cadcodeverify}. In driving, ChatScene~\citep{chatscene} assembles snippets, Chat2Scenic~\citep{chat2scenic} generates components with retrieved examples, and Dashcam2Sim~\citep{dashcam2sim} revises scenarios using predefined visual features and fixed thresholds. \sysname\ combines multimodal seed retrieval with query-specific visual checks that guide Scenic repair and regeneration.}

\textcolor{black}{\textbf{Evidence.} \textcolor{black}{Compilation success rate (CSR) is the percentage of queries returning executable programs. Scenario quality (SQ) averages query alignment over executable outputs. Framework accuracy (FA) averages alignment over all queries, assigning zero to execution failures. SQ and FA use $[0,100]$ unless stated otherwise.} \textbf{Self-refinement gains.} Across $250$ queries, FA increases from $75.7$ after one refinement round to $79.0$ after three and $80.2$ after five (Table~2). \textbf{Smaller seed database.} With one fixed random subset of $50$ seeds instead of $200$, three rounds still return executable programs for all queries and reach $78.4$ FA versus $79.0$ with the full database ($\Delta=-0.6$, $95\%$ CI $[-2.5,1.3]$). \textbf{Without seed retrieval.} With code-snippet retrieval and execution feedback retained, three critic-guided rounds raise FA from $60.1$ to $70.9$ ($+10.8$, $95\%$ CI $[7.6,14.2]$). On the $187$ queries executable before and after refinement, scenario quality also improves by $3.1$ points ($95\%$ CI $[1.3,5.1]$). These results support refinement beyond seed reuse and reduced sensitivity to database size in the tested setting \textcolor{black}{(Sec.~\ref{sup:seed-retrieval}, \cref{fig:coverage-alignment})}.}

\section{Implementation and Setup}
\label{sup:setup}

\subsection{Runtime and Model Configuration}
\label{sup:runtime}

\begin{table}[t]
\caption{\red{Foundation models.}}
\label{tab:models}
\centering
\footnotesize
\setlength{\tabcolsep}{4pt}
\renewcommand{\arraystretch}{1.0}
\begin{tabular*}{\linewidth}{@{\extracolsep{\fill}}lclr@{}}
\toprule
\textbf{Model} & \textbf{Serving} & \textbf{Local weights} & \begin{tabular}[b]{@{}r@{}}\textbf{VRAM}\\\textbf{(GiB)}\end{tabular} \\
\midrule
\multicolumn{4}{@{}l}{\textbf{Cloud API (Alibaba Cloud)}} \\
Qwen3.8-Max & API & -- & -- \\
Qwen3.8-Flash & API & -- & -- \\
DeepSeek-V4.1-Flash & API & -- & -- \\
\midrule
\multicolumn{4}{@{}l}{\textbf{Local vLLM}} \\
Qwen3.8-27B & vLLM~0.34 & 27B, NVFP4 & 23.3 \\
Gemma-4-31B-it & vLLM~0.32 & 31B, W4A16 & 27.9 \\
Nemotron-3-Nano-Omni & vLLM~0.34 & 30B-A3B, NVFP4 & 24.3 \\
\bottomrule
\end{tabular*}
\end{table}

\red{\textbf{Setup.} Generation runs mainly on two workstations. Workstation~1 has an NVIDIA GeForce RTX~5090 GPU with $32$\,GB of memory, an AMD Ryzen~7 9800X3D CPU, and $96$\,GB of RAM. Workstation~2 has an NVIDIA RTX~6000 Ada GPU with $48$\,GB of memory, an AMD Ryzen~9 9950X CPU, and $128$\,GB of RAM. \textcolor{black}{\sysname\ generation uses Scenic~3.1.0~\citep{scenic,scenic3} and CARLA~0.9.16~\citep{carla}. Baseline execution, SafeBench, and driving tests use CARLA~0.9.15. ChatScene retains Scenic~2, while the other baselines use Scenic~3 (Sec.~\ref{sup:safebench}). Reported CSR uses these respective execution environments.}

\textbf{Foundation models.} \textcolor{black}{\textcolor{black}{Qwen3.8-Max is the default backbone (\cref{tab:models}).}} \textcolor{black}{\textcolor{black}{Thinking is enabled for the Interpreter, header detector (map/weather/ego), and critic. The Component Generator and Error Resolver generate components and repair execution errors with thinking disabled.}} API models run on the provider's endpoints, and open-weight models are served locally with vLLM~\citep{vllm}. API and local models are called through the OpenAI Python client on OpenAI-compatible endpoints. The local embedders run with \texttt{transformers}~$\ge$~4.57 and \texttt{sentence-transformers}~5.3.

\textcolor{black}{The loop uses five updates and score thresholds $90$ for acceptance and $60$ for repair/regeneration (Sec.~\ref{sup:refinement-analysis}).}

\textbf{Frontend and orchestration.} A request enters through a Gradio chatbot that accepts text, image, and video queries, and the agent loop runs as an eight-node LangGraph~\citep{langgraph} state graph\textcolor{black}{, plus a node that restores a saved run's state when the run is resumed}.

\textbf{Embedding models.} The pipeline embeds scenarios with Qwen3-VL-Embedding-2B~\citep{qwen3vl} ($2048$-d) and code snippets with all-MiniLM-L6-v2~\citep{sbert,minilm} ($384$-d).

\textbf{Baselines.}\label{sup:baseline-selection} \textcolor{black}{\Cref{tab:code-availability} summarizes public code for Table~1. ChatScene, ScenicNL, NL2Scenic, and Chat2Scenic provide complete code and form the Table~2 baselines. ARISE, ScenGE, and D-V2S cannot run on our benchmark as released. Ext-Scenic provides a converter and template. Rubavicius et al.\ provide compilation and sampling checks, with simulation confined to an interactive dialogue app. These two releases lack a complete automatic execution pipeline. The remaining methods provide no code.}

\textcolor{black}{\textbf{Module roles.}} \textcolor{black}{The \emph{Interactive Module} uses the Interpreter to structure multimodal queries}, \emph{\gls{rag}} retrieves seed Scenic programs and code snippets, \emph{Evaluation} executes programs in CARLA and checks query alignment with the \gls{vlm} critic, and \emph{Generation} generates and repairs Scenic programs. \textcolor{black}{We plan to release the implementation in the future.}}

\begin{table}[t]
\caption{\red{Public code availability, November~2026.}}
\label{tab:code-availability}
\centering
\footnotesize
\setlength{\tabcolsep}{3pt}
\tabstyle
\begin{tabularx}{\linewidth}{@{}c>{\centering\arraybackslash}X@{}}
\toprule
\headrow \textbf{Status} & \textbf{Methods} \\
\midrule
Complete & ChatScene~\citep{chatscene}, ScenicNL~\citep{scenicnl}, NL2Scenic~\citep{nl2scenic}, Chat2Scenic~\citep{chat2scenic} \\
\addlinespace[2pt]
Code fails & ARISE~\citep{arise}, ScenGE~\citep{scenge}, D-V2S~\citep{dv2s} \\
\addlinespace[2pt]
Partial code & Ext-Scenic~\citep{extscenic}, Rubavicius et al.~\citep{convscenic} \\
\addlinespace[2pt]
No code & TrafficAlign~\citep{trafficalign}, Dashcam2Sim~\citep{dashcam2sim}, Talk2Traffic~\citep{talk2traffic} \\
\bottomrule
\end{tabularx}
\end{table}

\subsection{Interpreter Evaluation}
\label{sup:interpreter}

\textcolor{black}{\textbf{Setup.} We compare three Interpreter prompts. \emph{Zero-shot} supplies the output schema. \emph{Deployed} adds task rules and examples for ego identification, actor enumeration, and three-phase video analysis. \emph{Rev.~1} adds modality-specific grounding and finer actor, spatial, temporal, and infrastructure checks. Full-pipeline experiments retain Deployed.}

\textcolor{black}{\textbf{Protocol.} Prompt revisions use $50$ development queries ($10$ per modality). Evaluation uses the disjoint remaining $200$ ($40$ per modality) and $2{,}357$ human facts. Prompts receive identical inputs, with the ego boxed in images. Qwen3.8-Max at temperature $0$ generates one saved interpretation per query and condition. The correction pass reviews the query and Deployed output. Table~\ref{tab:interpreter} reports post-hoc re-scoring of saved outputs. A text-only Qwen3.8-Max judge at temperature $0$ compares interpretations with human facts, with condition names hidden.}

\textcolor{black}{\textbf{Metrics.} \emph{Fact accuracy} is the mean per-query fraction of satisfied facts in six generator input fields (ego, other actors, temporary modifications, roadside objects, spatial relations, and requirements/restrictions), excluding the scenario sentence. Presence uses entity matching. Omitted unspecified/default attributes pass for present entities. Other facts require a correct judge label. \textcolor{black}{Extra actors are not penalized, so we report query-mean agent F1 and total missed/false agents across the $200$ queries.} Paired sign-flip tests and $95\%$ query-bootstrap intervals ($10{,}000$ resamples) use unrounded scores.}

\begin{table}[!ht]
\caption{\red{Interpreter prompt comparison.}}
\label{tab:interpreter}
\centering
\footnotesize
\setlength{\tabcolsep}{3.5pt}
\tabstyle
\begin{tabular}{l c >{\columncolor{tabours}}c c}
\toprule
\headrow \textbf{Input} & \textbf{Zero-shot} & \textbf{Deployed} & \textbf{Rev.~1} \\
\midrule
Text only        & $0.908$ & $\mathbf{0.942}$ & $0.939$ \\
Text $+$ image   & $0.912$ & $\mathbf{0.961}$ & $0.960$ \\
Text $+$ video   & $0.758$ & $0.789$ & $\mathbf{0.828}$ \\
Image only       & $\mathbf{0.819}$ & $0.802$ & $0.807$ \\
Video only       & $0.634$ & $0.674$ & $\mathbf{0.695}$ \\
\midrule
All ($200$)      & $0.806$ & $0.834$ & $\mathbf{0.846}$ \\
\textcolor{black}{Holm $p$ vs.\ Deployed} & \textcolor{black}{$0.02$} & \textcolor{black}{--} & \textcolor{black}{$0.51$} \\
Agent F1         & $0.890$ & $\mathbf{0.893}$ & $0.883$ \\
Missed / false agents & $80$/$53$ & $65$/$64$ & $62$/$91$ \\
Tokens per query & $4{,}054$ & $8{,}308$ & $8{,}532$ \\
\bottomrule
\end{tabular}
\vspace{2pt}
\parbox{\columnwidth}{\scriptsize\textcolor{black}{Holm $p$ tests overall fact accuracy against Deployed across four alternatives, including an earlier revision omitted here and the correction pass.}}
\end{table}

\textcolor{black}{\textbf{Results.} Deployed reaches $0.834$ versus $0.806$ for Zero-shot ($+2.7$ percentage points, $95\%$ CI $[0.8,4.6]$, Holm $p{=}0.02$, \cref{tab:interpreter}). Rev.~1's $0.846$ is an uncertain gain ($+1.2$ points, $95\%$ CI $[-0.6,3.0]$, Holm $p{=}0.51$). It misses three fewer agents ($62$ vs.\ $65$) but adds $27$ false agents ($91$ vs.\ $64$), with lower observed F1 ($0.883$ vs.\ $0.893$). Correction reaches $0.841$ ($+0.7$ points, Holm $p{=}0.51$), adds $36$ false agents, and costs about $84\%$ more tokens than Deployed.}

\textcolor{black}{\textbf{Takeaway.} We retain Deployed. Neither Rev.~1 nor correction demonstrates a clear gain in fact accuracy, and both add false agents. Rev.~1 also lowers observed agent F1, while correction increases token cost.}

\section{Retrieval Augmented Generation Ablations}
\label{sup:rag}

\red{The RAG Module selects a seed Scenic program by matching the query to stored descriptions and rendered videos. We compare embedding models and retrieval strategies for seed selection accuracy and latency.}

\subsection{Setup}
\label{sup:queries}\label{sup:retmethods}

\red{\textbf{Query set.} The study evaluates $200$ queries against a $200$-scenario index, one query per scenario. Each query has one reference entry, the program paired with that scenario. \textcolor{black}{This corpus-linked component study constructs queries from indexed scenarios and reuses the indexed video clip. It evaluates known-item seed selection, without testing independently recorded query videos.} \Cref{tab:corpus-sources} gives the provenance of the indexed corpus (Sec.~\ref{sup:provenance}). Each scenario folder stores three core artifacts, namely a scenario description (indexed text), the rendered \gls{bev} clip, and the Scenic program.}

\red{The Chat2Scenic repository collects ChatScene and conversational Scenic programs migrated to Scenic~3. Author-created seeds were drafted with Chat2Scenic and revised manually until they executed in CARLA.}

\begin{table}[t]
\caption{\red{Seed-program sources.}}
\label{tab:corpus-sources}
\centering
\footnotesize
\setlength{\tabcolsep}{4pt}
\tabstyle
\begin{tabular}{lc}
\toprule
\headrow \textbf{Source} & \textbf{$n$}\\
\midrule
Chat2Scenic repository & 94 \\
ChatScene & 32 \\
UNECE R152, R157, R171 (ours) & 32 \\
NHTSA pre-crash typology (ours) & 22 \\
CARLA Leaderboard (ours) & 11 \\
NHTSA crash reports (ours) & 9 \\
\midrule
Total & 200 \\
\bottomrule
\end{tabular}
\end{table}

\red{\textbf{Models.} Eight embedders are compared on the same database, each indexed in its deployed form rather than in a common format.
\begin{itemize}\itemsep1pt
\item \emph{Multimodal embedders.} Three encoders jointly index text$+$video: Qwen3-VL-Embedding-2B ($2048$-d), Qwen3-VL-Embedding-8B ($4096$-d)~\citep{qwen3vl}, and gemini-embedding-2 ($3072$-d)~\citep{geminiemb2}.
\item \emph{Text embedders.} Five encoders index text alone: all-MiniLM-L6-v2~\citep{sbert,minilm} ($384$-d, the retriever of NL2Scenic and \textcolor{black}{the code-snippet retriever of} Chat2Scenic), bge-m3~\citep{bgem3} ($1024$-d), and Qwen3-Embedding-0.6B/4B/8B~\citep{qwen3emb} ($1024$/$2560$/$4096$-d).
\item \emph{Rerankers.} \textcolor{black}{The reported reranking comparison uses Qwen3-VL-Reranker-2B/8B~\citep{qwen3vl} at native bf16 on multimodal-encoder shortlists.}
\end{itemize}

\textbf{Query modalities.} \textcolor{black}{We hold each encoder and its index fixed while varying the query modality. Encoder comparisons therefore also reflect their native index representations.} All evaluations are zero-shot, and no encoder is fine-tuned.
\begin{itemize}\itemsep1pt
\item \emph{Text.} Gemini-3.1-Flash-Lite writes the text query zero-shot from the indexed scenario description and its \gls{bev} clip, so the query also carries what the clip shows.
\item \emph{Video.} The query is the \gls{bev} clip from the indexed scenario. Text-only encoders receive the video through a zero-shot caption bridge with Qwen3.6-Plus~\citep{qwen36plus}.
\item \emph{Text$+$video.} Text and video form a joint query. \textcolor{black}{Text-only encoders combine the text with the video caption.}
\end{itemize}

}

\begin{figure*}[t]
\centering
\includegraphics[width=\textwidth]{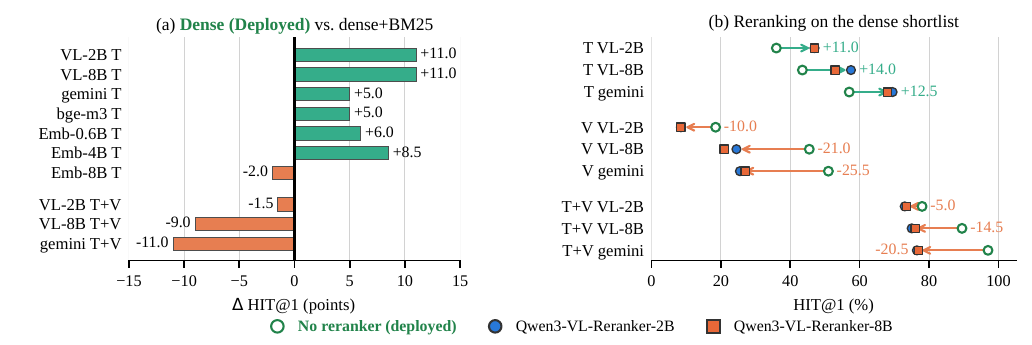}
\caption{\textcolor{black}{Retrieval ablations ($N{=}200$, HIT@1). (a) Change from adding BM25 to dense retrieval (green/orange: gains/losses). (b) Reranking a fixed top-$3$ dense shortlist. Deployed settings are labeled. T/V/T$+$V denote text/video/paired inputs. VL/Emb/gemini denote Qwen3-VL-Embedding/Qwen3-Embedding/gemini-embedding-2.}}
\label{fig:rag-ablations}
\end{figure*}

\begin{table*}[t]
\caption{\textcolor{black}{Retrieval component benchmark across query modalities.}}
\label{tab:retrieval}
\centering
\footnotesize
\setlength{\tabcolsep}{3.2pt}
\tabstyle
\definecolor{tabdeploy}{RGB}{200,227,184}
\begin{tabular}{l >{\columncolor{cvprblue!8}}c cc >{\columncolor{cvprblue!8}}c cc >{\columncolor{tabours}}c >{\columncolor{tabours}}c >{\columncolor{tabours}}c c >{\columncolor{cvprblue!8}}l}
\toprule
\headrow & \multicolumn{3}{c}{\textbf{Query $=$ text}} & \multicolumn{3}{c}{\textbf{Query $=$ video}} & \multicolumn{3}{>{\columncolor{tabours}}c}{\textbf{Query $=$ text$+$video (deployed)}} & & \cellcolor{white}{} \\
\cmidrule(lr){2-4}\cmidrule(lr){5-7}\cmidrule(lr){8-10}
\headrow \textbf{Embedding model} & \cellcolor{cvprblue!18}\textbf{HIT@1} & \textbf{HIT@3} & \textbf{MRR@3} & \cellcolor{cvprblue!18}\textbf{HIT@1} & \textbf{HIT@3} & \textbf{MRR@3} & \cellcolor{tabdeploy}\textbf{HIT@1} & \textbf{HIT@3} & \textbf{MRR@3} & \textbf{Lat.(s)} & \cellcolor{cvprblue!18}\textbf{Hardware}\\
\midrule
\grouprow{12}{Native multimodal (index text$+$video)}
\rowcolor{tabours} Qwen3-VL-Emb-2B & 36.0 & 56.5 & 0.447 & 18.5 & 32.5 & 0.249 & \cellcolor{tabdeploy}78.0 & \cellcolor{tabdeploy}91.0 & \cellcolor{tabdeploy}0.838 & 0.256 & 5090, 4.0\,GiB \\
Qwen3-VL-Emb-8B & 43.5 & 66.5 & 0.541 & 45.5 & 65.0 & 0.538 & 89.5 & 99.0 & 0.940 & 0.422 & 5090, 15.2\,GiB \\
gemini-emb-2    & 57.0 & 85.0 & 0.693 & 51.0 & 70.5 & 0.595 & \textbf{97.0} & 99.0 & 0.980 & 1.826 & cloud API \\
\midrule
\grouprow{12}{Text-only encoders (index text, video via caption bridge)}
all-MiniLM-L6-v2 & 42.5 & 60.5 & 0.503 & 3.0 & 8.0 & 0.053 & 35.5 & 52.5 & 0.428 & 0.014 & 5090, 0.04\,GiB \\
bge-m3          & 52.0 & 71.5 & 0.605 & 4.0 & 9.0 & 0.061 & 46.0 & 65.0 & 0.542 & 0.021 & 5090, 1.1\,GiB \\
Qwen3-Emb-0.6B  & 44.0 & 66.0 & 0.539 & 3.0 & 6.0 & 0.044 & 20.0 & 36.0 & 0.267 & 0.019 & 5090, 1.1\,GiB \\
Qwen3-Emb-4B    & 49.5 & 76.0 & 0.612 & 4.0 & 8.5 & 0.060 & 32.5 & 54.5 & 0.423 & 0.033 & 5090, 7.5\,GiB \\
Qwen3-Emb-8B    & 67.0 & 87.0 & 0.762 & 5.0 & 11.5 & 0.075 & 46.0 & 70.5 & 0.566 & 0.050 & 5090, 14.1\,GiB \\
\bottomrule
\end{tabular}
\end{table*}

\red{\textbf{Retrieval mechanism.} The deployed pipeline uses dense cosine retrieval with joint text--video embeddings. Hybrid fusion, reranking, and late fusion are comparison-only ablations.
\begin{itemize}\itemsep1pt
\item \emph{Dense.} The encoder represents the query and indexed entries separately. Milvus ranks their cosine similarities under an \texttt{IVF\_FLAT} index, returns the top $3$ entries, and selects the first as the seed.
\item \emph{Reranking.} This offline ablation uses a cross-encoder to reorder the fixed dense shortlist, so HIT@3 cannot change. Two passes over saved runs reproduce the retrieve-then-rerank ordering.
\item \emph{BM25.} This lexical baseline ranks the indexed scenario descriptions using query text, without visual input.
\item \emph{Hybrid fusion.} \gls{rrf} combines the dense and BM25 lists using rank positions rather than raw scores. Its rank-offset constant is $60$, distinct from the retrieval shortlist size of $3$.
\item \emph{Late fusion.} This ablation runs separate text-only and video-only searches with the same encoder, then merges their rankings using \gls{rrf}. It tests separate searches against joint text--video embedding and is not deployed.
\end{itemize}

\noindent\textcolor{black}{\textbf{Metrics.}}
\begin{itemize}\itemsep1pt
\item \emph{Quality.} \emph{HIT@1} is the percentage of queries whose first result is the reference entry. \emph{HIT@3} is the percentage with the reference among the top $3$. \emph{MRR@3} averages its reciprocal rank ($1$, $1/2$, or $1/3$), assigning zero when it is absent. Figure~\ref{fig:rag-ablations} reports HIT@1 changes in percentage points. The deployed pipeline selects the first result, so HIT@1 is the primary metric.
\item \emph{Cost.} \emph{Lat.} is mean per-query retrieval time in seconds, averaged over the three query modalities. \emph{Weight memory} is the local model footprint in GiB at $16$-bit precision. Hardware distinguishes the local RTX~5090 from cloud API serving.
\end{itemize}}

\subsection{Results}
\label{sup:ret-results}

\red{\textbf{Retrieval mechanism.} \textcolor{black}{Adding BM25 improves several text-query settings, but reduces HIT@1 for all three multimodal encoders on text$+$video queries} (\cref{fig:rag-ablations}a). For the deployed 2B encoder, HIT@1 falls by $1.5$ points, so we retain dense retrieval. Reranking likewise improves text-only queries but reduces HIT@1 for video-only and text$+$video queries, including about $5$ points for the deployed configuration (\cref{fig:rag-ablations}b). We therefore omit the reranker. \textcolor{black}{Joint text--video encoding reaches $78.0$, $89.5$, and $97.0$ HIT@1 for the 2B, 8B, and gemini encoders, versus $42.5$, $58.5$, and $75.0$ with late fusion ($22$--$35.5$ points higher).}

\textbf{Embedding model comparison.} Multimodal encoders reach $78.0$--$97.0$ HIT@1 on text$+$video queries, against at most $46.0$ for caption-bridged text encoders (\cref{tab:retrieval}). \textcolor{black}{Blue marks HIT@1 and hardware, bold marks the best text$+$video HIT@1, and green marks the deployed encoder.} Video-only results show the same gap ($18.5$--$51.0$ vs.\ $3.0$--$5.0$). Qwen3-Emb-8B leads on text alone ($67.0$), but that advantage does not transfer to video. For deployment, Qwen3-VL-Emb-2B balances accuracy and local resources, with $78.0$ HIT@1 at $4.0$\,GiB and $0.256$\,s. The 8B variant reaches $89.5$ but requires $15.2$\,GiB, while gemini reaches $97.0$ through a cloud API at $1.826$\,s. We retain the 2B encoder so the same RTX~5090 can also run CARLA.

\textcolor{black}{\textbf{Takeaway.} The known-item study supports joint text--video dense retrieval without BM25 fusion or reranking. We select Qwen3-VL-Embedding-2B for its retrieval accuracy and memory footprint, allowing it to share one RTX~5090 with CARLA.}}

\FloatBarrier

\section{\sysname\ Benchmark Details}
\label{sup:benchmark}

\red{The benchmark supplies multimodal queries and human-written criteria for evaluating generated scenarios. We describe its composition and audit its relationship to the seed corpus.}

\subsection{Composition and Annotation}
\label{sup:composition}

\textcolor{black}{We summarize the benchmark sources, query media, and annotated scenario attributes.}

\begin{figure*}[!t]
\centering
\includegraphics[width=\textwidth]{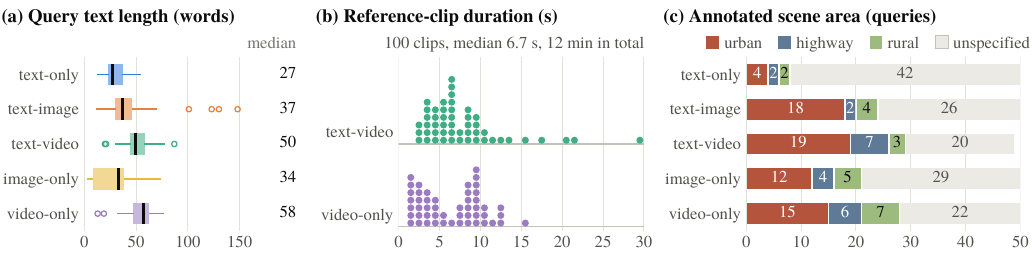}
\caption{Benchmark characteristics. (a) Text lengths by split, using withheld metadata for image-only and video-only queries. (b) Reference-clip duration. (c) Annotated scene area. \red{One text-video query labeled both rural and highway is omitted.}}
\label{fig:benchchar}
\end{figure*}

\textcolor{black}{\textbf{Provenance.} \Cref{tab:source-split} lists $250$ queries from $14$ public sources in four \textcolor{black}{categories}. These cover VVM logical scenarios~\citep{vvm}, rendered scenarios~\citep{metadrive,colmdriver,carlaleaderboard,hidrive}, regulatory and consumer-assessment \textcolor{black}{documents (UN regulations, Euro NCAP and C-ICAP protocols, and NHTSA crash-typology and test-framework reports)}~\citep{nhtsaprecrash,nhtsaads,euroncap,cicap,unece157,unecer152}, and real-world DoTA dashcam clips~\citep{dota}. Hi-Drive supplies visualizations of recorded field tests and crashes. \textcolor{black}{Scenario-type tags combine the Bench2Drive scenario types~\citep{bench2drive} with added types for cases they do not cover.} T, I, and V denote text, image, and video, with $+$ for paired inputs. \supprevision{The C-ICAP text--image split contains $7$ queries ($2.8\%$ of $250$), correcting the $2\%$ label in Fig.~3.} Provenance and modality are coupled. Dashcam and MetaDrive clips occur only in video splits, while VVM and CoLMDriver occur only in text and image splits. Per-modality performance therefore reflects different source compositions.}

\begin{table}[t]
\caption{\red{Benchmark sources by input modality.}}
\label{tab:source-split}
\centering
\footnotesize
\setlength{\tabcolsep}{3pt}
\tabstyle\renewcommand{\arraystretch}{0.98}
\begin{tabular}{lcccccc}
\toprule
\headrow \textbf{Source} & \textbf{T} & \textbf{T+I} & \textbf{I} & \textbf{T+V} & \textbf{V} & \textbf{Total}\\
\midrule
\textbf{VVM logical scenarios} & 27 & 25 & 25 &  &  & 77 \\
\grouprow{7}{Rendered scenarios}
MetaDrive &  &  &  & 21 & 24 & 45 \\
CoLMDriver &  & 10 & 11 &  &  & 21 \\
CARLA Leaderboard & 10 &  &  &  &  & 10 \\
Hi-Drive &  &  &  & 2 & 2 & 4 \\
\grouprow{7}{Regulatory and consumer assessment}
NHTSA pre-crash & 6 & 4 & 4 &  &  & 14 \\
Euro NCAP &  &  & 4 & 9 &  & 13 \\
C-ICAP &  & 7 & 4 &  &  & 11 \\
UN R157 & 4 &  &  &  &  & 4 \\
NHTSA ADS competencies &  & 2 & 2 &  &  & 4 \\
NHTSA crash & 2 &  &  &  &  & 2 \\
UN WP.29 &  & 2 &  &  &  & 2 \\
UN R152 & 1 &  &  &  &  & 1 \\
\addlinespace[2pt]\textbf{Real-world dashcam (DoTA)} &  &  &  & 18 & 24 & 42 \\
\midrule
\textbf{Total} & \textbf{50} & \textbf{50} & \textbf{50} & \textbf{50} & \textbf{50} & \textbf{250} \\
\bottomrule
\end{tabular}
\end{table}

\textcolor{black}{\textbf{Attributes.} \Cref{tab:attr-dist} gives description-based LLM labels. \emph{VRU} counts queries with vulnerable road users and their distinct types, de-duplicated in the total. The $41$ queries cover pedestrians, cyclists, motorcycles, and animals, including $13$ text-video and $9$ video-only queries. \emph{TC} denotes traffic-control devices, and \emph{Temp.} weather or time of day. Night, fog, or rain occur in $90$ queries, including $68$ in the video splits. \emph{Dyn.\ behavior} counts dynamic vehicle and VRU behavior ($249$ and $30$ queries).}

\textcolor{black}{\textbf{Query and media.} The three text-bearing splits provide written queries. Media-only splits provide images or videos alone, and their plotted text lengths refer to withheld metadata. Median query lengths are $27$, $37$, and $50$ words for text-only, text-image, and text-video (\cref{fig:benchchar}a). The $100$ images include $53$ below $300{\times}300$ pixels and $21$ above one megapixel. The $100$ clips total $12.0$ minutes, with a median duration of $6.7$\,s and range of about $1$--$30$\,s (\cref{fig:benchchar}b). Every query has human-written alignment criteria.}

\textcolor{black}{\textbf{Takeaway.} The benchmark combines five input modalities, four provenance families, and explicit alignment criteria for evaluating multimodal scenario generation.}

\begin{table}[t]
\caption{\red{Benchmark attributes by input modality.}}
\label{tab:attr-dist}
\centering
\footnotesize
\setlength{\tabcolsep}{2.6pt}
\tabstyle
\begin{tabular}{l c cc c c cc}
\toprule
\headrow & & \multicolumn{2}{c}{\textbf{VRU}} & & & \multicolumn{2}{c}{\textbf{Dyn.\ behavior}}\\
\cmidrule(lr){3-4}\cmidrule(lr){7-8}
\headrow \textbf{Modality} & \textbf{Queries} & \textbf{Queries} & \textbf{Types} & \textbf{TC} & \textbf{Temp.} & \textbf{Veh.} & \textbf{VRU}\\
\midrule
text-only   & 50 &  5 & 3 & 2 &  6 & 50 &  3 \\
text-image  & 50 &  8 & 4 & 0 & 10 & 50 &  2 \\
image-only  & 50 &  6 & 4 & 4 &  6 & 50 &  5 \\
text-video  & 50 & 13 & 3 & 0 & 39 & 50 & 13 \\
video-only  & 50 &  9 & 2 & 6 & 29 & 49 &  7 \\
\midrule
\textbf{Total} & \textbf{250} & \textbf{41} & \textbf{4} & \textbf{12} & \textbf{90} & \textbf{249} & \textbf{30} \\
\bottomrule
\end{tabular}

\end{table}

\subsection{Corpus Provenance and Overlap}
\label{sup:provenance}

\textcolor{black}{The RAG corpus supplies executable seeds and code snippets. We audit whether it contains benchmark inputs.}

\textcolor{black}{\textbf{Setup.} The $200$ seeds comprise $94$ programs from the Chat2Scenic repository~\citep{chat2scenic}, $32$ from ChatScene~\citep{chatscene}, and $74$ written by the authors from UNECE, NHTSA, and CARLA Leaderboard descriptions (\cref{tab:corpus-sources}). The snippet library contains $922$ rows extracted from $145$ Scenic programs generated with Chat2Scenic and then manually checked and modified. Neither collection was built from the benchmark queries.}

\textcolor{black}{\textbf{Measures.} We compare input files and catalogue IDs. Description similarity uses all-MiniLM-L6-v2~{\hypersetup{citecolor=black}\citep{sbert,minilm}} cosine, with $0.944$ as the threshold from known variants of one corpus program. Media-only queries use metadata descriptions for this text check. The catalogue-ID check covers $23$ text-only queries from series represented in the corpus.}

\begin{table}[!ht]
\caption{Overlap checks against the $200$-seed corpus. Near-duplicate denotes all-MiniLM-L6-v2 cosine $\ge0.944$.}
\label{tab:seed-similarity}
\centering
\footnotesize
\setlength{\tabcolsep}{3.7pt}
\tabstyle
\begin{tabularx}{\linewidth}{@{}l >{\raggedright\arraybackslash}X@{}}
\toprule
\headrow \textbf{Check} & \textbf{Result} \\
\midrule
Identical input file & $\mathbf{0}$ of $250$ queries \\
Same catalogue ID & $\mathbf{0}$ of $23$ shared-series queries \\
Near-duplicate text & $\mathbf{1}$ of $250$ queries. Entry not retrieved \\
Near-duplicate seed & $\mathbf{0}$ of $82$ returned seeds \\
\bottomrule
\end{tabularx}
\end{table}

\begin{table*}[t]
\caption{\red{Generator prompting ablation} \textcolor{black}{without seed retrieval or visual feedback.}}
\label{tab:ablation}
\centering
\footnotesize
\setlength{\tabcolsep}{2.6pt}
\tabstyle
\begin{tabular}{l cccc c >{\columncolor{cvprblue!8}}c cc cccccc >{\columncolor{cvprblue!8}}c}
\toprule
\headrow & \multicolumn{4}{c}{\textbf{Technique}} & \multicolumn{4}{c}{\textbf{Coverage and cost}} & \multicolumn{6}{c}{\textbf{Scenario Alignment (\%)$\uparrow$}} & \cellcolor{white}{} \\
\cmidrule(lr){2-5}\cmidrule(lr){6-9}\cmidrule(lr){10-15}
\headrow \textbf{ID} & \textbf{CP} & \textbf{CoT} & \textbf{ICL} & \textbf{CodeICL} & \textbf{$n$} & \cellcolor{cvprblue!18}\textbf{\glsentryshort{csr}(\%)$\uparrow$} & \textbf{\glsentryshort{rt}(s)$\downarrow$} & \textbf{Tokens$\downarrow$} & \textbf{RD} & \textbf{TI} & \textbf{TM} & \textbf{DO} & \textbf{EN} & \textbf{\glsentryshort{sq}} & \cellcolor{cvprblue!18}\textbf{\glsentryshort{fa}(\%)$\uparrow$} \\
\midrule
G1 & -- & -- & -- & -- & 22 & 8.8 & 298 & 81{,}682 & 90.9 & 0.0 & 100.0 & 44.6 & 100.0 & 71.7 & 6.3 \\
G2 & \cmark & -- & -- & -- & 139 & 55.6 & 261 & 96{,}667 & 93.0 & 79.2 & 75.0 & 68.0 & 99.3 & 83.3 & 46.3 \\
G3 & \cmark & \cmark & -- & -- & 141 & 56.4 & 255 & 95{,}784 & 89.6 & 75.0 & 50.0 & 60.7 & 98.0 & 78.4 & 44.2 \\
G4 & \cmark & -- & \cmark & -- & 146 & 58.4 & 257 & 96{,}002 & 87.2 & 75.0 & 50.0 & 65.4 & 96.7 & 78.9 & 46.1 \\
G5 & \cmark & \cmark & \cmark & -- & 152 & 60.8 & 260 & 97{,}917 & 91.9 & 73.1 & 53.6 & 68.3 & 99.4 & 83.0 & 50.5 \\
G6 & \cmark & -- & -- & \cmark & 183 & 73.2 & 241 & 87{,}169 & 91.7 & 61.7 & 62.5 & 66.5 & 98.6 & 81.6 & 59.8 \\
\rowcolor{tabours} G7 & \cmark & \cmark & \cmark & \cmark & 187 & \textbf{74.8} & 245 & 94{,}830 & 91.1 & 68.3 & 50.0 & 64.3 & 99.0 & 80.4 & \textbf{60.1} \\
\bottomrule
\end{tabular}
\end{table*}

\textcolor{black}{\textbf{Results.} During benchmark construction, $13$ verbatim or near-verbatim NHTSA queries were replaced. No benchmark input file matches a corpus input file (\cref{tab:seed-similarity}), although the collections share scenario families such as pedestrian crossings. Only $1$ of the $250$ queries reaches the description-similarity threshold against its nearest corpus entry, and that entry was not retrieved. The $23$ text-only queries from catalogue series shared with the corpus use catalogue numbers absent from it. None of the $82$ returned seed programs reaches the threshold.}

\textcolor{black}{\textbf{Takeaway.} The audit finds no exact input-file overlap and no returned seed above the description-check threshold. These checks do not establish unseen-source generalization.}

\section{Scenario Generation}
\label{sup:gen}\label{sup:ablations-earlier}

\textcolor{black}{The Generation Module assembles and repairs Scenic programs from interpreted scenario elements and retrieved snippets. This section evaluates generator prompting. For the further analyses referenced from Sec.~5.2, see Sec.~\ref{sup:refinement-analysis} for refinement controls, Sec.~\ref{sup:alignment-analysis} for coverage and matched alignment, and Sec.~\ref{sup:failure-analysis} for failures and returned programs.}

\textcolor{black}{\textbf{Setup.} We compare seven prompting configurations on all $250$ queries ($50$ per modality), without seed retrieval or a critic (\cref{tab:ablation}). Each generates one program with up to three execution-error repair rounds using Qwen3.8-Max. \emph{Contextual prompting (CP)} supplies Scenic syntax/API rules and previously generated components. \emph{Chain-of-thought reasoning (CoT)} adds reasoning instructions. Static \emph{in-context learning (ICL)} supplies fixed examples, while dynamic CodeICL retrieves $k{=}3$ snippets for the current component. \supprevision{\textcolor{black}{\textcolor{black}{\textbf{G5}} reproduces the Table~2 row ``without retrieval and loop,'' removing both seed retrieval and snippet retrieval (CodeICL). It therefore tests their joint removal with the critic loop.} \textcolor{black}{\textbf{G7}} uses the deployed generator prompting configuration, tested here without seed retrieval or a critic. Both use the deployed templates, whose block order differs from the other configurations.} \textcolor{black}{\textbf{G7}} and the critic thresholds were developed without benchmark queries and frozen before evaluation. Section~\ref{sup:round-budget} uses the same configurations on $125$ queries ($25$ per modality).}

\textcolor{black}{\textbf{Metrics.} In \cref{tab:ablation}, $n$ counts judge-scored scenarios and \emph{CSR}$=100n/250$. \emph{SQ} averages alignment over those outputs on $[0,100]$, and \emph{FA}$={}$\emph{CSR}$\times$\emph{SQ}$/100$. \emph{Model-call time (RT)} and \emph{Tokens} average model-call seconds and tokens per query, excluding CARLA and the reporting judge. \emph{RD}, \emph{TI}, \emph{TM}, \emph{DO}, and \emph{EN} denote Road Layout, Traffic Infrastructure, Temporary Modifications, Dynamic Objects, and Environment (\cref{tab:instrument}).}

\red{\textbf{Results.} \textcolor{black}{The deployed \textcolor{black}{\textbf{G7}} configuration combines all four techniques and reaches $74.8\%$ \emph{CSR} ($187/250$).} \emph{CP} raises CSR from $8.8\%$ for zero-shot prompting (\textcolor{black}{\textbf{G1}}) to $55.6\%$ (\textcolor{black}{\textbf{G2}}). \textcolor{black}{Adding dynamic \emph{CodeICL} gives} the largest additional CSR gains, from $55.6\%$ to $73.2\%$ (\textcolor{black}{\textbf{G2}} vs.\ \textcolor{black}{\textbf{G6}}) and from $60.8\%$ to $74.8\%$ (\textcolor{black}{\textbf{G5}} vs.\ \textcolor{black}{\textbf{G7}}). Adding \emph{CoT} or static ICL alone to CP reaches $56.4\%$ and $58.4\%$, respectively, with both combined reaching $60.8\%$ (\textcolor{black}{\textbf{G5}}). Across CP configurations, \emph{SQ} ranges from $78.4$ to $83.3$, so the improvements are mainly in executability.

\textbf{Takeaway.} Our deployed prompting strategy (\textcolor{black}{\textbf{G7}}), with Scenic syntax and API rules, reasoning, static examples, and dynamic CodeICL, raises \emph{CSR} from $8.8\%$ to $74.8\%$ and \emph{FA} from $6.3\%$ to $60.1\%$ relative to zero-shot prompting.}

\FloatBarrier

\section{Visual Critic and Alignment Evaluation}
\label{sup:eval}

\textcolor{black}{Rendered inputs include first-person (FPV), bird's-eye (BEV), and labeled top-down views. We use the reporting labels Temporary Modifications (TM) and Dynamic Objects (DO) for critic layers L3 and L4, called Static Objects and Dynamic Actors in Sec.~3.3. L3 covers temporary obstacles. Requested actors remain in L4 even when stationary.}

\red{The in-loop visual critic guides program revision. The separate \gls{vlm} judge scores returned scenarios against human-written criteria. We evaluate critic designs in Sec.~\ref{sup:critic-ablation} and judge design and validation in Sec.~\ref{sup:vlm-judge}.}

\subsection{Visual Critic Evaluation}
\label{sup:critic-ablation}

\red{\textcolor{black}{We test which visual-critic design best supports alignment assessment, using human scores, layer-error diagnostics, and comparison with the reporting judge.}}

\begin{table*}[t]
\caption{\red{Critic designs against human scores.} \textcolor{black}{The sample contains $254$ recordings from $96$ scenarios.}}
\label{tab:critic-ablation}
\centering
\footnotesize
\setlength{\tabcolsep}{6pt}
\tabstyle
\begin{tabular}{lllcccrr}
\toprule
\headrow \textbf{Arm} & \textbf{Technique} & \textbf{Input} & \textbf{$\rho$ human} & \textbf{False acc.} & \textbf{False rej.} & \shortstack{\textcolor{black}{\textbf{Acceptance}}\\\textcolor{black}{\textbf{(\%)}}} & \textbf{Tokens} \\
\midrule
\grouprow{8}{Holistic critic: Target \glsentryshort{dsl} against the video, seven KPIs}
C1 & vanilla & \gls{bev} & $0.11$ $[-0.04,0.25]$ & $20$ & $67$ & $15\%$ & 6k \\
C2 & CP & \gls{bev} & $0.16$ $[0.02,0.30]$ & $10$ & $74$ & $8\%$ & 7k \\
C3 & CP$+$CoT & \gls{bev} & $0.21$ $[0.07,0.33]$ & $7$ & $72$ & $8\%$ & 9k \\
C4 & CP$+$CoT & \gls{bev}$+$FPV & $0.27$ $[0.13,0.40]$ & $9$ & $59$ & $14\%$ & 13k \\
\grouprow{8}{Criterion-graph critic: compiled criteria, telemetry}
C5 & criteria & \gls{bev} & $0.28$ $[0.16,0.40]$ & $21$ & $63$ & $17\%$ & 28k \\
\rowcolor{tabours} C6 & criteria & three views & $\mathbf{0.52}$ $[0.41,0.62]$ & $37$ & $38$ & $33\%$ & 51k \\
\bottomrule
\end{tabular}
\end{table*}

\red{\textbf{Setup.} We compare six critic designs on $254$ human-scored recordings from $96$ scenarios \textcolor{black}{drawn from $100$ text validation requests}, generated by Gemma ($81$ recordings), Qwen3.8-Flash ($89$), and Qwen3.8-Max ($84$). \textcolor{black}{The score-band comparison uses the $250$ returned scenarios of the three-round text-seed run.}
\begin{itemize}\itemsep1pt
\item \emph{Model.} All critic designs use \textcolor{black}{Qwen3.8-Max at temperature $0$} and score each saved recording once, without generation or simulation. No critic was developed on these recordings, and all evaluations completed.
\item \emph{Methods.} Holistic critics score the recording as a whole against the Interpreter's Target \gls{dsl}, using seven \glspl{kpi}. \textcolor{black}{Target DSL is the structured scenario description extracted from the query. The KPIs cover scenario context, ego, other actors, spatial relations, roadside objects, temporary objects, and constraints.} \textcolor{black}{We ablate six variants:} \textcolor{black}{\textcolor{black}{\textbf{C1}} uses the vanilla prompt. \textcolor{black}{\textbf{C2}} adds object vocabularies and perception rules (CP), and \textcolor{black}{\textbf{C3}} adds observation, comparison, and scoring stages (CoT). All three use \gls{bev}.} \textcolor{black}{\textcolor{black}{\textbf{C4}} adds first-person video (FPV) to CP$+$CoT.} \textcolor{black}{\textbf{C5}} and \textcolor{black}{\textbf{C6}} check query-derived criteria with telemetry, using \gls{bev} alone or three views (\gls{bev}, labeled top-down, and FPV). \textcolor{black}{\textbf{C5}} and \textcolor{black}{\textbf{C6}} differ only in the views, and \textcolor{black}{\textbf{C6}} is deployed. \textcolor{black}{They share one cached criterion list per query, compiled from query text with the Interpreter's description as fallback.}
\item \emph{Metrics.} \emph{Spearman $\rho$} measures agreement with human \emph{\gls{sq}}, with $95\%$ scenario-bootstrap intervals that retain all recordings of a scenario. \textcolor{black}{Human SQ uses $[0,1]$, while critic scores use $[0,100]$.} A \emph{false accept} scores $\ge90$ when human SQ is $<1$ (of $169$ recordings), and a \emph{false reject} scores $<90$ when human SQ is $1$ (of $85$). \textcolor{black}{Thus, the critic gate is $90$, while the human reference requires perfect SQ.} \textcolor{black}{False-accept and false-reject entries are counts. \emph{Acceptance} is the percentage of accepted recordings,} and \emph{tokens} are per evaluation. \textcolor{black}{\textcolor{black}{For C5/C6, lower and upper verdicts are averaged separately over criteria within each entity, entities within each layer, and applicable layers, then scaled to $[0,100]$. Only entities and layers with applicable criteria contribute.} \emph{Adjusted critic score} $\hat s_t$ counts unobservable criteria as unmet and is capped at $80$ when measured duration is below $5$\,s or closest approach exceeds $40$\,m (Sec.~\ref{sup:refinement-analysis}). \emph{Score-band counts} compare this score with judge SQ, rescaled to $[0,100]$, in $[90,100]$, $[60,90)$, and $[0,60)$. The judge is the reference for this comparison.}
\item \textcolor{black}{\emph{Layer flags.} \Cref{tab:critic-layer} uses the $254$ human-scored recordings and $250$ five-round outputs scored by the judge. For this diagnostic, an unmet criterion flags its tagged layer. Unobservable criteria do not flag it. A reference layer score below $1$ defines an error. \textcolor{black}{\emph{Correct flags} first gives \emph{chance}, the prevalence of errors among scored layers and thus the precision of random flags, and then the critic's precision, the share of flagged layers with errors. \emph{Errors caught} counts flagged erroneous layers out of all erroneous layers, so their ratio is the recall. \emph{All layers} combines the five layers.} Actor identities are not linked, so DO is assessed per layer. \reviewchange{Intervals use $10{,}000$ bootstrap resamples of scenarios for the human comparison, retaining all recordings of each scenario together, and queries for the judge comparison.}}
\end{itemize}}

\begin{figure}[t]
\centering
\includegraphics[width=\linewidth]{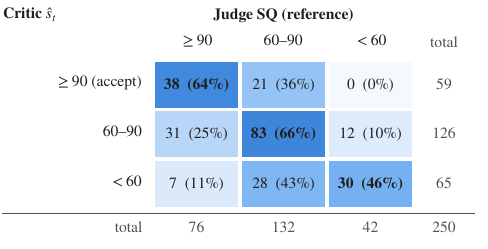}
\caption{\textcolor{black}{Adjusted critic scores $\hat s_t$ (rows) versus judge SQ (columns) for $250$ returned scenarios \textcolor{black}{from the three-round text-seed run}. Cells show counts and row percentages (shading). Bold cells indicate matching bands. Margins give band totals.}}
\label{fig:critic-judge}
\end{figure}

\red{\textbf{Results.} The deployed critic C6 has the highest \emph{Spearman correlation} with human scores among the six designs ($\rho=\mathbf{0.52}$, $95\%$ CI $[0.41,0.62]$, \cref{tab:critic-ablation}). Holistic prompting raises $\rho$ from $0.11$ (vanilla) to $0.16$ (CP) and $0.21$ (CP$+$CoT), and adding FPV gives $0.27$. The criterion-graph critic reaches $0.28$ with \gls{bev} alone and $0.52$ with three views. This last comparison changes only the views, whereas the comparison with holistic critics changes criteria and telemetry together. C6 accepts $33\%$ of recordings, against $8$--$15\%$ for the holistic critics, and has fewer \emph{false rejects} ($38$ vs.\ $59$--$74$) but more \emph{false accepts} ($37$ vs.\ $7$--$20$).

\phantomsection\label{sup:critic-judge}
\phantomsection\label{sup:graph-critic}
\textbf{Discussion.} \textcolor{black}{The \gls{vlm} judge (Sec.~\ref{sup:vlm-judge}) is not a critic candidate, since it scores against human-written criteria, which are unavailable during generation.} On the $250$ returned scenarios, the critic accepts $59$, whereas $76$ have judge SQ $\ge90$ (\cref{fig:critic-judge}). The critic withholds acceptance from $38$ of these $76$, while $21$ of its accepted scenarios fall in the judge's $[60,90)$ band. None has judge SQ $<60$. Thus, the critic accepts fewer scenarios overall, with disagreements in both directions.}

\textcolor{black}{\textbf{Layer-level flags.} \textcolor{black}{\hypersetup{linkcolor=black}\Cref{tab:critic-layer} reports the precision and recall of layer-level flags.} Against the per-layer human scores of the $254$ recordings, $67.3\%$ of the flagged layers are wrong (\reviewchange{$95\%$ scenario-bootstrap CI $[61.0,73.4]$}, against a prevalence of $31.6\%$), and C6 flags $74.0\%$ (\reviewchange{$[67.0,80.4]$}) of the wrong layers\textcolor{black}{, $148$ of $200$}. Dynamic objects, the layer most often wrong, reach $76.9\%$ precision and $78.4\%$ recall, and road layout $45.2\%$ and $48.3\%$. On the $250$ five-round outputs of Table~2, scored by the \gls{vlm} judge, \textcolor{black}{all-layer} precision and recall are $81.7\%$ ($[76.9,86.4]$) and $81.1\%$ ($[76.2,85.7]$\textcolor{black}{, $210$ of $259$}), with $39.2\%$ error prevalence. There the output is the critic's own highest-scoring candidate, the judge is a related \gls{vlm}, and $80$ outputs are critic-accepted. \textcolor{black}{\textcolor{black}{Infrastructure, temporary modifications, and environment} have only $4$, $11$, and $3$ wrong layers against humans and $11$, $3$, and $3$ against the judge, respectively, so their values are uncertain.}}

\begin{table}[t]
\caption{\textcolor{black}{Layer-level precision and recall of critic flags.}}
\label{tab:critic-layer}
\centering
\footnotesize
\setlength{\tabcolsep}{2.6pt}
\tabstyle
\begin{tabular}{@{}l r@{\,$\to$\,}l c r@{\,$\to$\,}l c@{}}
\toprule
\headrow & \multicolumn{3}{c}{\shortstack{\textbf{Human \textcolor{black}{scores}}\\{\scriptsize $254$ recordings}}} & \multicolumn{3}{c}{\shortstack{\textbf{Judge \textcolor{black}{scores}}\\{\scriptsize $250$ outputs}}}\\
\cmidrule(lr){2-4}\cmidrule(lr){5-7}
\headrow \textbf{Layer} & \multicolumn{2}{c}{\shortstack{\textcolor{black}{\textbf{Correct}}\\\textcolor{black}{\textbf{flags (\%)}}\\\textcolor{black}{{\scriptsize chance $\to$ critic}}}} & \shortstack{\textcolor{black}{\textbf{Errors}}\\\textcolor{black}{\textbf{caught}}} & \multicolumn{2}{c}{\shortstack{\textcolor{black}{\textbf{Correct}}\\\textcolor{black}{\textbf{flags (\%)}}\\\textcolor{black}{{\scriptsize chance $\to$ critic}}}} & \shortstack{\textcolor{black}{\textbf{Errors}}\\\textcolor{black}{\textbf{caught}}}\\
\midrule
\textcolor{black}{Road layout} & \textcolor{black}{11.4} & 45.2 & \textcolor{black}{14/29} & \textcolor{black}{20.8} & 62.9 & \textcolor{black}{39/52} \\
\textcolor{black}{Infrastructure} & \textcolor{black}{11.4} & 30.0 & \textcolor{black}{3/4} & \textcolor{black}{25.6} & 75.0 & \textcolor{black}{3/11} \\
\textcolor{black}{Temporary mod.} & \textcolor{black}{52.4} & 69.2 & \textcolor{black}{9/11} & \textcolor{black}{30.0} & 25.0 & \textcolor{black}{1/3} \\
\textcolor{black}{Dynamic objects} & \textcolor{black}{60.2} & 76.9 & \textcolor{black}{120/153} & \textcolor{black}{76.0} & 90.7 & \textcolor{black}{165/190} \\
\textcolor{black}{Environment} & \textcolor{black}{4.3} & 20.0 & \textcolor{black}{2/3} & \textcolor{black}{2.8} & 40.0 & \textcolor{black}{2/3} \\
\midrule
\textcolor{black}{All layers} & \textcolor{black}{31.6} & 67.3 & \textcolor{black}{148/200} & \textcolor{black}{39.2} & 81.7 & \textcolor{black}{210/259} \\
\bottomrule
\end{tabular}
\end{table}

\red{\textcolor{black}{\textbf{Takeaway.} Three-view criterion checking provides the strongest observed human-score agreement among the tested critics. Its layer-level flags support diagnosis of scenario errors. Section~\ref{sup:round-budget} evaluates their use in refinement.}}

\subsection{VLM Judge Design and Validation}
\label{sup:vlm-judge}

\begin{figure*}[t]
\centering
\includegraphics[width=\textwidth]{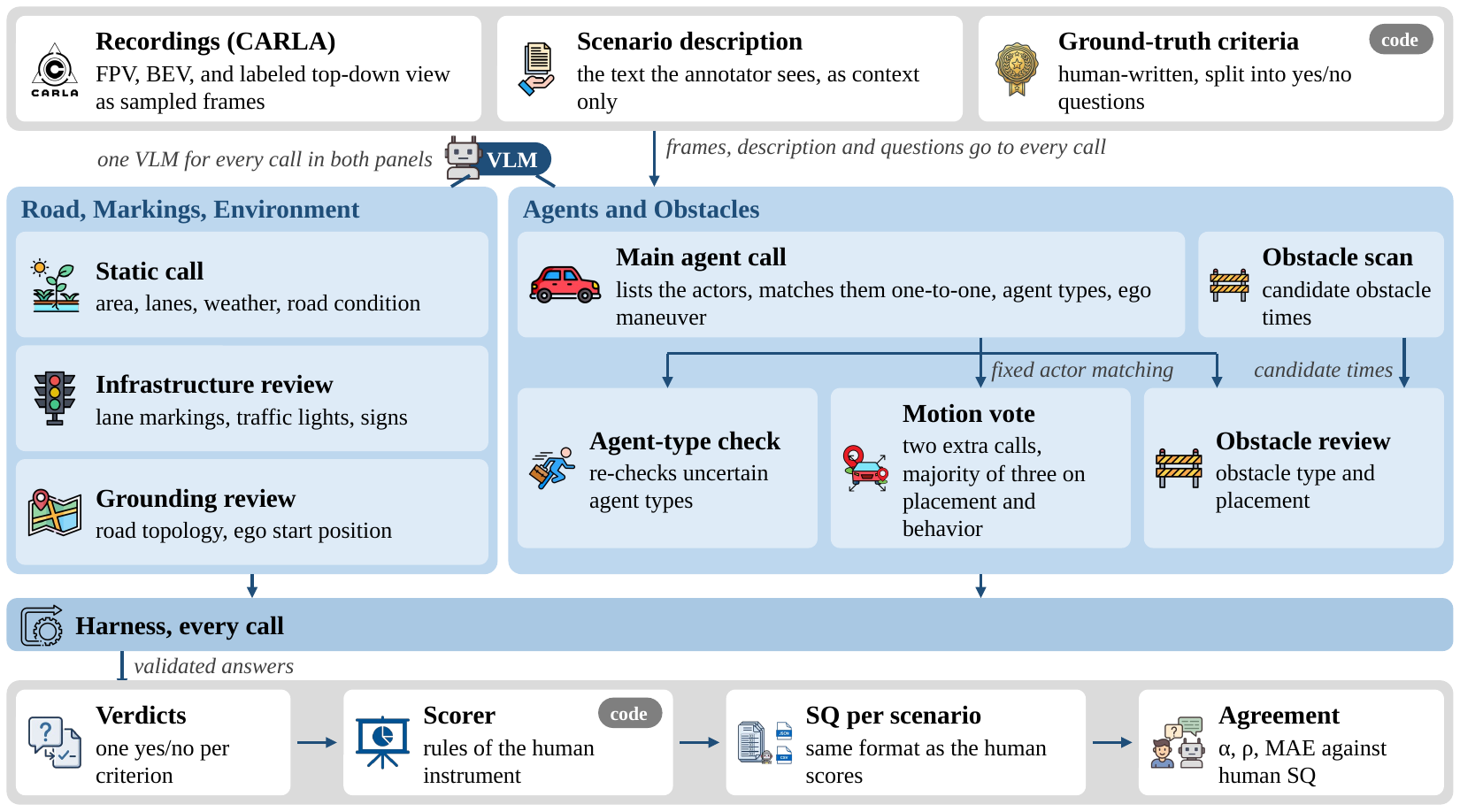}
\caption{\textcolor{black}{VLM judge workflow from sampled frames and query criteria to scene/actor checks and frame-grounded verdicts. A deterministic scorer applies the shared human rubric to obtain layer scores and SQ.}}
\label{fig:vlm-judge-workflow}
\end{figure*}

\textcolor{black}{We use the same Qwen3.8-Max judge, scoring procedure, and human-written criteria for all methods, keeping evaluation consistent and method labels hidden. This extends Chat2Scenic's human evaluation~\citep{chat2scenic} with VLM scoring\textcolor{black}{, following LLM-based evaluation}~\citep{gptscore,llmjudge}. \textcolor{black}{We validate against human scores.}}

\textcolor{black}{\textbf{Judge design.} Each stage in \cref{fig:vlm-judge-workflow} is a separate call to the same VLM. Inputs are \textcolor{black}{\emph{sampled first-person, bird's-eye, and labeled top-down frames}}, a \textcolor{black}{\emph{context-only scenario description}}, and \textcolor{black}{\emph{human-written criteria}} expressed as yes/no questions.}

\textcolor{black}{\textcolor{black}{\emph{Road, markings and environment.}} This branch checks area, lanes, weather, and road condition, then reviews traffic infrastructure and spatial grounding.}

\textcolor{black}{\emph{Actors and obstacles.} This branch identifies and matches actors to criteria, checks types and ego maneuver, and votes over three calls on placement and behavior. Obstacle scanning identifies candidate times for type-and-placement review. Reviews preserve actor matching, and parked map vehicles are excluded from the actor list.}

\textcolor{black}{Every verdict cites frames. Responses allow two correction retries, and a deterministic scorer converts validated verdicts into SQ. Human scores never enter a judge prompt.}

{{\color{black}\phantomsection\label{sup:human-instrument}
\textbf{Scoring rubric.} Human annotators score each scenario in the annotation interface of \cref{fig:annotation-app}, and the deterministic scorer converts the judge's verdicts with the same rubric (\cref{tab:instrument}). Each layer scores the fraction of the criteria-mentioned sub-elements that the scenario realizes, and \gls{sq} is the mean of the applicable layers on $[0,1]$, with $1$ corresponding to $100\%$ in Table~2. \textcolor{black}{Unmentioned layers are omitted (// in the interface). A missing required agent scores $0$, and agent behavior contributes only when placement is correct.}

\textbf{Experimental setup.} \textcolor{black}{The human annotators were members of our research team and agreed to participate.} \textcolor{black}{Generator-transfer and cross-method validation use the frozen Qwen3.8-Max judge for every call. Development used Qwen3.8-Flash for the static and obstacle-scan stages and Qwen3.8-Max for the remaining stages.} We compare judge and human scores in three settings (\cref{tab:agreement}). \emph{Development} \textcolor{black}{uses $100$ text validation requests, yielding $254$ recordings over $96$ scenarios from three generation runs}, scored by one reference annotator. \textcolor{black}{The $100$ requests reuse scenario IDs from the text-bearing benchmark splits, presented without media.} Case-derived guidance is applied only across two scenario folds, keeping each scenario's generator instances together, without excluding disagreements. \emph{Generator transfer} evaluates \textcolor{black}{a generation run excluded from judge development} on the same $100$ text queries, using $85$ eligible outputs. We require complete views, fold membership, and valid judge responses, and judge these outputs from scratch without saved responses. \emph{Cross-method} validation contains $99$ outputs of \sysname\ and four baselines from $35$ queries, at most one per query and method. \reviewchange{The sample uses score-blind restricted randomization with seven queries per modality, stratified by baseline execution coverage. It contains $35$ \sysname, $12$ ChatScene, $13$ ScenicNL, $15$ NL2Scenic, and $24$ Chat2Scenic outputs. Fifteen queries share scenario IDs with judge development.} \supprevision{A second annotator scored these outputs and finalized the reported scores without seeing the judge\textquotesingle s scores.}}}

\textcolor{black}{\textbf{Metrics.} \emph{Interval Krippendorff's $\alpha$} measures score agreement. We interpret $\alpha\ge0.8$ as a reference for reliable agreement and $0.667\le\alpha<0.8$ as tentative~\citep{krippendorff2004reliability}, alongside confidence intervals. \emph{Spearman's $\rho$} measures rank consistency ($1$ for identical rankings). \emph{Mean absolute error (MAE)} measures score error on $[0,1]$ (lower is better). \emph{Quadratic-weighted actor-level $\kappa$} measures chance-corrected actor agreement ($1$ for perfect agreement, $0$ for chance). Development intervals use $1{,}000$ scenario-bootstrap resamples, retaining all generator instances together. Mean-score differences use $10{,}000$ paired scenario resamples for generator transfer and query resamples for cross-method validation. \textcolor{black}{Mean-score differences are computed before rounding.} Each comparison uses one human score per output and measures judge agreement rather than inter-annotator reliability.}

\begin{table}[t]
\caption{\red{Scoring rubric shared by the human annotators and the \gls{vlm} judge.}}
\label{tab:instrument}
\centering
\footnotesize
\setlength{\tabcolsep}{3pt}
\tabstyle
\renewcommand{\arraystretch}{1.0}
\begin{tabular}{@{}>{\raggedright\arraybackslash}p{2.0cm} >{\raggedright\arraybackslash}p{4.15cm} >{\raggedright\arraybackslash}p{1.65cm}@{}}
\toprule
\headrow \textbf{Layer} & \textbf{Scored sub-elements} & \textbf{Layer score} \\
\midrule
Road Layout & topology, area, lanes & fraction met \\
Traffic Infrastructure & lane markings, traffic lights, stop signs & fraction met \\
Temporary Modifications & each obstacle: type~$\tfrac12$, placement~$\tfrac12$ & mean over obstacles \\
Dynamic Objects & ego: placement~$\tfrac12$, maneuver~$\tfrac12$. Each other agent: type~$\tfrac13$, placement~$\tfrac13$, behavior~$\tfrac13$ & mean over agents \\
Environment & weather, time of day, road condition & fraction met \\
\midrule
\gls{sq} & mean of the applicable layers & $[0,1]$ \\
\bottomrule
\end{tabular}

\end{table}

\begin{table}[t]
\caption{\red{VLM-judge agreement with human scores.} \textcolor{black}{Shading highlights agreement (Krippendorff's $\alpha$) and calibration (mean SQ of humans and judge).}}
\label{tab:agreement}
\centering
\footnotesize
\setlength{\tabcolsep}{3pt}
\tabstyle
\renewcommand{\arraystretch}{1.0}
\definecolor{ddscol}{RGB}{236,229,246}
\begin{tabular}{lccc}
\toprule
\headrow \textbf{Metric} & \textbf{Development} & \begin{tabular}[c]{@{}c@{}}\textbf{Generator}\\\textbf{transfer}\end{tabular} & \textbf{Cross-method} \\
\midrule
Scored outputs & $254$ & $85$ & $99$ \\
Scenarios or queries & $96$ & $85$ & $35$ \\
Human scores & reference & reference & second \\
\rowcolor{cvprblue!10} \textbf{Krippendorff's $\boldsymbol{\alpha}$} & $\mathbf{0.815}$ & $\mathbf{0.775}$ & $\mathbf{0.840}$ \\
\rowcolor{cvprblue!10} $95\%$ interval & $[0.742,0.872]$ & $[0.61,0.89]$ & $[0.71,0.92]$ \\
Spearman's $\rho$ & $0.789$ & $0.807$ & $0.781$ \\
MAE (\gls{sq} on $[0,1]$) & $0.047$ & $0.042$ & $0.050$ \\
\rowcolor{ddscol} \textbf{Mean \gls{sq}, human} & $\mathbf{0.861}$ & $\mathbf{0.890}$ & $\mathbf{0.850}$ \\
\rowcolor{ddscol} \textbf{Mean \gls{sq}, judge} & $\mathbf{0.868}$ & $\mathbf{0.888}$ & $\mathbf{0.846}$ \\
Actor-level weighted $\kappa$ & $0.755$ & -- & -- \\
Exact agreement & $58.3\%$ & -- & -- \\
Ranking preserved & yes & -- & -- \\
\bottomrule
\end{tabular}
\end{table}

\begingroup\clubpenalty=10000\widowpenalty=10000
\noindent\textbf{Results.}
\par\nopagebreak[4]\smallskip\nopagebreak[4]
\noindent\textcolor{black}{\textbf{Development.}} On the development recordings, the judge reaches a Krippendorff's $\alpha$ of \textbf{0.815} ($95\%$ interval $[0.742,0.872]$) against the human reference scores (\cref{tab:agreement}, Fig.~\ref{fig:vlm-judge-agreement}). Its mean \gls{sq} is $0.868$ against $0.861$ for the human reference, a difference of $+0.007$ ($95\%$ interval $[-0.005,0.020]$, $10{,}000$ scenario resamples), and it preserves the ordering of the three generators by mean alignment.
\par

\begin{figure*}[t]
\centering
\includegraphics[width=\textwidth]{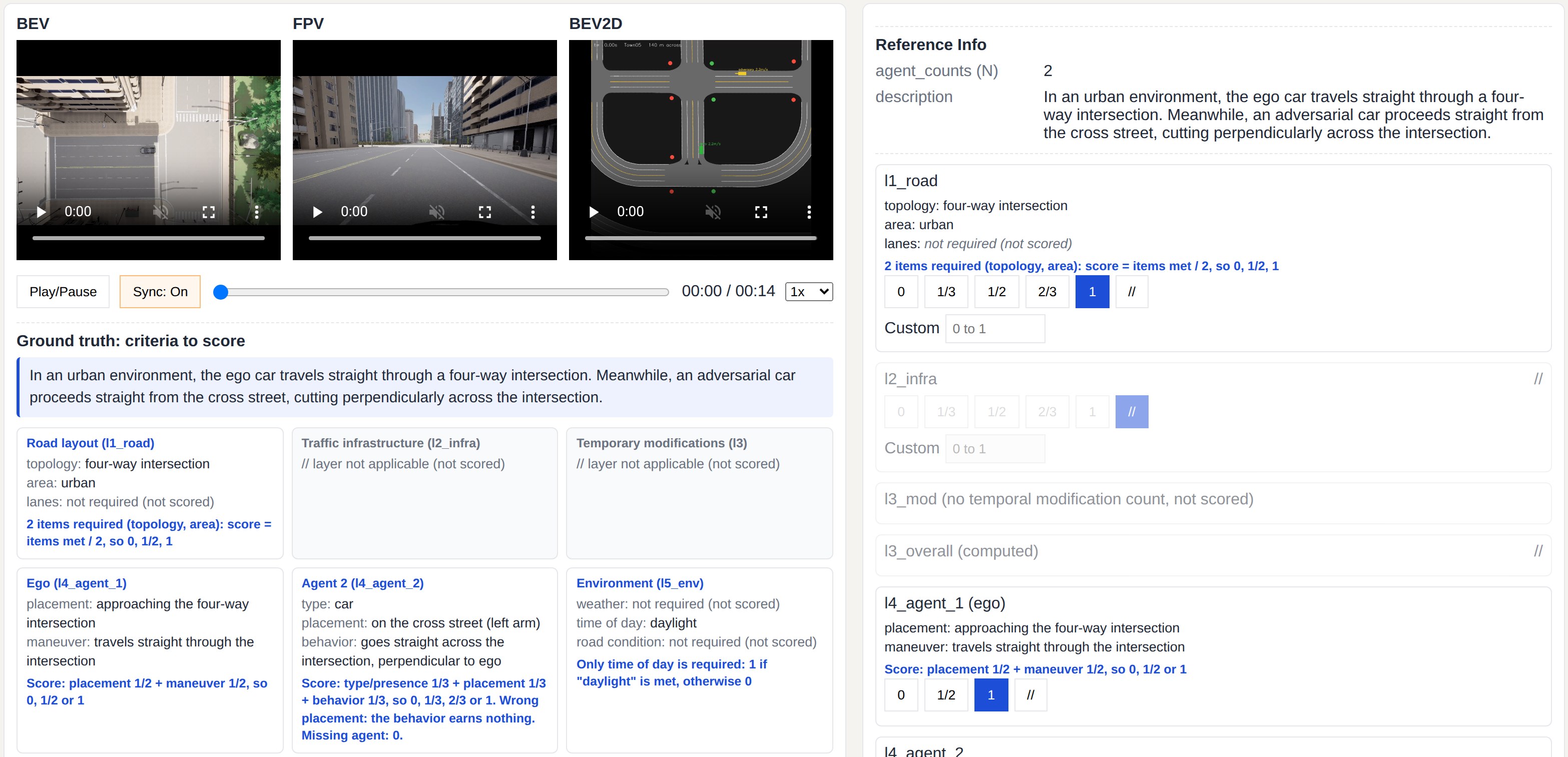}
\caption{\textcolor{black}{The human annotation interface shows three synchronized views, query criteria, and scoring controls without method labels.}}
\label{fig:annotation-app}
\end{figure*}

\textcolor{black}{\textbf{Generator transfer.} On the generator outside judge development, which answers the same $100$ text queries, the mean judge \gls{sq} is \textbf{0.888} against \textbf{0.890} for the human reference, a difference of $-0.002$ ($95\%$ interval $[-0.021,0.019]$, $10{,}000$ paired scenario resamples), with $\rho=0.807$, MAE $0.042$, and $\alpha=0.775$ ($[0.61,0.89]$). \textcolor{black}{The judge and human means are close on this generator,} while its agreement on individual outputs is lower than on the development recordings.}

\textcolor{black}{\textbf{Cross-method validation.} On the $99$ outputs from $35$ queries across all five methods, the judge reaches $\alpha=\mathbf{0.840}$ ($95\%$ interval $[0.71,0.92]$), $\rho=0.781$, and MAE $0.050$ (\cref{tab:agreement}). Mean judge \gls{sq} is \textbf{0.846} against \textbf{0.850} for the annotator, a difference of $-0.003$ ($95\%$ interval $[-0.020,0.015]$, $10{,}000$ query resamples). \reviewchange{For \sysname\ versus pooled baselines, $\alpha$ is $0.876$ on the $35$ \sysname\ outputs and $0.815$ on the $64$ baseline outputs.}}

\textcolor{black}{\textbf{Validation scope.} Cross-method human validation yields $\alpha=0.840$ and MAE $0.050$, supporting the judge's use for final-output alignment reporting. The generator, critic, and judge share Qwen3.8-Max, and $15$ of the $35$ validation queries overlap with judge development. This validation therefore does not independently establish refinement gains on unseen queries.}

\textcolor{black}{\textbf{Takeaway.} The fixed judge supports repeatable alignment reporting with a shared human rubric and three rendered views, reaching $\alpha=0.840$ on the cross-method human check.}
\endgroup

\begin{figure}[t]
\centering
\includegraphics[width=\linewidth]{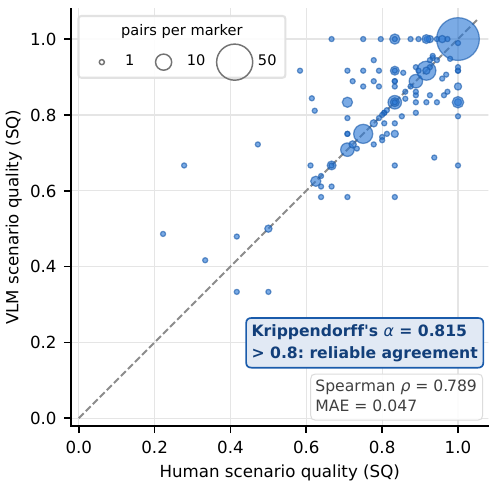}
\caption{\gls{vlm} judge versus human \gls{sq} on $254$ scored outputs.}
\label{fig:vlm-judge-agreement}
\end{figure}

\begin{table*}[t]
\caption{\red{\sysname\ with alternative model backbones.}}
\label{tab:backbones}
\centering
\footnotesize
\setlength{\tabcolsep}{2.8pt}
\tabstyle
\begin{tabular}{l c c cccc cccccc >{\columncolor{cvprblue!8}}c}
\toprule
\headrow & \multicolumn{2}{c}{\textbf{Model}} & \multicolumn{4}{c}{\textbf{Coverage and cost}} & \multicolumn{6}{c}{\textbf{Scenario Alignment (\%)$\uparrow$}} &\\
\cmidrule(lr){2-3}\cmidrule(lr){4-7}\cmidrule(lr){8-13}
\headrow \textbf{Backbone} & \begin{tabular}[b]{@{}c@{}}\textcolor{black}{\textbf{Serving/}}\\\textcolor{black}{\textbf{precision}}\end{tabular} & \begin{tabular}[b]{@{}c@{}}\textbf{VRAM}\\\textbf{(GiB)}\end{tabular} & \textbf{\glsentryshort{gsr}(\%)$\uparrow$} & \textbf{\glsentryshort{csr}(\%)$\uparrow$} & \textbf{\glsentryshort{rt}(s)$\downarrow$} & \textbf{Tokens$\downarrow$} & \textbf{RD} & \textbf{TI} & \textbf{TM} & \textbf{DO} & \textbf{EN} & \textbf{\glsentryshort{sq}} & \cellcolor{cvprblue!18}\textbf{\glsentryshort{fa}(\%)$\uparrow$}\\
\midrule
\grouprow{14}{API}
\rowcolor{tabours}
Qwen3.8-Max (Table~2) & API & -- & 100.0 & 100.0 & 1085 & 279{,}516 & 88.8 & 75.6 & 80.0 & 63.6 & 98.8 & 80.2 & \textbf{80.2} \\
Qwen3.8-Flash & API & -- & 100.0 & 100.0 & 462 & 233{,}993 & 86.7 & 66.7 & 40.0 & 54.3 & 98.9 & 75.1 & \reviewchange{$75.1^{\dagger}$} \\
DeepSeek-V4.1-Flash & API & -- & 100.0 & 100.0 & 525 & 261{,}269 & 84.9 & 65.1 & 52.5 & 55.9 & 97.5 & 74.7 & 74.7 \\
\midrule
\grouprow{14}{Open weights, served locally}
Qwen3.8-27B & NVFP4 & 23.3 & 100.0 & 100.0 & 910 & 222{,}066 & 85.5 & 64.0 & 40.0 & 55.1 & 98.0 & 75.0 & 75.0 \\
Gemma-4-31B-it & W4A16 & 27.9 & 100.0 & 100.0 & 1657 & 172{,}736 & 85.9 & 73.3 & 50.0 & 52.8 & 97.5 & 74.5 & 74.5 \\
Nemotron-3-Nano-Omni & NVFP4 & 24.3 & 100.0 & 100.0 & 47 & 65{,}976 & 83.7 & 65.1 & 55.0 & 46.9 & 97.4 & 70.9 & 70.9 \\
\bottomrule
\end{tabular}

\par\smallskip\begin{minipage}{\textwidth}\footnotesize\reviewchange{$\dagger$ Qwen3.8-Flash FA is available-case, using $249$ judged outputs. Assigning zero to the one missing judgment gives approximately $74.8$ FA over all $250$ queries.}\end{minipage}
\end{table*}

\section{\sysname\ Evaluation}
\label{sup:framework-eval}

\textcolor{black}{\textbf{Common setting.} Unless stated otherwise, we use $250$ queries ($50$ per modality), Qwen3.8-Max, and a five-round budget. A separate Qwen3.8-Max judge scores returned scenarios against human-written criteria (Sec.~\ref{sup:vlm-judge}). Generation consumes interpreted scenario fields and code context. Rendered views enter the critic and reporting judge.}

\textcolor{black}{\textbf{Metrics.} \textcolor{black}{The opening Positioning section defines CSR, SQ, and FA. Generation success rate (GSR) is the percentage of queries returning a generated program, and $\mathrm{FA}=\mathrm{CSR}\times\mathrm{SQ}/100$.} \supprevision{\textcolor{black}{RT (Response Time in Table~2) measures mean model-call seconds per query, excluding CARLA, rendering, and the reporting judge. \textcolor{black}{Sec.~5.2 compares $1{,}085$\,s for \sysname\ with $1{,}274$\,s for Chat2Scenic using this model-call scope.} Tokens cover the same calls. Sec.~\ref{sup:round-budget} specifies shorter-budget cost estimates.}}}

\subsection{Model Backbones}
\label{sup:backbones}

\red{Foundation models implement query interpretation, generation, and criticism. We replace the shared model to assess whether the pipeline transfers across API and open-weight backbones.}

\textcolor{black}{\textbf{Layer scores and memory.} \emph{RD}, \emph{TI}, \emph{TM}, \emph{DO}, and \emph{EN} denote Road Layout, Traffic Infrastructure, Temporary Modifications, Dynamic Objects, and Environment (\cref{tab:instrument}). Each layer averages only over applicable queries, with full-benchmark counts of $250$, $43$, $10$, $250$, and $108$, respectively. \emph{VRAM} is memory for one $32$k-token request on an RTX~5090. Serving/precision identifies API access or the local quantization format.}

\red{\textbf{Setup.} We replace the foundation model of all agents with five API or locally served open-weight alternatives (\cref{tab:backbones}). The pipeline, prompts, and five-round budget remain fixed, and no prompt is tuned for any model. \textcolor{black}{Every backbone retains the module-specific thinking settings of Sec.~\ref{sup:runtime}.} DeepSeek uses the provider's default thinking effort with a $32$k output cap including reasoning. Qwen3.8-27B and Nemotron-3-Nano-Omni are served on workstation~1 and Gemma-4-31B-it on workstation~2 (Sec.~\ref{sup:runtime}), each by one vLLM server that several queries share at a time, so the \emph{RT} of these rows includes waiting at the server. \textcolor{black}{Qwen3.8-Flash \emph{SQ} and \emph{FA} use $249$ available judge scores after one content-filter refusal. Its \emph{CSR} still covers all $250$ executions.} Nemotron-3-Nano-Omni compiled valid critic criteria for only $13$ queries, so its \emph{RT} and tokens omit most critic calls. Local serving and weight precision are given in \cref{tab:models}.}

\red{\textbf{Results.} Qwen3.8-Max achieves the highest observed \emph{SQ} and \emph{FA}, both $80.2$ (\cref{tab:backbones}). The locally served Qwen3.8-27B and Gemma-4-31B-it reach $75.0$ and $74.5$ SQ, respectively, close to the smaller API models Qwen3.8-Flash ($75.1$) and DeepSeek-V4.1-Flash ($74.7$). All six backbones execute every query (\emph{CSR} $100\%$), showing that scenario generation also works with locally served backbones. Nemotron-3-Nano-Omni reaches $70.9$ SQ with limited critic feedback. \textcolor{black}{The loop returns unscored retrieved seeds for $36$ Nemotron and $2$ Qwen3.8-27B queries. For $15$ and $2$, respectively, the interpreted map fails, and fallback restores the seed's original map, weather, and ego header without another critic call. \supportrevision{\hypersetup{linkcolor=black}\Cref{tab:outputs} breaks down the default Qwen3.8-Max outputs by program type and critic acceptance. Accepted groups achieve $89.9$--$93.0$ SQ, whereas the $59$ unchanged seeds returned without acceptance average $65.4$ SQ.}}

\textbf{Takeaway.} We retain Qwen3.8-Max for its highest observed alignment. For reproducibility, the framework also supports local model serving with Qwen3.8-27B (NVFP4) and Qwen3-VL-Embedding-2B on one $32$\,GB RTX~5090 (\cref{tab:models,tab:retrieval}).}

\subsection{\texorpdfstring{\textcolor{black}{Refinement Analysis}}{Refinement Analysis}}
\label{sup:refinement-analysis}
\phantomsection\label{sup:repair}
\phantomsection\label{sup:round-budget}

\textcolor{black}{\textbf{Research question.} Can refinement improve alignment beyond reusing an executable seed, and how does the gain compare with token cost? \textcolor{black}{We test round budgets (Sec.~\ref{sup:refinement-gains}), the role of the critic's visual feedback (Sec.~\ref{sup:visual-feedback}), and the role of seed retrieval (Sec.~\ref{sup:seed-retrieval}).} The procedure follows Secs.~3.3--3.4.}

\begin{table*}[t]
\caption{\draftrev{Critic controls and layer-level repair. Overall metrics use $125$ queries. Layer diagnostics use $113$ with recorded seed verdicts. Iterative arms allow three updates. The blind control uses one generation followed by execution-error repair.}}
\label{tab:components}\label{tab:critic-layer-repair}
\centering
\footnotesize
\setlength{\tabcolsep}{3pt}
\tabstyle\renewcommand{\arraystretch}{1.0}
\definecolor{ddscol}{RGB}{236,229,246}
\begin{tabular*}{\textwidth}{@{\extracolsep{\fill}}l c r >{\columncolor{ddscol}}r r r r r r >{\columncolor{tabours}}r r@{}}
\toprule
\headrow & \multicolumn{4}{c}{\shortstack{\textbf{Overall}\\{\scriptsize($125$ queries)}}} & \multicolumn{5}{c}{\draftrev{\shortstack{\textbf{Flagged layers}\\{\scriptsize($113$ queries)}}}} & \draftrev{\shortstack{\textbf{Unflagged}\\{\scriptsize($113$ queries)}}}\\
\cmidrule(lr){2-5}\cmidrule(lr){6-10}\cmidrule(lr){11-11}
\headrow \textbf{Configuration} & \textbf{Critic} & \textbf{SQ = FA\draftrev{$\uparrow$}} & \textbf{$\boldsymbol{\Delta}$FA\draftrev{$\uparrow$}} & \textbf{Tok.\draftrev{$\downarrow$}} & \draftrev{\textbf{$n$}} & \draftrev{\textbf{$\Delta{\uparrow}$}} & \draftrev{\textbf{Up$\uparrow$}} & \draftrev{\textbf{Down$\downarrow$}} & \draftrev{\textbf{Down (\%)$\downarrow$}} & \draftrev{\textbf{$\Delta{\uparrow}$}}\\
\midrule
\rowcolor{tabours}\draftrev{Critic-guided, 3 rounds} & \cmark & 79.5 & $0.0$ & 209k & \draftrev{150} & \draftrev{$+15.8$} & \draftrev{55} & \draftrev{7} & \draftrev{4.7} & \draftrev{$+1.7$} \\
\draftrev{Single blind regeneration} & \xmark & 76.9 & $-2.6$ & 94--113k & \draftrev{150} & \draftrev{$+11.6$} & \draftrev{61} & \draftrev{16} & \draftrev{10.7} & \draftrev{$-0.6$} \\
\draftrev{Regeneration without critic} & \xmark & 77.3 & $-2.2$ & 100k & \draftrev{149} & \draftrev{$+11.4$} & \draftrev{65} & \draftrev{25} & \draftrev{16.8} & \draftrev{$+2.5$} \\
\draftrev{Random repair, critic eval.} & eval. & 77.0 & $-2.5$ & 212k & \draftrev{150} & \draftrev{$+10.9$} & \draftrev{51} & \draftrev{17} & \draftrev{11.3} & \draftrev{$+1.4$} \\
\draftrev{Random repair without critic} & \xmark & 74.7 & $-4.8$ & 88k & \draftrev{149} & \draftrev{$+7.5$} & \draftrev{47} & \draftrev{23} & \draftrev{15.4} & \draftrev{$+0.0$} \\
\bottomrule
\end{tabular*}
\par\smallskip{\scriptsize\draftrev{CSR is $100\%$ for all arms. $\Delta$FA = row FA $-$ critic-guided three-round FA. \emph{eval.} retains critic scoring, acceptance, and selection. Tok.\ counts model-call tokens per query ($k{=}10^3$). Layer $\Delta$ is the mean seed-to-output judge-score change (points). Up/Down count changes $>+0.5$/$<-0.5$. Flagged layers have critic upper layer score $<1$ on the seed. $n$ counts available flagged-layer pairs, excluding missing dynamic-object scores.}\par}
\end{table*}

\textcolor{black}{\textbf{Setup.} \textcolor{black}{The $125$-query control set combines $10$ queries per modality sampled with random seed $20261118$ and $15$ more from each remainder with seed $20261119$. All arms use this fixed set, one reporting judge, and $95\%$ paired query-bootstrap intervals ($10{,}000$ resamples).} Zero rounds return the retrieved seed after header adaptation or fallback. Critic-guided budgets allow one, three, or five program updates, with early acceptance at adjusted critic score $90$ (Sec.~\ref{sup:critic-ablation}). \textcolor{black}{The upper score counts unobservable criteria as met, while the adjusted acceptance score counts them as unmet. If the candidate is not accepted, the upper score selects component repair at $60$ or above and full regeneration below $60$} (Secs.~3.3--3.4). At budget exhaustion, the executable candidate with the highest adjusted score is returned, retaining the seed as a floor. \textcolor{black}{For the full-benchmark curves on all $250$ queries, shorter budgets replay the same five-round runs for the $200$ media queries. The $50$ text-only queries use a three-round run and its two-round continuation.}}

\textcolor{black}{\textbf{Cost and run scope.} \Cref{tab:components} compares the critic controls. \textcolor{black}{All arms retain code-snippet retrieval (CodeICL), execution-error repair, and fallback to the $200$-seed database.} \emph{Critic} marks diagnosis, acceptance, and selection, and \emph{eval.} retains scoring, acceptance, and selection with random repair. \textcolor{black}{$\Delta$FA is the difference from three critic-guided rounds on the same queries, from unrounded scores.} \emph{Tok.} averages model-call tokens per query, excluding the reporting judge. \textcolor{black}{New control runs reuse the saved interpretation} and, when needed, critic criteria. Their costs include these restored steps (interpretation about $14$k tokens per query). All rows use this same cost basis.  The single-regeneration range includes generator cost alone or seed cost on its $31$ fallbacks. \textcolor{black}{Random repair with critic evaluation approximately matches the token cost of three critic-guided rounds ($212$k versus $209$k), whereas the blind and no-critic arms use fewer tokens.} \textcolor{black}{Figure~\ref{fig:refinement-budget} uses all $250$ queries, including available query images or videos in seed retrieval.} \textcolor{black}{Zero-round scores in Figs.~\ref{fig:refinement-budget} and~\ref{fig:coverage-alignment} use the completed matched seed audit ($250$ judged outputs, mean SQ and FA $71.8$). \textcolor{black}{For the $200$ media queries, the audit uses the five-round run's initial outputs, including two stored-seed fallbacks sampled and executed separately. The $50$ text-only queries retain their original seeds. The $70.5$ zero-round row in Table~2 instead uses the original run with interpreted-text-only seed retrieval.} The one-, three-, and five-round aggregate scores are unchanged.} The historical three-round text-seed run in Sec.~\ref{sup:failure-analysis} retrieves with interpreted text only.}

\subsubsection{\texorpdfstring{\draftrev{Refinement Improves Alignment}}{Refinement Improves Alignment}}
\label{sup:refinement-gains}

\begin{figure}[t]
\centering
\includegraphics[width=\linewidth]{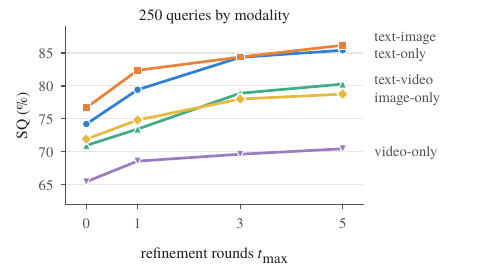}
\caption{\draftrev{Mean \gls{sq} by modality and refinement budget ($N{=}250$). Zero rounds use the matched seed audit ($71.8$ overall), distinct from the Table~2 seed evaluation ($70.5$).}}
\label{fig:refinement-budget}
\end{figure}

\textcolor{black}{\textcolor{black}{\textbf{Results -- Refinement gain.}} On the $125$ queries, mean SQ rises from $71.0$ for the seed to $76.4$, $79.5$, and $81.0$ after one, three, and five critic-guided rounds. \draftrev{The paired gains over the seed are $+5.5$ ($95\%$ CI $[3.4,7.7]$), $+8.5$ ($[6.3,10.9]$), and $+10.0$ ($[7.5,12.6]$), and five rounds exceed three by $1.5$ ($[0.4,2.6]$).} \draftrev{On these $125$ queries, one, three, and five rounds cost $126$k, $209$k, and $284$k model-call tokens per query, respectively.} Across all $250$ queries, mean SQ also increases with budget in every modality (Fig.~\ref{fig:refinement-budget}).}

\textcolor{black}{\textbf{Model-call cost.} On all $250$ queries, three and five rounds reach $79.0$ and $80.2$ FA at $204{,}417$ and $279{,}516$ tokens, respectively (Table~2). Model-call time rises from $862$ to $1{,}085$\,s per query, excluding CARLA, rendering, and the reporting judge. \reviewchange{For media runs with $r>3$ updates, three-round tokens and seconds are estimated as $C_0+(C_r-C_0)3/r$, where $C_0$ and $C_r$ are seed-stage and full-run costs, including restored interpretation and criterion compilation. Shorter runs and text-only queries retain their logged three-round costs. Five-round costs use full-run logs, restored calls, and the text-only continuation.}}

\draftrev{\textbf{Takeaway.} More critic-guided rounds improve query alignment across all five modalities under the tested budgets, demonstrating the benefit of self-refinement beyond seed reuse. Five rounds give the highest alignment at greater model-call cost.}

\subsubsection{\texorpdfstring{\draftrev{Effect of Visual Feedback}}{Effect of Visual Feedback}}
\label{sup:visual-feedback}

\begin{figure*}[t]
\centering
\includegraphics[width=\textwidth]{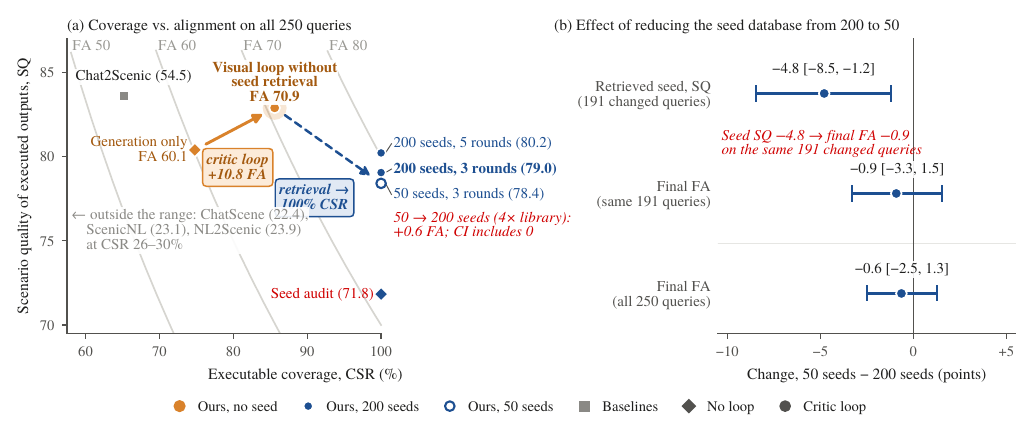}
\caption{\draftrev{Seed retrieval ($N{=}250$). (a) CSR versus SQ. Contours and parentheses give FA. Three baselines lie outside the axes ($26$--$30\%$ CSR). Seed-only values use the matched audit ($71.8$, versus $70.5$ in Table~2). (b) Paired $50$-minus-$200$-seed changes, with $95\%$ query-bootstrap intervals, on the $191$ changed queries with both seeds judged and all queries, as labeled.}}
\label{fig:coverage-alignment}
\end{figure*}

\draftrev{\textbf{Configurations.} We compare five controls on the same $125$ queries (\cref{tab:components}). All retain CodeICL, execution-error repair, and seed fallback. The iterative variants allow three updates.
\begin{enumerate}[label=(\roman*),leftmargin=1.8em,labelsep=0.4em,itemsep=1pt,topsep=2pt,parsep=0pt]
\item \emph{Critic-guided refinement} uses visual feedback to accept a program, repair selected components, or regenerate it. It returns the best executed candidate, with the seed as a score floor.
\item \emph{Single blind regeneration} returns a saved G7 output after execution-error repair, using the seed on $31$ failures. Its interpretation is sampled separately from the loop.
\item \emph{Regeneration without critic} rewrites the full program after each executed candidate and returns the last executed candidate, with seed fallback if none executes.
\item \emph{Random repair with critic evaluation} draws $k$ uniformly from $\{1,\ldots,n\}$ for $n$ repairable components, then selects $k$ components without replacement and rewrites them while retaining the others. It retains critic scoring, acceptance, and best-candidate selection, with the seed as a score floor.
\item \emph{Random repair without critic} uses the same seeded component draws, runs all three updates, and returns the last executed candidate, with seed fallback if none executes.
\end{enumerate}}

\begin{samepage}\draftrev{\textbf{Results.} Critic-guided refinement reaches $79.5$ FA, exceeding random repair without critic by $4.8$ points ($95\%$ CI $[2.5,7.2]$). Regeneration without critic reaches $77.3$ FA, leaving a $2.2$-point gap whose interval includes zero ($[-0.5,5.0]$). Random repair with critic evaluation reaches $77.0$ FA. Retaining evaluation and selection adds $2.2$ points ($[-0.1,4.6]$), and replacing random targets with critic-selected targets adds $2.5$ ($[-0.2,5.3]$) at approximately matched token cost ($209$k versus $212$k). Both individual intervals include zero. Differences use unrounded scores.}\par\end{samepage}

\draftrev{On the $113$ queries with recorded seed verdicts, critic-guided repair improves flagged layers by $15.8$ judge-score points (\cref{tab:critic-layer-repair}). With critic evaluation retained in both arms, targeted repair reduces flagged-layer regressions from $11.3\%$ ($17/150$) to $4.7\%$ ($7/150$), a paired reduction of $6.7$ percentage points ($95\%$ CI $[1.4,12.1]$). Single blind regeneration improves flagged layers by $11.6$ points but regresses $10.7\%$ ($16/150$) of them, and critic-guided repair reduces this share to $4.7\%$, a paired reduction of $6.0$ percentage points ($95\%$ CI $[0.6,11.9]$).}

\draftrev{\textbf{Takeaway.} The full critic-guided workflow improves over random repair without a critic under the tested budgets. Critic-selected targets reduce regressions in flagged layers, while their separate benefit to aggregate FA remains uncertain.}

\subsubsection{\texorpdfstring{\draftrev{Effect of Seed Retrieval}}{Effect of Seed Retrieval}}
\label{sup:seed-retrieval}

\draftrev{\textbf{Configurations.} We compare three settings on all $250$ queries (\cref{fig:coverage-alignment}).
\begin{enumerate}[label=(\roman*),leftmargin=1.8em,labelsep=0.4em,itemsep=1pt,topsep=2pt,parsep=0pt]
\item \emph{Generation only (G7)} generates a program with CodeICL and execution-error repair.
\item \leavevmode\emph{\draftrev{Visual loop without seed retrieval}} \draftrev{(no-seed loop)} starts from that G7 program and runs three critic-guided rounds, retaining CodeICL and execution feedback.
\item \emph{Seeded refinement} starts from a program retrieved from $200$ seeds or one pre-specified random subset of $50$, then runs three critic-guided rounds. We also report five rounds with $200$ seeds.
\end{enumerate}
For the smaller database, we rerun the $193$ queries whose retrieved seed changes and reuse the $57$ unchanged-seed outputs. The median replacement rank is $4$ in the full database, with $179$ replacements in its top $10$. A separate $125$-query control removes both seeds and CodeICL, starting fresh from the saved interpretation while retaining critic criteria, three refinement rounds, and execution-error repair.}

\draftrev{\textbf{Results.} Without a retrieved seed, three refinement rounds raise FA from $60.1$ to $70.9$ ($+10.8$, $95\%$ CI $[7.6,14.2]$) and CSR from $74.8\%$ to $85.6\%$. Executed-output SQ rises from $80.4$ to $82.9$, and paired SQ on the $187$ queries executable before and after refinement improves by $3.1$ points ($[1.3,5.1]$). The no-seed loop exceeds Chat2Scenic by $16.4$ FA ($[10.3,22.7]$), while matched SQ on their $144$ shared executable queries remains comparable ($-0.6$, $[-3.8,2.9]$).}

\draftrev{Seeded refinement executes every query. Three rounds with $50$ or $200$ seeds, and five rounds with $200$ seeds, give $78.4$, $79.0$, and $80.2$ FA, respectively. Their paired gains over the no-seed loop are $7.5$ ($95\%$ CI $[3.7,11.3]$), $8.1$ ($[4.3,12.0]$), and $9.3$ points ($[5.5,13.1]$). On the $214$ queries executable by both settings, the no-seed loop has SQ differences of $+3.1$ ($[0.9,5.3]$), $+2.6$ ($[0.4,4.9]$), and $+1.3$ ($[-0.9,3.5]$), respectively. Seed retrieval's FA advantage therefore primarily reflects execution coverage.}

\draftrev{Reducing the database from $200$ to $50$ seeds changes final FA by $-0.6$ points on all $250$ queries ($95\%$ CI $[-2.5,1.3]$). On the $191$ changed queries with both seeds judged, initial SQ falls by $4.8$ points ($[-8.5,-1.2]$), while final FA falls by $0.9$ ($[-3.3,1.5]$). In the separate $125$-query control, removing both seeds and CodeICL gives $55.2\%$ CSR, $81.0$ SQ, and $44.7$ FA at $155$k tokens per query. This control changes both retrieval sources.}

\begin{samepage}\draftrev{\textbf{Takeaway.} Refinement guided by \textbf{visual feedback} improves query alignment even without a retrieved seed program, raising FA from $60.1$ to $70.9$ ($+10.8$, $95\%$ CI $[7.6,14.2]$). With three rounds, the tested \textbf{$50$-seed subset} returns executable programs for all $250$ queries and reaches $78.4$ FA, versus $79.0$ with $200$ seeds.}\par\end{samepage}

\begin{table*}[t]
\caption{\red{Generation performance and matched query alignment.}}
\label{tab:modality-baselines}\label{tab:paired}
\centering
\footnotesize
\setlength{\tabcolsep}{2.4pt}
\tabstyle
\begin{tabular}{l c c c c c c c c c c c c >{\columncolor{tabours}}c >{\columncolor{tabours}}c}
\toprule
\headrow & \multicolumn{3}{c}{\textbf{ChatScene}} & \multicolumn{3}{c}{\textbf{ScenicNL}} & \multicolumn{3}{c}{\textbf{NL2Scenic}} & \multicolumn{3}{c}{\textbf{Chat2Scenic}} & \multicolumn{2}{c}{\cellcolor{tabours}\textbf{\sysname}}\\
\cmidrule(lr){2-4}\cmidrule(lr){5-7}\cmidrule(lr){8-10}\cmidrule(lr){11-13}\cmidrule(lr){14-15}
\headrow \textbf{Modality} & \textbf{Exec.} & \textbf{SQ} & \textbf{FA} & \textbf{Exec.} & \textbf{SQ} & \textbf{FA} & \textbf{Exec.} & \textbf{SQ} & \textbf{FA} & \textbf{Exec.} & \textbf{SQ} & \textbf{FA} & \textcolor{black}{\textbf{Exec.}} & \textbf{SQ $=$ FA}\\
\midrule
text-only & 19 & 77.8 & 29.6 & 17 & 86.7 & 29.5 & 21 & 92.0 & 38.6 & 35 & 87.0 & 60.9 & \textcolor{black}{50} & 85.4 \\
text-image & 18 & 74.3 & 26.8 & 18 & 71.5 & 25.7 & 14 & 92.9 & 26.0 & 37 & 83.4 & 61.7 & \textcolor{black}{50} & 86.2 \\
image-only & 13 & 84.9 & 22.1 & 11 & 80.0 & 17.6 & 15 & 89.1 & 26.7 & 30 & 84.3 & 50.6 & \textcolor{black}{50} & 78.7 \\
text-video & 10 & 77.4 & 15.5 & 18 & 80.7 & 29.1 & 6 & 93.1 & 11.2 & 32 & 83.5 & 53.5 & \textcolor{black}{50} & 80.3 \\
video-only & 13 & 68.9 & 17.9 & 10 & 68.8 & 13.8 & 10 & 85.1 & 17.0 & 29 & 78.9 & 45.8 & \textcolor{black}{50} & 70.4 \\
\midrule
All & 73 & 76.6 & 22.4 & 74 & 78.1 & 23.1 & 66 & 90.6 & 23.9 & 163 & 83.6 & 54.5 & \textcolor{black}{250} & 80.2 \\
\textcolor{black}{CSR (\%), $95\%$ CI} & \multicolumn{3}{c}{\red{$29.2$ $[23.9,35.1]$}} & \multicolumn{3}{c}{\red{$29.6$ $[24.3,35.5]$}} & \multicolumn{3}{c}{\red{$26.4$ $[21.3,32.2]$}} & \multicolumn{3}{c}{\red{$65.2$ $[59.1,70.8]$}} & \multicolumn{2}{c}{\cellcolor{tabours}\red{$100$ $[98.5,100]$}} \\
\midrule
\grouprow{15}{Matched alignment on each baseline's executable queries (five rounds)}
\textbf{$\Delta$SQ} & \multicolumn{3}{c}{$+4.8$} & \multicolumn{3}{c}{$+4.0$} & \multicolumn{3}{c}{$-2.9$} & \multicolumn{3}{c}{$-2.0$} & \multicolumn{2}{c}{\cellcolor{tabours}--} \\
\textbf{$95\%$ interval} & \multicolumn{3}{c}{$[-0.7,10.3]$} & \multicolumn{3}{c}{$[-2.1,10.2]$} & \multicolumn{3}{c}{$[-6.6,0.7]$} & \multicolumn{3}{c}{$[-5.3,1.2]$} & \multicolumn{2}{c}{\cellcolor{tabours}--} \\
\bottomrule
\end{tabular}
\end{table*}

\subsection{Alignment Analysis}
\label{sup:alignment-analysis}
\phantomsection\label{sup:permodality}
\phantomsection\label{sup:uncertainty}

\textcolor{black}{\textbf{FA interpretation.} The $80.2$ versus $54.5$ FA comparison measures alignment across all queries, scoring execution failures as zero. It does not establish better query alignment conditional on successful execution.}

\red{\textbf{Setup.} \Cref{tab:modality-baselines} compares the default five-round \sysname\ with four baselines on $250$ queries ($50$ per modality), using one judge-scored scenario per returned program. \textcolor{black}{\emph{Exec.} counts executable returned programs. \emph{CSR} is their percentage among all queries, with $50$ queries per modality and $250$ overall.} \textcolor{black}{\emph{SQ} averages alignment over executable outputs, while \emph{FA} assigns zero to queries without an executable output.} \textcolor{black}{\sysname\ returns executable programs for every query, so its SQ equals its FA.} CSR intervals are $95\%$ Wilson intervals.

The bottom panel reports \emph{paired $\Delta$SQ}, the mean SQ difference between \sysname\ and each baseline on that baseline's executable queries, computed before rounding. Sample counts are the baseline Exec. values in the All row, and intervals use $10{,}000$ paired query-bootstrap resamples. \par\smallskip\textcolor{black}{\textbf{Comparison scope.}} \textcolor{black}{Inputs are identical for the $50$ text-only queries. Baselines caption media-only inputs and use text for paired inputs. NL2Scenic's earlier input file also includes paired-media descriptions. \sysname\ receives original media. Runtime and sampling differ (Secs.~\ref{sup:runtime} and~\ref{sup:baseline-failures}). Each method has one generation run and one judged scene per executable program. Intervals capture query variation only.} \textcolor{black}{Table~2 compares complete systems with different retrieval resources and fallback rules. Section~\ref{sup:refinement-analysis} tests critic roles within \sysname. Evaluation and selection also use critic feedback, so retaining them isolates repair guidance only. These controls support the combined workflow under the tested budgets, without attributing the entire baseline advantage to visual feedback or testing a baseline with identical infrastructure.}}

\textcolor{black}{\textbf{Metrics.} For \cref{tab:sq-coverage}, SQ is rescaled to $[0,1]$. \emph{Coverage at fixed quality} at threshold $X$ is the percentage of all queries with an executable, judged output whose SQ is at least $X$. Queries without such an output count as failures, and $X=0$ recovers CSR. We evaluate $X\in\{0.6,0.8,0.9,1.0\}$ on all $250$ queries and the $50$ text-only queries. Five-round-minus-baseline intervals use $10{,}000$ paired query-bootstrap resamples and are reported in percentage points.}

\red{\textbf{Results.} \textcolor{black}{The complete \sysname\ workflow returns an executable program for $100\%$ of benchmark queries, against $26.4$--$65.2\%$ for the baselines, and achieves the highest FA in every modality (\cref{tab:modality-baselines}).} \textcolor{black}{CSR measures returned programs after seed retrieval, repair, candidate retention and selection, and fallback. It does not imply that every revision executes (Sec.~\ref{sup:failures}). G7 alone reaches $74.8\%$ CSR (\cref{tab:ablation}).} \textcolor{black}{On the input-matched text-only queries, the full five-round \sysname\ workflow reaches $85.4$ FA, compared with $60.9$ for Chat2Scenic.}

On matched executable queries, \sysname\ differs by $+4.8$, $+4.0$, $-2.9$, and $-2.0$ SQ from ChatScene, ScenicNL, NL2Scenic, and Chat2Scenic, respectively. All four $95\%$ intervals include zero, so these comparisons do not establish a consistent conditional-alignment advantage. \textcolor{black}{\textbf{Actor fidelity.} DO improves from $44.7$ at zero rounds to $63.6$ at five, leaving substantial actor mismatch. G5's $68.3$ covers a different executable subset, preventing a matched comparison. High environment alignment or aggregate SQ does not establish faithful actor behavior.}

\textcolor{black}{\textbf{Coverage at fixed quality.} At five rounds, $60.4\%$ of all queries yield a five-round scenario with judge SQ $\ge0.8$, against $15.2$--$45.2\%$ for the baselines (\cref{tab:sq-coverage}). Paired $95\%$ intervals exclude zero against every baseline up to $X=0.8$, on all queries and on the text-only queries, including Chat2Scenic ($+15.2$ points, $[7.2,23.2]$, and $+24$, $[10,40]$). At $X=0.9$ and $1.0$, the margin over Chat2Scenic is not significant ($+5.6$, $[-1.2,12.4]$, and $+2.8$, $[-3.2,8.8]$), and on the text-only queries at $X=1.0$, NL2Scenic and Chat2Scenic are numerically above five rounds ($30\%$ and $32\%$ against $26\%$, with intervals that include zero).}

\begin{table}[t]
\caption{\textcolor{black}{Executable coverage at fixed alignment thresholds}\draftrev{: the percentage of queries whose output executes and reaches SQ $\ge$ the column value}.}
\label{tab:sq-coverage}
\centering
\footnotesize
\setlength{\tabcolsep}{2.6pt}
\tabstyle
\begin{tabular}{@{}l cccc cccc@{}}
\toprule
\headrow & \multicolumn{4}{c}{\textbf{All $250$ queries \draftrev{(\%)$\uparrow$}}} & \multicolumn{4}{c}{\textbf{Text-only $50$ \draftrev{(\%)$\uparrow$}}}\\
\cmidrule(lr){2-5}\cmidrule(lr){6-9}
\headrow \textbf{Method} $\backslash$ \draftrev{SQ $\ge$} & $0.6$ & $0.8$ & $0.9$ & $1.0$ & $0.6$ & $0.8$ & $0.9$ & $1.0$\\
\midrule
ChatScene & 23.6 & 15.2 & 8.0 & 4.8 & 32 & 16 & 10 & 8 \\
ScenicNL & 24.0 & 16.8 & 11.6 & 6.4 & 32 & 26 & 18 & 14 \\
NL2Scenic & 25.6 & 21.2 & 17.2 & 13.6 & 40 & 32 & 30 & 30 \\
Chat2Scenic & 58.8 & 45.2 & 28.8 & 18.4 & 64 & 48 & 38 & 32 \\
\sysname, three rounds & 85.2 & 58.8 & 32.0 & 19.6 & 88 & 74 & 42 & 26 \\
\rowcolor{tabours} \sysname, five rounds & 87.6 & 60.4 & 34.4 & 21.2 & 92 & 72 & 46 & 26 \\
\bottomrule
\end{tabular}

\end{table}

\textcolor{black}{\hypersetup{linkcolor=black}\textbf{Takeaway.} The complete \sysname\ workflow achieves higher executable coverage and coverage-weighted alignment (FA) under the evaluated pipeline settings (Table~2 and \cref{tab:modality-baselines}). It also yields more executable outputs with SQ $\ge0.8$ than every baseline, with paired $95\%$ intervals excluding zero (\cref{tab:sq-coverage}). Matched-query SQ does not establish superior conditional alignment, and actor mismatch remains. Coverage margins over Chat2Scenic at SQ $\ge0.9$ and $1.0$ remain uncertain.}}

\FloatBarrier

\subsection{Failure Analysis}
\label{sup:failure-analysis}

\red{We examine baseline execution failures, unsuccessful revisions, and remaining misalignment in returned scenarios.}

\subsubsection*{Why do the baselines fail to execute?}
\phantomsection\label{sup:baseline-failures}

\red{\textbf{Setup.} For each baseline program of Table~2, we record the first failing execution stage: compilation, sampling a scene that satisfies the \texttt{require} statements, spawning in CARLA, or recording a route with videos (\cref{tab:baseline-failures}). SafeBench allows a program $50$ scene requests of up to $2{,}000$ draws each, whereas \sysname\ makes one request per candidate and routes failures to execution debugging (Sec.~3.4). Missing programs are model-API timeouts, and dashes mark categories not recorded for ChatScene. \draftrev{\sysname\ returns an executed program for all $250$ queries (Table~2).}}

\begin{table*}[t]
\begin{minipage}[t]{\columnwidth}
\centering
\caption{\draftrev{Execution failures of the programs in Table~2.}}
\label{tab:baseline-failures}
\scriptsize
\setlength{\tabcolsep}{3pt}
\tabstyle
\newcommand{\failhead}[2]{\begin{tabular}[b]{@{}c@{}}\textbf{#1}\\\textbf{#2}\end{tabular}}
\begin{tabular}{lcccc>{\columncolor{tabours}}c}
\toprule
\headrow & \failhead{Chat}{Scene} & \failhead{Scenic}{NL} & \failhead{NL2}{Scenic} & \failhead{Chat2}{Scenic} & \draftrev{\failhead{Loop2}{Scenic}}\\
\midrule
Program generated & 219 & 250 & 243 & 250 & \draftrev{250} \\
Executed (route + videos) & 73 & 74 & 66 & 163 & \draftrev{250} \\
\midrule
\draftrev{\textbf{Not executed}} & \draftrev{\textbf{146}} & \draftrev{\textbf{176}} & \draftrev{\textbf{177}} & \draftrev{\textbf{87}} & \draftrev{\textbf{0}} \\
\quad No valid scene & 95 & 51 & 46 & 22 & \draftrev{0} \\
\quad Invalid Scenic usage / type error & -- & 39 & 40 & 33 & \draftrev{0} \\
\quad Random value in control flow & -- & 19 & 34 & 10 & \draftrev{0} \\
\quad Non-existent API & 21 & 14 & 23 & 8 & \draftrev{0} \\
\quad Empty sampling domain & 20 & 11 & 15 & 7 & \draftrev{0} \\
\quad Syntax / parse error & 3 & 33 & 15 & 3 & \draftrev{0} \\
\quad Undefined variable & 6 & 1 & 4 & 1 & \draftrev{0} \\
\quad Ego never moved & -- & 6 & 0 & 3 & \draftrev{0} \\
\quad Simulator hang or crash & 1 & 2 & 0 & 0 & \draftrev{0} \\
\bottomrule
\end{tabular}
\end{minipage}\hfill
\begin{minipage}[t]{\columnwidth}
\centering
\caption{\red{Execution failures during refinement.}}
\label{tab:repair-failures}
\scriptsize
\setlength{\tabcolsep}{3pt}
\tabstyle
\begin{tabular}{lc}
\toprule
\headrow \draftrev{\textbf{Outcome}} & \textbf{Programs}\\
\midrule
\draftrev{Revised candidates} & \draftrev{640} \\
\draftrev{Rendered} & \draftrev{328} \\
\midrule
\draftrev{Not rendered (final exception)} & 312 \\
\quad Lane or lane section absent at sampled position & 77 \\
\quad No scene satisfies the constraints ($2{,}000$ draws) & 73 \\
\quad Other attribute error (non-existent API) & 42 \\
\quad Type error & 32 \\
\quad Run ends before $5$\,s (termination condition) & 22 \\
\quad Undefined name & 21 \\
\quad Other (index, syntax, runtime, specifier, timeout) & 45 \\
\midrule
\draftrev{Returned programs executed} & \draftrev{250 of 250} \\
\bottomrule
\end{tabular}
\end{minipage}
\end{table*}

\red{\textbf{Results.} Only $66$--$163$ baseline programs execute, although $219$--$250$ are generated\draftrev{, against all $250$ for \sysname}. \textcolor{black}{\hypersetup{linkcolor=black}\Cref{tab:baseline-failures} lists the failure categories and their frequencies.} Sampling failures and invalid Scenic/API usage are major causes. Even after $50$ requests, $95$, $51$, $46$, and $22$ programs of ChatScene, ScenicNL, NL2Scenic, and Chat2Scenic find no valid scene. Generating a program therefore does not ensure that it executes in CARLA.}

\subsubsection*{Does every revised candidate execute?}
\phantomsection\label{sup:failures}

\red{\textbf{Setup.} We classify the final failure of each repaired or regenerated candidate in the $250$-query, three-round text-seed run, which retrieves seeds using only the interpreted text (Sec.~\ref{sup:round-budget}). Each candidate has one sampling request of up to $2{,}000$ draws. Runs shorter than $5$\,s count as failed renders. These are intermediate candidates. The workflow selects an executed candidate or returns a stored seed under the fallback rule (Sec.~3.4).}

\red{\textbf{Results.} Of $640$ revised candidates, $312$ fail to render (\cref{tab:repair-failures}). The two largest categories are references to a lane or lane section absent at the sampled position ($77$) and constraints that no scene satisfies within the sampling request ($73$). Thus, individual revisions can fail even when the workflow retains an executable program. \draftrev{Since the workflow returns only an executed candidate or the stored seed, these failures never reach the output, and all $250$ returned programs execute.}}

\subsubsection*{What limits final query alignment?}

\red{\textbf{Setup.} \textcolor{black}{We group the $250$ five-round outputs by type and critic acceptance (\cref{tab:outputs}).} \textcolor{black}{Unchanged seeds keep retrieved components with an adapted header. \supprevision{Stored-seed fallback restores the original header. The $82$ seeds grouped together in Sec.~5.2 comprise $81$ unchanged retrieved seeds and this one final fallback.} The query-generated group includes any regenerated program. Acceptance means an adjusted critic score of at least $90$ for the returned program.} We report judge \emph{SQ}, with $95\%$ intervals from $10{,}000$ query-bootstrap resamples and means computed before rounding.}

\begin{table}[t]
\caption{\red{Returned programs by type and critic acceptance.}}
\label{tab:outputs}
\centering
\footnotesize
\setlength{\tabcolsep}{4pt}
\tabstyle
\renewcommand{\arraystretch}{1.0}
\begin{tabular}{lccc}
\toprule
\headrow \textbf{Output type} & \textbf{Accepted} & \textbf{$n$} & \textbf{Judge \gls{sq} [95\% CI]}\\
\midrule
Unchanged retrieved seed & yes & 22 & 93.0 $[86.4,98.0]$ \\
 & no & 59 & 65.4 $[59.8,70.6]$ \\
Stored seed (final fallback) & no & 1 & 88.9 \\
Repaired seed & yes & 42 & 89.9 $[86.8,92.9]$ \\
 & no & 49 & 78.0 $[72.8,82.6]$ \\
Generated from the query & yes & 16 & 92.8 $[89.1,96.4]$ \\
 & no & 61 & 81.6 $[77.7,85.2]$ \\
\midrule
All & & 250 & 80.2 \\
\bottomrule
\end{tabular}
\end{table}

\red{\textbf{Results.} The $59$ unchanged seeds returned without critic acceptance reach $65.4$ SQ, compared with $78.0$ for unaccepted repaired seeds and $81.6$ for unaccepted query-generated programs (\cref{tab:outputs}). Accepted output groups reach $89.9$--$93.0$ SQ. \textcolor{black}{Critic acceptance is a stopping condition rather than a requirement for returning a program.} Unaccepted, unchanged seeds therefore remain an important source of misalignment.}

\draftrev{\textbf{Takeaway.} Baselines mainly fail during scene sampling or through invalid Scenic/API usage. Individual revisions can also fail, but retaining executed candidates and seed fallback preserve executable final outputs. Final alignment is lowest for unchanged seeds returned without critic acceptance ($59$ outputs, mean SQ $65.4$, \cref{tab:outputs}).}

\subsection{Prompt Templates}
\label{sup:prompts}

\textcolor{black}{\Cref{tab:prompts} inventories $22$ prompt files (\reviewchange{$4{,}021$ lines, counting all lines in the archived files}) for interpretation, retrieval, component generation, and execution-error repair. An element is a scenario component. Prompts defined directly in code are outside this inventory.}

\begin{table}[t]
\caption{\textcolor{black}{Prompt files by role.}}
\label{tab:prompts}
\centering
\footnotesize
\setlength{\tabcolsep}{4pt}
\tabstyle
\renewcommand{\arraystretch}{1.0}
\begin{tabular}{llr}
\toprule
\headrow \textbf{Prompt} & \textbf{Role} & \textbf{Lines} \\
\midrule
\grouprow{3}{Interpreter (\gls{vlm})}
\emph{layered interpreter}      & query $\to$ layered \gls{dsl}      & \reviewchange{173} \\
\emph{\gls{dsl} schema}    & \gls{dsl} output schema            & \reviewchange{13} \\
\emph{header detector}     & map/weather/ego header       & \reviewchange{109} \\
\emph{gate rewriter} & human-gate \gls{dsl} rewrite     & \reviewchange{133} \\
\grouprow{3}{Retrieval}
\emph{scenario embedder}                & corpus embedding text        & \reviewchange{93} \\
\grouprow{3}{Component Generator: element generation}
\emph{generator: adversarials}       & adversarials                 & \reviewchange{402} \\
\emph{generator: ego}       & ego behavior                 & \reviewchange{384} \\
\emph{generator: spatial}   & spatial relation             & \reviewchange{282} \\
\emph{generator: requirements} & requirements/restrictions  & \reviewchange{216} \\
\emph{generator: road-side} & road-side objects & \reviewchange{211} \\
\emph{generator: temporary} & temporary objects & \reviewchange{186} \\
\emph{element extractor}   & copy passing element       & \reviewchange{128} \\
\emph{assembler}                     & assemble elements          & \reviewchange{33} \\
\grouprow{3}{\textcolor{black}{Error Resolver: execution-error repair}}
\emph{repair: adversarials}             & adversarials traceback       & \reviewchange{353} \\
\emph{repair: ego}                      & ego traceback                & \reviewchange{309} \\
\emph{repair: spatial}        & spatial traceback            & \reviewchange{252} \\
\emph{repair: road-side}   & road-side traceback          & \reviewchange{159} \\
\emph{repair: temporary} & temporary traceback          & \reviewchange{157} \\
\emph{repair: requirements} & requirements traceback & \reviewchange{151} \\
\emph{repair: router} & route traceback to element & \reviewchange{108} \\
\emph{repair: generic}             & generic Scenic repair        & \reviewchange{103} \\
\emph{pre-flight validator}          & pre-flight validation        & \reviewchange{66} \\
\midrule
\multicolumn{2}{l}{\textbf{Total (22 templates)}} & \reviewchange{\textbf{4021}} \\
\bottomrule
\end{tabular}
\end{table}

\red{\textbf{Interpreter.} The Interpreter uses four templates: the layered interpreter (query to layered \gls{dsl}), its output schema, the header detector (map, weather, and ego header), and the gate rewriter, which serves the optional user review of the interpretation that all reported experiments bypass.

\textbf{Retrieval.} One template renders each corpus scenario into the text that is embedded for retrieval.

\textcolor{black}{\textbf{Component generation.} Six templates generate the adversarials (non-ego actors), ego, spatial relations, requirements, road-side objects, and temporary objects. An extractor preserves passing components, and an assembler joins them into one program.}

\textcolor{black}{\textbf{Execution-error repair.} Six traceback templates repair the corresponding components. A router identifies the component responsible for an error. Generic Scenic repair and a pre-flight validator handle errors that do not localize to one component.}

\textcolor{black}{\textbf{Critic inputs and configuration.}} \reviewchange{The deployed critic samples ten uniformly spaced frames plus frames at $0.25$ and $0.75$\,s per view, de-duplicated and resized to at most $768$ pixels on the long side, without FPV crops. Telemetry supplies actor positions, headings, speeds, and trajectory geometry.} Its evaluation is in Sec.~\ref{sup:critic-ablation}. \textcolor{black}{The reporting judge protocol is described in Sec.~\ref{sup:vlm-judge}.}}

\FloatBarrier

\section{Driving Evaluation}
\label{sup:vla-case}
\textcolor{black}{Generated scenarios support two downstream tests. \emph{SafeBench criticality}~\citep{safebench} (Table~3, Sec.~\ref{sup:safebench}) tunes scenarios against SAC \draftrev{as in ChatScene~\citep{chatscene}} and evaluates the state-input reinforcement learning (RL) policies SAC, PPO, and TD3 using collision rate (CR) and overall score (OS). \emph{Closed-loop driving} (Table~4, Sec.~\ref{sup:driving-baselines}) adds three \glsentrylong{vla} (\glsentryshort{vla}) stacks and compares non-reactive and reactive traffic using driving score (DS) and success rate (SR). Unless stated otherwise, generator comparisons use the five-round \sysname\ cohort.}

\subsection{SafeBench Protocol}
\label{sup:safebench}

\textcolor{black}{\textbf{Research question.} We assess how strongly the generated scenarios stress driving policies after SafeBench tuning. We compare (i) matched queries, (ii) different scene-sampling seeds, and (iii) three versus five refinement rounds.}

\begin{figure}[t]
\centering
\includegraphics[width=\linewidth]{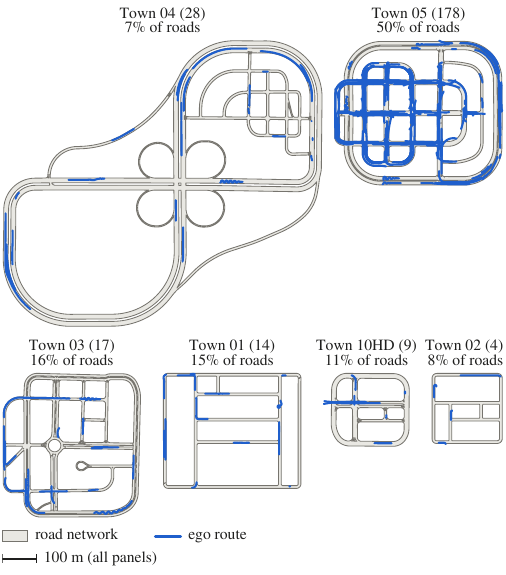}
\caption{\draftrev{Ego routes (blue) for $250$ route-driven programs on town road networks (grey). Titles give counts and the share of lanes within $2.5$\,m of a route.}}
\label{fig:routemap}
\end{figure}

\red{\textbf{Setup.}
\begin{itemize}\itemsep1pt
\item \emph{Protocol.} As in main \supprevision{Sec.~5.3}, each program is simulated once to record the ego's route (\emph{route generation}) and rewritten so that the ego is pinned to this route without a behavior (\emph{route adaptation}). SafeBench then tunes the adversarial parameters against SAC with ChatScene's settings ($50$ sampled scenes, $10$ optimization steps, the $2$ most critical scenes kept, or the $2$ most critical of $50$ sampled scenes without tunable ranges), and SAC, PPO, and TD3 evaluate the tuned scenes. Alignment is measured before route adaptation, criticality after tuning.
\item \textcolor{black}{\emph{Metrics.} The ten normalized scores are \emph{collision rate (CR)}, \emph{red-light and stop-sign running (RR, SS)}, \emph{out-of-road length (OR, $/50$\,m)}, \emph{route-following stability (RF)}, \emph{route completion (Comp)}, \emph{time spent (TS, $/60$\,s)}, \emph{acceleration (ACC, $/8$)}, \emph{yaw velocity (YV, $/3$)}, and \emph{lane-invasion frequency (LI, $/20$)}. Each policy's scores average the two selected scenes per program and then the programs in its pool. The overall score is
\[
\mathrm{OS}=\frac{1}{10.1}\left[\begin{aligned}
&5(1-\mathrm{CR})+(3-\mathrm{RR}-\mathrm{SS}-\mathrm{OR})\\
&+0.5(\mathrm{RF}+\mathrm{Comp}+1-\mathrm{TS})\\
&+0.2(3-\mathrm{ACC}-\mathrm{YV}-\mathrm{LI})
\end{aligned}\right].
\]
Lower \emph{OS} means more challenging scenarios under this protocol. Policy-averaged OS gives equal weight to SAC, PPO, and TD3.}
\item \emph{Harness fixes.} Three SafeBench bugs are fixed for all generators: derived tunable parameters treated as ranges (\texttt{RandomControlFlowError}), an inverse cosine of values slightly above $1$, and division by a zero-length route. With the released code, tuning failed for $2$ of $73$ ChatScene, $9$ of $74$ ScenicNL, $29$ of $66$ NL2Scenic, and $31$ of $162$ Chat2Scenic programs (one further Chat2Scenic program cannot be route-adapted, since its bicycle overlaps the pinned ego). Rerun with the fixes and one more spawn attempt, only $3$ find no valid scene within $2{,}000$ draws (ScenicNL $1$, NL2Scenic $2$), so Table~3 covers $73$, $73$, $64$, and $162$ scenarios.
\item \emph{ChatScene runtime.} ChatScene's Scenic~2 programs run on SafeBench's Scenic~2 runtime, whose scene order depends on Python's hash seed (an adversary moved up to $21.6$\,m between two launches), so all later ChatScene runs fix \texttt{PYTHONHASHSEED=0}. For the Scenic~3 baselines, $893$ of $897$ reactive reruns started within $0.2$\,m of their Table~3 runs.
\item \emph{Programs of \sysname.} The $250$ three-round programs are route-adapted rule-based ($215$) or by hand ($35$), with $217$ and $33$ in the five-round cohort, \textcolor{black}{preserving termination statements outside the removed ego behavior and the class, count, and parameters of every non-ego actor.} \draftrev{Manual changes include re-anchoring a pedestrian with unchanged offsets, renaming a behavior shared with an adversary, and adding \texttt{wait} statements to unbounded trajectory loops.} The baselines' LLM-assisted rewrites instead redefine adversary parameters in $30$ programs (NL2Scenic $21$, Chat2Scenic $9$) and move actors in $4$. \draftrev{Routes with stalled egos or missing trajectories were recorded again, and runs lost to simulator crashes were repeated for every generator.}
\item \emph{Routes.} The $250$ ego routes lie in six CARLA towns (\cref{fig:routemap}): $178$ of them in Town05, where they cover $50\%$ of the road network.
\item \textcolor{black}{\emph{Refinement budget.}}\label{sup:safebench-budget} \textcolor{black}{The five-round driving cohort re-evaluates $70$ programs ($23$ text-only, $47$ image or video), repeating route generation, adaptation, tuning, and evaluation. The other $180$ reuse their results.}
\item \textcolor{black}{\emph{Matched queries.}}\label{sup:safebench-matched} \textcolor{black}{\Cref{tab:seeds} reports \sysname\ minus baseline OS, averaged over shared policies within each query, with $95\%$ paired query-bootstrap intervals ($10{,}000$ resamples). Query counts \draftrev{in scene sets} 1/2/3 are $69/73/73$ for ChatScene, $73/71/72$ for ScenicNL, and $64$ and $162$ \draftrev{in every set} for NL2Scenic and Chat2Scenic. Mean 2--3 averages the two \draftrev{set} scores per query where both are available ($n=73,71,64,162$, respectively). Bold point estimates have intervals excluding zero.}
\item \textcolor{black}{\emph{\draftrev{Scene sets.}} \draftrev{Sets} 2 and 3 keep routes, programs, tuned parameters, and code fixed and change only scene sampling. \draftrev{Set} $k$ adds $1000(k-1)$ to the tuning\draftrev{'s random} seed. \draftrev{Set} 1 uses the tuning-selected scenes of Table~3, with ChatScene rerun under \texttt{PYTHONHASHSEED=0}. \draftrev{Sets} 2 and 3 sample fresh scenes from the same tuned ranges, so generator comparisons are made within a \draftrev{set}.}
\end{itemize}}

\begin{table}[t]
\caption{\textcolor{black}{Matched OS differences across scene \draftrev{sets}.} \draftrev{Each cell is \sysname\ minus baseline \emph{OS} on the same queries, averaged over the shared policies, with its $95\%$ paired query-bootstrap interval. Negative values indicate more safety-critical \sysname\ scenarios. \textcolor{black}{Bold point estimates indicate intervals excluding zero.}}}
\label{tab:seeds}
\centering
\footnotesize
\setlength{\tabcolsep}{2.5pt}
\tabstyle
\definecolor{ddscol}{RGB}{236,229,246}
\resizebox{\linewidth}{!}{\begin{tabular}{l >{\columncolor{ddscol}}c >{\columncolor{ddscol}}c >{\columncolor{ddscol}}c >{\columncolor{ddscol}}c}
\toprule
\headrow & \multicolumn{4}{c}{\draftrev{\textbf{$\boldsymbol{\Delta}$OS $=$ \sysname\ $-$ baseline}\,$\downarrow$}} \\
\cmidrule(lr){2-5}
\headrow \textbf{Baseline} & \textbf{\draftrev{Set 1}} & \textbf{\draftrev{Set 2}} & \textbf{\draftrev{Set 3}} & \textbf{Mean 2--3} \\
\midrule
ChatScene & \begin{tabular}[t]{@{}c@{}}$\mathbf{-.113}$\\[-1pt]{\scriptsize $[-.178,-.045]$}\end{tabular} & \begin{tabular}[t]{@{}c@{}}$\mathbf{-.075}$\\[-1pt]{\scriptsize $[-.134,-.016]$}\end{tabular} & \begin{tabular}[t]{@{}c@{}}$\mathbf{-.076}$\\[-1pt]{\scriptsize $[-.133,-.020]$}\end{tabular} & \begin{tabular}[t]{@{}c@{}}$\mathbf{-.075}$\\[-1pt]{\scriptsize $[-.132,-.020]$}\end{tabular} \\
ScenicNL & \begin{tabular}[t]{@{}c@{}}$-.059$\\[-1pt]{\scriptsize $[-.120,.004]$}\end{tabular} & \begin{tabular}[t]{@{}c@{}}$\mathbf{-.066}$\\[-1pt]{\scriptsize $[-.120,-.013]$}\end{tabular} & \begin{tabular}[t]{@{}c@{}}$\mathbf{-.058}$\\[-1pt]{\scriptsize $[-.110,-.006]$}\end{tabular} & \begin{tabular}[t]{@{}c@{}}$\mathbf{-.061}$\\[-1pt]{\scriptsize $[-.113,-.010]$}\end{tabular} \\
NL2Scenic & \begin{tabular}[t]{@{}c@{}}$\mathbf{-.115}$\\[-1pt]{\scriptsize $[-.173,-.057]$}\end{tabular} & \begin{tabular}[t]{@{}c@{}}$\mathbf{-.086}$\\[-1pt]{\scriptsize $[-.147,-.027]$}\end{tabular} & \begin{tabular}[t]{@{}c@{}}$\mathbf{-.083}$\\[-1pt]{\scriptsize $[-.143,-.024]$}\end{tabular} & \begin{tabular}[t]{@{}c@{}}$\mathbf{-.085}$\\[-1pt]{\scriptsize $[-.144,-.027]$}\end{tabular} \\
Chat2Scenic & \begin{tabular}[t]{@{}c@{}}$-.020$\\[-1pt]{\scriptsize $[-.061,.022]$}\end{tabular} & \begin{tabular}[t]{@{}c@{}}$-.030$\\[-1pt]{\scriptsize $[-.067,.006]$}\end{tabular} & \begin{tabular}[t]{@{}c@{}}$-.028$\\[-1pt]{\scriptsize $[-.066,.009]$}\end{tabular} & \begin{tabular}[t]{@{}c@{}}$-.029$\\[-1pt]{\scriptsize $[-.065,.007]$}\end{tabular} \\
\bottomrule
\end{tabular}}
\par\smallskip{\scriptsize\draftrev{Positive $\Delta$OS means the baseline is more safety-critical. Negative $\Delta$OS means \sysname\ is more safety-critical. Set~1 uses the Table~3 scenes. Sets~2--3 sample fresh scenes from the same tuned ranges.}\par}
\end{table}

\noindent\textbf{Results.}
\begin{enumerate}[label={\textcolor{black}{\textbf{(\roman*)}}},leftmargin=1.8em,labelsep=0.4em,itemsep=1pt,topsep=2pt,parsep=0pt]
\item \textcolor{black}{\textbf{Matched queries.}} \textcolor{black}{\draftrev{Under each of SAC, PPO, and TD3, five-round \sysname\ has a lower observed mean \emph{OS} than each of the four baselines on that baseline's queries (Table~3, right).} \draftrev{In scene set} 1, the paired \emph{OS} differences are $-0.113$, $-0.059$, $-0.115$, and $-0.020$ against ChatScene, ScenicNL, NL2Scenic, and Chat2Scenic (\cref{tab:seeds}). The intervals exclude zero for ChatScene and NL2Scenic and include zero for the other two.}
\item \textcolor{black}{\textbf{Scene sampling.}} \textcolor{black}{\draftrev{In scene sets} 2 and 3, the intervals remain below zero for ChatScene and NL2Scenic and also fall below zero for ScenicNL (\cref{tab:seeds}). Chat2Scenic's differences range from $-0.020$ to $-0.030$ across the three \draftrev{sets}, with every interval including zero.}
\item \textcolor{black}{\textbf{Refinement budget.}} \textcolor{black}{\draftrev{In Table~3}, \emph{OS} decreases from $0.737$ at three rounds to $0.725$ at five. This comparison measures refinement jointly with repeated route generation, tuning, and scene sampling. The pipelines also include the critic's duration/distance guard and unequal route-adaptation procedures, whose individual effects are not isolated.}
\end{enumerate}

\textcolor{black}{\textbf{Takeaway.} \draftrev{In all three scene sets and their mean, \sysname\ \textcolor{black}{has lower observed OS} than every baseline on matched queries: all $16$ $\Delta$OS \textcolor{black}{point estimates} in \cref{tab:seeds} are negative.} Matched-query gaps are supported against ChatScene and NL2Scenic \draftrev{in all three sets} and against ScenicNL \draftrev{in sets} 2 and 3 \draftrev{and their mean}. \textcolor{black}{The $2.7$--$14.1\%$ reductions in Sec.~5.3 describe observed means on the original matched-query cohorts. The Chat2Scenic gap remains uncertain \draftrev{in all three scene sets} (\cref{tab:seeds}).} \reviewchange{These results concern route-adapted, tuned scenarios. Alignment is scored before those transformations, so its preservation through adaptation and tuning is not established.}}

\FloatBarrier

\subsection{Closed-Loop Driving Tests}
\label{sup:driving-baselines}\label{sup:vla-protocol}

\textcolor{black}{\textbf{Research question.} Can the scenarios stress both state-input RL policies and camera-based VLA stacks when surrounding vehicles react to the ego? We test (i) generator differences on matched queries, (ii) changes under reactive traffic, and (iii) policy-specific failure modes and scenario categories.}

\begin{table*}[t]
\caption{\textcolor{black}{Interfaces of the three vision-language-action (VLA) driving stacks.}}
\label{tab:vla-protocol}
\centering
\scriptsize
\setlength{\tabcolsep}{3pt}
\tabstyle
\begin{tabular}{llll}
\toprule
 \headrow & \textbf{SimLingo} & \textbf{ORION} & \textbf{OpenDriveVLA}\\
\midrule
Checkpoint & released \texttt{epoch=013} & released \texttt{Orion.pth} & OpenDriveVLA-0.5B \\
Training data & CARLA & CARLA (Bench2Drive) & nuScenes (open loop) \\
Cameras & 1 front, $1024{\times}512$ & 6 Bench2Drive, $1600{\times}900$ & same 6 cameras \\
FOV, mount $(x,y,z)$ & $110^\circ$, $(-1.5, 0, 2.0)$\,m & $70^\circ$ (rear $110^\circ$), front $(0.8, 0, 1.6)$\,m & as ORION \\
Route input & 2 target points at 10 and 20\,m & command from route 18\,m ahead & mission and 6 route points (3--18\,m) \\
Other inputs & speed & speed, CAN bus, ego pose & ego state, 2\,s position history \\
Output to control & speed waypoints and path, own PID & trajectory, Bench2Drive PID & 6 text waypoints, Bench2Drive PID \\
Re-planning rate & 5\,Hz & 5\,Hz & 2\,Hz \\
Simulator & \multicolumn{3}{l}{CARLA 0.9.15, 10\,FPS, episodes of at most 30\,s, steering capped at 0.3, brake at 0.375} \\
Seeds and scenes & \multicolumn{3}{l}{seed 0 for Python, NumPy, PyTorch, per program the 2 scene indices selected in SAC tuning, same scenes for all 3 policies} \\
Termination & \multicolumn{3}{l}{first collision, off road, route completed, 30\,s, maximum driven distance, route timeout, or the program's \texttt{terminate} condition} \\
\bottomrule
\end{tabular}
\end{table*}

\begin{figure}[t]
\centering
\footnotesize
\draftrev{\textbf{(a) SimLingo: one camera at four time steps}}\\[1pt]
\includegraphics[width=\linewidth]{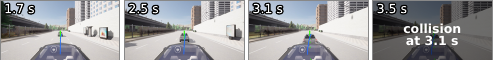}\\[2pt]
\draftrev{\textbf{(b) ORION: six cameras at $3.5$\,s}}\\[1pt]
\includegraphics[width=\linewidth]{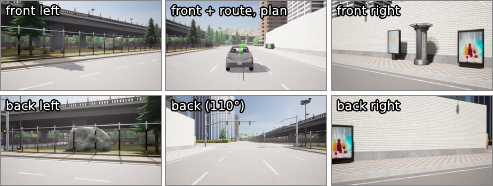}\\[2pt]
\draftrev{\textbf{(c) OpenDriveVLA: the same cameras at $3.5$\,s}}\\[1pt]
\includegraphics[width=\linewidth]{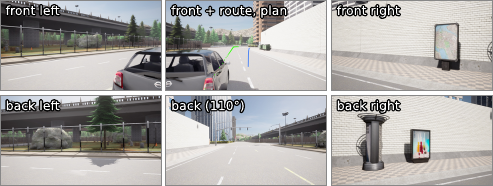}
\caption{\draftrev{Camera inputs for the lead-vehicle scenario under non-reactive traffic, recorded in a rerun. The program is identical at three and five rounds. Green/blue: route/planned trajectory. Darkened frames follow termination.}}
\label{fig:vla-steps}
\end{figure}

\begin{table*}[t]
\centering
\includegraphics[width=\textwidth]{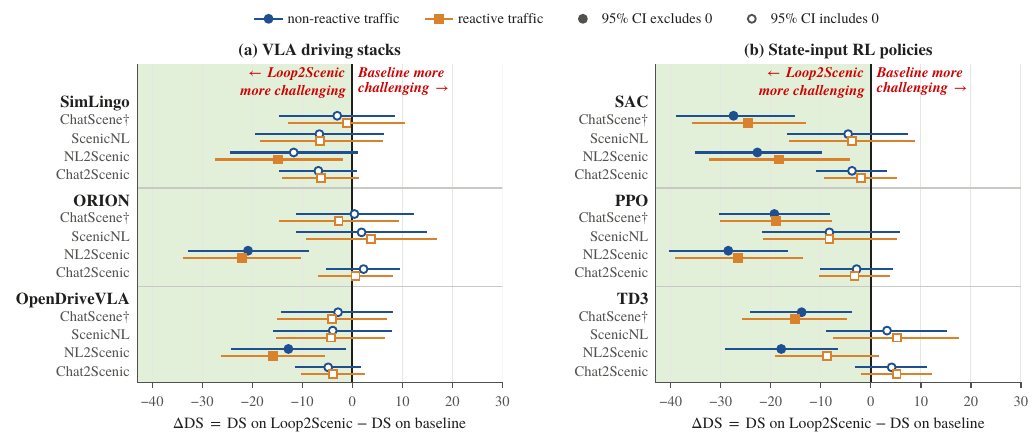}
\captionof{figure}{\draftrev{Matched driving-score differences (five-round \sysname\ minus baseline), with $95\%$ query-bootstrap intervals. Negative values (shaded) indicate more safety-critical scenarios for the tested policy. Intervals crossing zero leave the difference uncertain. $^\dagger$Seeded ChatScene rerun.}}
\label{fig:driving-forest}

\medskip
\captionof{table}{Driving performance and matched score differences \textcolor{black}{for five-round \sysname\ outputs and the baselines}.}
\label{tab:driving-sota}
\centering
\footnotesize
\setlength{\tabcolsep}{1.65pt}
\tabstyle
\definecolor{dscol}{RGB}{222,235,247}\definecolor{ddscol}{RGB}{236,229,246}
\begin{tabular}{lc >{\columncolor{dscol}}c cc >{\columncolor{tabours}}c >{\columncolor{ddscol}}c >{\columncolor{dscol}}c cc >{\columncolor{tabours}}c >{\columncolor{ddscol}}c @{\hspace{7pt}} >{\columncolor{dscol}}c cc >{\columncolor{tabours}}c >{\columncolor{ddscol}}c >{\columncolor{dscol}}c cc >{\columncolor{tabours}}c >{\columncolor{ddscol}}c}
\toprule
\headrow & & \multicolumn{10}{c}{\textbf{State-input RL policies}} & \multicolumn{10}{c}{\textbf{\gls{vla} driving stacks}}\\
\cmidrule(lr){3-12}\cmidrule(lr){13-22}
\headrow & & \multicolumn{5}{c}{\textbf{Non-reactive}} & \multicolumn{5}{c}{\textbf{Reactive}} & \multicolumn{5}{c}{\textbf{Non-reactive}} & \multicolumn{5}{c}{\textbf{Reactive}}\\
\cmidrule(lr){3-7}\cmidrule(lr){8-12}\cmidrule(lr){13-17}\cmidrule(lr){18-22}
\headrow \textbf{Generator} & \textbf{$n$} & \textbf{DS}$\downarrow$ & \textbf{SR}$\downarrow$ & \textbf{CR}$\uparrow$ & \draftrev{\textbf{Ours}$\downarrow$} & \textbf{$\Delta$DS}$\downarrow$ & \textbf{DS}$\downarrow$ & \textbf{SR}$\downarrow$ & \textbf{CR}$\uparrow$ & \draftrev{\textbf{Ours}$\downarrow$} & \textbf{$\Delta$DS}$\downarrow$ & \textbf{DS}$\downarrow$ & \textbf{SR}$\downarrow$ & \textbf{CR}$\uparrow$ & \draftrev{\textbf{Ours}$\downarrow$} & \textbf{$\Delta$DS}$\downarrow$ & \textbf{DS}$\downarrow$ & \textbf{SR}$\downarrow$ & \textbf{CR}$\uparrow$ & \draftrev{\textbf{Ours}$\downarrow$} & \textbf{$\Delta$DS}$\downarrow$\\
\midrule
\addlinespace[2pt]\multicolumn{12}{l}{\textbf{SAC}} & \multicolumn{10}{l}{\textbf{SimLingo}}\\
ChatScene & 73 & 58.1 & 29.5 & 0.356 & \draftrev{30.6} & \textbf{$-$27.4} & 58.4 & 29.5 & 0.349 & \draftrev{33.8} & \textbf{$-$24.6} & 45.2 & 20.5 & 0.130 & \draftrev{42.1} & $-$3.0 & 43.9 & 21.2 & 0.116 & \draftrev{42.8} & $-$1.1 \\
ScenicNL & 73 & 37.1 & 19.2 & 0.438 & \draftrev{32.6} & $-$4.5 & 39.6 & 22.6 & 0.384 & \draftrev{35.9} & $-$3.8 & 46.4 & 33.6 & 0.110 & \draftrev{39.8} & $-$6.6 & 45.2 & 31.5 & 0.103 & \draftrev{38.8} & $-$6.4 \\
NL2Scenic & 64 & 55.3 & 37.5 & 0.367 & \draftrev{32.6} & \textbf{$-$22.7} & 55.7 & 37.5 & 0.359 & \draftrev{37.4} & \textbf{$-$18.3} & 51.7 & 38.3 & 0.188 & \draftrev{40.0} & $-$11.7 & 53.8 & 40.6 & 0.117 & \draftrev{39.0} & \textbf{$-$14.9} \\
Chat2Scenic & \reviewchange{$162^{\ddagger}$} & 43.2 & 20.1 & 0.404 & \draftrev{39.4} & $-$3.8 & 45.5 & 20.7 & 0.352 & \draftrev{43.5} & $-$2.0 & 48.0 & 29.8 & 0.161 & \draftrev{41.2} & $-$6.8 & 47.7 & 31.5 & 0.127 & \draftrev{41.4} & $-$6.2 \\
\rowcolor{tabours} \sysname & 250 & \textbf{37.4} & 14.4 & 0.484 & \draftrev{--} & -- & \textbf{40.4} & 17.0 & 0.408 & \draftrev{--} & -- & \textbf{39.6} & 23.6 & 0.180 & \draftrev{--} & -- & \textbf{39.9} & 24.6 & 0.162 & \draftrev{--} & -- \\
\addlinespace[2pt]\multicolumn{12}{l}{\textbf{PPO}} & \multicolumn{10}{l}{\textbf{ORION}}\\
ChatScene & 73 & \draftrev{62.0} & 31.7 & 0.247 & \draftrev{42.8} & \textbf{$-$19.3} & 62.8 & 32.9 & 0.240 & \draftrev{43.9} & \textbf{$-$18.9} & 48.6 & 17.1 & 0.171 & \draftrev{49.1} & +0.4 & 51.5 & 20.5 & 0.137 & \draftrev{48.8} & $-$2.7 \\
ScenicNL & 73 & 53.9 & 31.5 & 0.267 & \draftrev{45.6} & $-$8.3 & 55.3 & 31.5 & 0.233 & \draftrev{47.0} & $-$8.3 & 49.5 & 23.3 & 0.192 & \draftrev{51.4} & +1.9 & 48.7 & 24.7 & 0.171 & \draftrev{52.5} & +3.8 \\
NL2Scenic & 64 & 72.8 & 44.5 & 0.172 & \draftrev{44.3} & \textbf{$-$28.5} & 74.0 & 45.3 & 0.148 & \draftrev{47.4} & \textbf{$-$26.6} & 65.7 & 43.0 & 0.125 & \draftrev{44.9} & \textbf{$-$20.8} & 67.4 & 43.8 & 0.102 & \draftrev{45.3} & \textbf{$-$22.1} \\
Chat2Scenic & 162 & 53.0 & 26.5 & 0.290 & \draftrev{50.2} & $-$2.9 & 54.4 & 27.5 & 0.275 & \draftrev{51.1} & $-$3.3 & 48.4 & 21.6 & 0.173 & \draftrev{50.7} & +2.3 & 51.3 & 25.0 & 0.123 & \draftrev{51.9} & +0.6 \\
\rowcolor{tabours} \sysname & 250 & \textbf{47.3} & 17.8 & 0.396 & \draftrev{--} & -- & \textbf{49.1} & 20.0 & 0.372 & \draftrev{--} & -- & \textbf{48.2} & 19.6 & 0.190 & \draftrev{--} & -- & \textbf{49.2} & 20.8 & 0.146 & \draftrev{--} & -- \\
\addlinespace[2pt]\multicolumn{12}{l}{\textbf{TD3}} & \multicolumn{10}{l}{\textbf{OpenDriveVLA}}\\
ChatScene & 73 & \draftrev{53.8} & 27.1 & 0.281 & \draftrev{39.9} & \textbf{$-$13.8} & \draftrev{56.5} & 29.0 & 0.260 & \draftrev{41.3} & \textbf{$-$15.2} & 32.7 & 17.1 & 0.651 & \draftrev{29.9} & $-$2.8 & 33.3 & 17.1 & 0.644 & \draftrev{29.3} & $-$4.0 \\
ScenicNL & 73 & 37.7 & 17.1 & 0.281 & \draftrev{41.0} & +3.2 & 37.2 & 17.1 & 0.233 & \draftrev{42.5} & +5.3 & 34.8 & 11.0 & 0.568 & \draftrev{30.9} & $-$3.9 & 33.7 & 10.3 & 0.630 & \draftrev{29.5} & $-$4.3 \\
NL2Scenic & 64 & 55.9 & 28.9 & 0.203 & \draftrev{38.0} & \textbf{$-$17.9} & 50.7 & 23.4 & 0.164 & \draftrev{41.8} & $-$8.8 & 38.8 & 17.2 & 0.672 & \draftrev{26.0} & \textbf{$-$12.8} & 40.4 & 18.8 & 0.664 & \draftrev{24.6} & \textbf{$-$15.8} \\
Chat2Scenic & 162 & 40.7 & 19.1 & 0.281 & \draftrev{44.9} & +4.2 & 41.8 & 18.2 & 0.225 & \draftrev{46.9} & +5.1 & 34.2 & 14.8 & 0.633 & \draftrev{29.4} & $-$4.8 & 33.4 & 14.5 & 0.645 & \draftrev{29.6} & $-$3.8 \\
\rowcolor{tabours} \sysname & 250 & \textbf{43.3} & 13.8 & 0.240 & \draftrev{--} & -- & \textbf{45.6} & 16.6 & 0.234 & \draftrev{--} & -- & \textbf{28.8} & 7.6 & 0.764 & \draftrev{--} & -- & \textbf{28.2} & 7.2 & 0.778 & \draftrev{--} & -- \\
\bottomrule
\end{tabular}
\par\smallskip\begin{minipage}{\textwidth}\footnotesize
\textcolor{black}{DS denotes driving score ($0$--$100$), SR success rate ($0$--$100\%$), and CR collision rate ($0$--$1$). $n$ counts programs, each evaluated in two tuned scenes. Lower DS/SR or higher CR indicate more safety-critical scenarios for the tested policy under this protocol. Absolute scores use each generator's own pool. \draftrev{\emph{Ours} is \sysname's DS on the baseline's queries.} Paired $\Delta$DS averages \sysname\ minus baseline \draftrev{per query} on \textbf{matched queries}, so it \draftrev{equals \textbf{Ours $-$ DS} up to rounding} \draftrev{and is \textbf{not the difference to the \sysname\ row}, which covers all $250$ queries}. Our DS values are bold to highlight them. Bold $\Delta$DS has a $95\%$ query-bootstrap interval excluding zero.}\par\smallskip
\reviewchange{$\ddagger$ Non-reactive SimLingo uses $n=161$ Chat2Scenic programs after one spawn failure. The other entries in this row use $162$.}\end{minipage}
\end{table*}

\red{\textbf{Setup.}
\begin{itemize}\itemsep1pt
\item \emph{Policies.} \textcolor{black}{SimLingo, ORION, OpenDriveVLA, and the pretrained RL policies SAC, PPO, and TD3} drive the ego. \textcolor{black}{\hypersetup{linkcolor=black}\Cref{tab:vla-protocol} describes the VLA interfaces, while the RL policies follow the SafeBench setup in Sec.~\ref{sup:safebench}.} Every policy holds its last control between re-plans. ORION runs its official Bench2Drive agent (compass heading, simulation-time timestamps, lane-follow command, $5$\,m/s throttle cut-off) with the language model in half precision. OpenDriveVLA, trained open loop on nuScenes without a closed-loop interface, receives the route drawn into its lane masks, per-camera intrinsics, and an x-forward ego frame.
\item \emph{Scenarios.} The tests use the route-driven, SAC-tuned scenarios of Table~3 ($162$ Chat2Scenic, $73$ ScenicNL, $64$ NL2Scenic, $73$ ChatScene, and $250$ \sysname\ programs), each in its two tuned scenes. \textcolor{black}{The matched generator comparisons below use the five-round \sysname\ cohort.}
\item \emph{Traffic.} \emph{Non-reactive} traffic follows the scripted behaviors, as in nuPlan's non-reactive mode~\citep{nuplan}. They can be timed against the ego ($56$ programs condition a behavior on the ego's distance or lane, at least $25$ time a pedestrian or cyclist crossing to meet the ego), and only $8$ brake for objects ahead, since the behavior library has no car-following model. \emph{Reactive} traffic reruns each scene from the same state: every scripted vehicle keeps its Scenic behavior, and an intelligent-driver-model term~\citep{idm} towards the nearest actor in a vehicle's path, the ego included, can only lower its throttle or raise its brake (time headway $1.5$\,s, minimum gap $1$\,m, acceleration $1$ and deceleration $2$\,m/s$^2$). Pedestrians and the $6$ vehicles that set their speed directly stay scripted.

\item \textcolor{black}{\emph{Episodes.} Each \sysname\ cohort represents $500$ scene episodes per policy and traffic mode, or $6{,}000$ outcomes across six policies and two modes. Table~4 shows three- and five-round cohorts, with unchanged-program outcomes reused at five rounds (Sec.~\ref{sup:safebench-budget}). All VLA evaluations completed. The VLA stacks start each scene from the same positions, which can differ from the RL runs ($16.1$ vs.\ $15.0$\,m to the lead car in \cref{fig:vla-steps}), and both traffic modes use the same workstation. Four three-round and three five-round programs end after the first tick for every VLA policy. These remain in the averages without collision, and two five-round programs count as successes ($4$ of $500$ scenes).}

\begin{table*}[t]
\caption{Episode outcomes by policy and traffic mode \textcolor{black}{for $250$ five-round \sysname\ programs ($500$ episodes per \draftrev{policy} row)}.}
\label{tab:vla-failures}
    \centering
    \footnotesize
    \setlength{\tabcolsep}{2.6pt}
    \tabstyle\renewcommand{\arraystretch}{0.98}
    \definecolor{ctcol}{RGB}{253,239,219}
    \definecolor{rxcol}{RGB}{236,240,246}
\begin{tabular}{ll cc cc ccc ccccc}
    \toprule
    \headrow & & \multicolumn{4}{c}{\textbf{Collisions by kind}} & \multicolumn{3}{c}{\textbf{Ends without collision}} & \multicolumn{5}{c}{\textbf{\glsentryshort{cr} by query category}}\\
    \cmidrule(lr){3-6}\cmidrule(lr){7-9}\cmidrule(lr){10-14}
    \headrow \textbf{Policy} & \textbf{Traffic} & \cellcolor{ctcol}\textbf{Other$\to$ego} & \cellcolor{ctcol}\textbf{Ego$\to$actor} & \textbf{Side} & \textbf{Static} & \textbf{Success} & \textbf{Time limit} & \textbf{Other} & \textbf{LC}\,{\scriptsize($170$)} & \textbf{BO}\,{\scriptsize($118$)} & \textbf{JT}\,{\scriptsize($104$)} & \textbf{RW}\,{\scriptsize($96$)} & \textbf{VP}\,{\scriptsize($74$)}\\
    \midrule
    \grouprow{14}{VLA driving stacks}
    SimLingo~\citep{simlingo} & NR & 21 & 34 & 22 & 13 & 118 & 185 & 107 & 0.229 & 0.246 & 0.106 & 0.094 & 0.216 \\
     \rowcolor{rxcol} & R & 5 & 36 & 23 & 17 & 123 & 201 & 95 & 0.218 & 0.237 & 0.048 & 0.104 & 0.176 \\
    ORION~\citep{orion} & NR & 19 & 23 & 26 & 27 & 98 & 190 & 117 & 0.271 & 0.237 & 0.125 & 0.094 & 0.162 \\
     \rowcolor{rxcol} & R & 0 & 28 & 17 & 28 & 104 & 204 & 119 & 0.176 & 0.220 & 0.115 & 0.073 & 0.122 \\
    OpenDriveVLA~\citep{opendrivevla} & NR & 11 & 60 & 47 & 264 & 38 & 15 & 65 & 0.788 & 0.661 & 0.827 & 0.792 & 0.770 \\
     \rowcolor{rxcol} & R & 2 & 58 & 40 & 289 & 36 & 20 & 55 & 0.788 & 0.703 & 0.808 & 0.833 & 0.784 \\
    \midrule
    \grouprow{14}{RL policies}
    SAC & NR & 36 & 75 & 74 & 57 & 72 & 37 & 149 & 0.541 & 0.568 & 0.365 & 0.490 & 0.432 \\
     \rowcolor{rxcol} & R & 8 & 78 & 64 & 54 & 85 & 43 & 168 & 0.500 & 0.475 & 0.288 & 0.365 & 0.378 \\
    PPO & NR & 24 & 65 & 50 & 59 & 89 & 36 & 177 & 0.388 & 0.415 & 0.394 & 0.427 & 0.351 \\
     \rowcolor{rxcol} & R & 10 & 63 & 53 & 60 & 100 & 37 & 177 & 0.376 & 0.390 & 0.337 & 0.396 & 0.378 \\
    TD3 & NR & 18 & 35 & 19 & 48 & 69 & 141 & 170 & 0.235 & 0.331 & 0.212 & 0.198 & 0.243 \\
     \rowcolor{rxcol} & R & 3 & 40 & 24 & 50 & 83 & 121 & 179 & 0.224 & 0.331 & 0.173 & 0.198 & 0.257 \\
    \midrule
    \draftrev{All six policies} & \draftrev{NR} & \draftrev{129} & \draftrev{292} & \draftrev{238} & \draftrev{468} & \draftrev{484} & \draftrev{604} & \draftrev{785} & \draftrev{0.409} & \draftrev{0.410} & \draftrev{0.338} & \draftrev{0.349} & \draftrev{0.363} \\
     \rowcolor{rxcol} & \draftrev{R} & \draftrev{28} & \draftrev{303} & \draftrev{221} & \draftrev{498} & \draftrev{531} & \draftrev{626} & \draftrev{793} & \draftrev{0.380} & \draftrev{0.393} & \draftrev{0.295} & \draftrev{0.328} & \draftrev{0.349} \\
    \bottomrule
    \end{tabular}
\par\smallskip\begin{minipage}{\textwidth}\scriptsize\textcolor{black}{NR/R denotes non-reactive/reactive traffic. Collision and non-collision outcomes are counts summing to $500$ per \draftrev{policy} row \draftrev{and $3{,}000$ per summed row, whose CR pools the six policies}, while CR is collision rate on $[0,1]$. Contact labels describe geometry, not fault. \draftrev{Orange headers mark the two directed contact kinds, and shaded rows reactive (R) traffic.} LC denotes lane changes/cut-ins, BO braking/obstacles, JT junction turning, RW right-of-way interactions, and VP vulnerable road users/parking/reversing. Query categories can overlap, with episode counts in parentheses.}\end{minipage}
\end{table*}

\item \emph{Metrics.} Bench2Drive's~\citep{bench2drive} \textcolor{black}{\emph{driving score (DS)}} (route completion times $0.5$ per pedestrian, $0.6$ per vehicle, $0.65$ per other collision, $0.7$ per red light, $0.8$ per stop sign), \textcolor{black}{\emph{success rate (SR)}} (route completed without collision, red-light, stop-sign, or off-road event), \emph{efficiency} (the ego's mean speed over that of the scenario's own vehicles every $5\%$ of the route, $100\%$ without moving vehicles, values above $1000\%$ dropped, averaged over the $324$--$441$ scenes per policy and mode that pass $5\%$), and \emph{comfort} (the share of $20$-frame segments within nuPlan's acceleration, jerk, and yaw-rate bounds) are recomputed from our logs \draftrev{following} its released code. \emph{CR} is the share of scene episodes that end in a collision. \textcolor{black}{Scores average the two scenes per program and then the programs.} \textcolor{black}{DS and SR use a $0$--$100$ scale and CR a $0$--$1$ scale. \textcolor{black}{Lower DS/SR or higher CR indicate more safety-critical scenarios for the tested policy under this protocol.}}
\item \textcolor{black}{\emph{Comparison.} \Cref{tab:driving-sota} reports DS, SR, and CR on each generator's own programs ($n$). Its paired $\Delta$DS is our five-round score minus the baseline's on the same queries. Four baselines and six policies give $24$ comparisons per traffic mode. \Cref{fig:driving-forest} shows $95\%$ query-bootstrap intervals ($10{,}000$ resamples), with bold table differences excluding zero. \textcolor{black}{For the non-reactive RL comparisons, ChatScene uses its seeded rerun and the Scenic~3 baselines reuse the runs of Table~3.} One non-reactive SimLingo run on Chat2Scenic failed to spawn, leaving $n=161$.}

\end{itemize}}

\noindent\textbf{Results.}
\par\nopagebreak\smallskip\nopagebreak
\noindent\textcolor{black}{\textbf{(i) Matched generator comparison.}} \textcolor{black}{Lower DS reflects less route completion or more infraction penalties. Negative $\Delta$DS therefore indicates more safety-critical scenarios for the tested policy under this protocol, which is favorable when evaluating a scenario generator for stress testing.} \sysname\ has lower observed DS in $19/24$ non-reactive and $20/24$ reactive comparisons (\cref{fig:driving-forest,tab:driving-sota}). \textcolor{black}{Eight $95\%$ intervals per traffic mode lie entirely below zero, supporting more safety-critical \sysname\ scenarios for those policy--baseline pairs. None lies entirely above zero. Intervals crossing zero leave the difference uncertain.} The largest displayed differences include PPO against NL2Scenic ($-28.5$ DS, non-reactive) and SAC against ChatScene ($-27.4$). All DS intervals against Chat2Scenic include zero.
\par

\textcolor{black}{\emph{Outcome definitions.} \Cref{tab:vla-failures} reports the $250$ five-round \sysname\ programs ($500$ episodes per row), with NR/R denoting non-reactive/reactive traffic. Contact categories use the closest actor with a behavior just before collision. Other$\to$ego places the ego in that actor's forward corridor, including mutual-corridor contacts. Ego$\to$actor places only the actor in the ego's corridor. Side places neither. Corridors have half-width $1.6$\,m and apply above $0.3$\,m/s. Static means no such actor lies within $8$\,m. These labels describe contact geometry, not fault. Success follows SR, Time limit is a non-collision episode reaching $30$\,s without success, and Other groups remaining non-collision ends. \textcolor{black}{Query categories can overlap, with episode counts in parentheses.} LC denotes lane changes/cut-ins, BO braking/obstacles, JT junction turning, RW right-of-way interactions, and VP vulnerable road users/parking/reversing.}

\textcolor{black}{\textbf{(ii) Reactive traffic.} Other$\to$ego contacts decrease for every policy, including ORION from $19$ to $0$ and SAC from $36$ to $8$ (\cref{tab:vla-failures}). Overall CR falls from $0.484$ to $0.408$ for SAC and from $0.190$ to $0.146$ for ORION, while OpenDriveVLA rises from $0.764$ to $0.778$ (\cref{tab:driving-sota}).} \draftrev{Summed over the six policies, Other$\to$ego contacts fall from $129$ to $28$, whereas Ego$\to$actor contacts change from $292$ to $303$ and all collisions only from $1{,}127$ to $1{,}050$. The collisions therefore persist when actors react and do not stem mainly from the ego lying in the path of non-reactive actors.}

\textcolor{black}{\textbf{(iii) Failure modes and categories.} Static-category contacts dominate OpenDriveVLA's collisions ($264$ non-reactive, $289$ reactive\draftrev{, i.e., $69\%$ and $74\%$ against $14$--$43\%$ for the other five policies}), while time limits dominate SimLingo ($185$, $201$) and ORION ($190$, $204$, \cref{tab:vla-failures}). \draftrev{Its high CR thus stems mostly from contacts without a behaving actor within $8$\,m rather than from the scripted interactions.} OpenDriveVLA's results can also reflect simulator-domain and interface mismatch. SimLingo and ORION have higher non-reactive CR for lane changes/cut-ins and braking/obstacles than for junction turning and right-of-way interactions. For ORION, reactive traffic reduces lane-change/cut-in CR from $0.271$ to $0.176$.}

\emph{Example scenario.} The text-only NHTSA pre-crash query~\citep{nhtsaprecrash} with benchmark ID NHTSA\_PreCrash\_20 (\cref{fig:vla-steps}) asks for an ego vehicle approaching a slower lead car on a straight urban road away from a junction, in daylight and clear weather, with a speed limit of at least $55$ mph. Its program, unchanged between three and five rounds, places the lead car $15$--$25$\,m ahead at below $2$\,m/s \textcolor{black}{(judge SQ $0.83$ on its $0$--$1$ scale)}, and the evaluated scene starts $16.1$\,m apart. \textcolor{black}{The top-center view of panels (b) and (c) is the front camera.}

\textcolor{black}{\textbf{Example.} Figure~\ref{fig:vla-steps}a shows SimLingo colliding at $3.1$\,s in the lead-vehicle scenario. Panels (b) and (c) show the six-camera inputs of ORION and OpenDriveVLA at $3.5$\,s, illustrating the policy-specific input interfaces.}

\begin{samepage}
\reviewchange{\textbf{First-tick sensitivity.} Excluding all six first-tick episodes leaves $494$ episodes per VLA policy and traffic mode. Five-round SR becomes $23.1/24.1$ for SimLingo, $19.0/20.2$ for ORION, and $6.9/6.5$ for OpenDriveVLA (non-reactive/reactive).}\par
\end{samepage}

\textcolor{black}{\textbf{Evaluation scope.} \textcolor{black}{Table~4 demonstrates closed-loop testing under the stated policy interfaces. Its lower DS/SR for the five-round cohort measures difficulty after route adaptation and SAC tuning. Changed programs also repeat route generation, adaptation, tuning, and scene sampling (Sec.~\ref{sup:safebench-budget}). This comparison therefore does not isolate refinement as the cause of greater difficulty.} \reviewchange{They concern adapted, tuned scenarios whose post-transformation alignment has not been measured.} They do not certify scenario avoidability or realism.}

\draftrev{\textbf{Takeaway.} \sysname\ supports closed-loop stress testing across three VLA stacks and three RL policies. Matched-query driving-score intervals favor \sysname\ in eight of $24$ comparisons per traffic mode. Reactive traffic cuts Other$\to$ego contacts from $129$ to $28$ while all collisions change only from $1{,}127$ to $1{,}050$, so the measured collision rates persist when actors react. The outcome analysis further reveals distinct collision and timeout patterns across policies, with static contacts dominating OpenDriveVLA.}

\FloatBarrier

\end{document}